\documentclass[aps,prx,twocolumn,superscriptaddress,nofootinbib,floatfix]{revtex4-2}

\usepackage[T1]{fontenc}
\usepackage[utf8]{inputenc}
\usepackage{amsmath,amssymb}
\usepackage{amsthm}
\usepackage{graphicx}
\usepackage{xcolor}
\usepackage{textcomp}
\usepackage{array}[=2016-10-06]
\usepackage{booktabs}
\usepackage{multirow}
\usepackage{fancyvrb}
\usepackage{xurl}
\usepackage{microtype}
\usepackage{etoolbox}
\usepackage{placeins}
\usepackage[breaklinks,hypertexnames=false,hyperfootnotes=false]{hyperref}
\usepackage{orcidlink}
\usepackage[labelstoglobalaux]{bibunits}
\defaultbibliographystyle{apsrev4-2}
\defaultbibliography{biblio}
\hypersetup{colorlinks,linkcolor={red!60!black},citecolor={green!45!black},urlcolor={blue!70!black}}
\graphicspath{{figures/}}
\newtheoremstyle{result}{0.7\baselineskip}{0.7\baselineskip}{\itshape}{}{\bfseries}{.}{0.5em}{\thmname{#1}~\thmnumber{#2}\thmnote{ (#3)}}
\theoremstyle{result}
\newtheorem{theorem}{Theorem}
\newtheorem{corollary}[theorem]{Corollary}
\newtheorem{proposition}[theorem]{Proposition}
\makeatletter
\newcommand{\resultanchor}[3]{%
  \pdfbookmark[3]{#3}{#1}%
  \phantomsection\protected@edef\@currentlabel{#2}\label{#1}}
\makeatother
\DeclareRobustCommand{\thmref}[2]{\hyperref[#2]{#1~\ref*{#2}}}

\newcommand{\AffilMark}[1]{\mbox{\textsuperscript{\normalfont #1}}\,}
\newcommand{\AuthorNotes}{%
  \footnotetext[1]{School of Mathematics and Systems Science, Guangdong Polytechnic Normal University, Guangzhou, China.
    \AffilMark{2}Institute of Biomedical Engineering, Shenzhen Bay Laboratory, Shenzhen, China.
    \AffilMark{3}The Key Laboratory of Biomedical Information Engineering, Ministry of Education, Xi'an Jiaotong University, Xi'an, China.}%
  \begingroup
  \renewcommand{\thefootnote}{\fnsymbol{footnote}}%
  \footnotetext[1]{E-mail: \href{mailto:SophiaCai1879@outlook.com}{SophiaCai1879@outlook.com}}%
  \footnotetext[2]{Corresponding author, E-mail: \href{mailto:zhenzhangli@gpnu.edu.cn}{zhenzhangli@gpnu.edu.cn}}%
  \endgroup}

\makeatletter
\renewcommand{\figurename}{Fig.}
\renewcommand{\tablename}{Table}
\renewcommand{\thetable}{\arabic{table}}
\renewcommand{\fnum@figure}{\textbf{\figurename~\thefigure}}
\renewcommand{\fnum@table}{\textbf{\tablename~\thetable}}
\def\@caption@fignum@sep{\textbf{\,\textbar\ }}
\makeatother

\makeatletter
\newcommand{\ReferenceListID}{m}
\newcounter{MainReferenceCount}
\let\auto@bib\@empty
\newcommand{\UseBibTeXControls}{%
  \@startbibunitorrelax
  \if@filesw
    \immediate\write\@bibunitaux{\string\citation{apsrev42Control}}%
  \fi
}
\apptocmd{\thebibliography}{%
  \ifdefstring{\ReferenceListID}{s}{\setcounter{NAT@ctr}{\value{MainReferenceCount}}}{}%
}{}{\PackageError{manuscript}{Bibliography numbering patch failed}{}}
\pretocmd{\endthebibliography}{%
  \ifdefstring{\ReferenceListID}{m}{\setcounter{MainReferenceCount}{\value{NAT@ctr}}}{}%
}{}{\PackageError{manuscript}{Bibliography continuation patch failed}{}}
\patchcmd{\NAT@bibsetnum}{\ref{LastBibItem}}{\ref{LastBibItem-\ReferenceListID}}{}{\PackageError{manuscript}{Bibliography width patch failed}{}}
\patchcmd{\endthebibliography}{\label{LastBibItem}}{\label{LastBibItem-\ReferenceListID}}{}{\PackageError{manuscript}{Bibliography label patch failed}{}}
\makeatother

\begin{document}

% BEGIN FRONTMATTER
\title{Relaxation times of hidden memory from solvable random walks to language-model agents}

% Affiliations (1-3) and e-mail addresses (*, dagger) are printed as footnotes at the
% bottom of the first column (see \AuthorNotes after \maketitle); the superscripts
% after each name point to them.
\author{Yuhao Cai\,\orcidlink{0009-0004-4147-0997}\,\textsuperscript{1,\,2,\,\ensuremath{*}}}
\author{Zhenzhang Li\,\orcidlink{0000-0001-5504-7197}\,\textsuperscript{1,\,3,\,\ensuremath{\dagger}}}
\noaffiliation

\begin{abstract}
Artificial intelligence agents compress interaction histories into compact states such as task progress. Yet equal progress can hide different futures, and how long discarded information matters is unknown. Here we derive the complete spectrum of random walks on spherically symmetric trees, with depth as progress, and prove that the slowest mode, the contrast between root branches, is orthogonal to every function of depth, with constant, diffusive or exponential scaling of relaxation time. The separation persists on heterogeneous trees and braid-group Cayley balls. Machine learning models need contexts this long, and training on progress alone discards the slow mode without penalty. Large language models tracking a long-horizon task forget early choices at the predicted rates and order unless context is selected by relaxation time. These results tie what an agent must remember, and how long, to its task's relaxation spectrum, providing an exact reference for designing and evaluating agent memory.
\end{abstract}
\maketitle
\AuthorNotes
% END FRONTMATTER

\begin{bibunit}
\UseBibTeXControls
% BEGIN MANUSCRIPT
Agents that solve long-horizon tasks must interpret requirements, call tools, incorporate feedback and act sequentially over many steps \cite{m19,m20,m21,m22,m34}. Because storing and repeatedly reprocessing the full interaction history is expensive, such systems routinely compress it into a compact internal state \cite{m23,m24,m25,m35}. Two tasks can, however, show identical progress and still require different next actions, because they reached that point through different orderings of operations, failures or dependencies. A state that records only how many steps have been completed, or which stage has been reached, then identifies histories whose futures differ \cite{m26,m27,m36}. A good state representation must therefore summarize the present and also retain the information that shapes future evolution.

Predictive and information-theoretic approaches make this requirement precise: a compressed state should preserve what is needed to predict future observations or to choose actions, so that histories mapped to the same state have the same future \cite{m3,m4,m18}. In practice the requirement is hard to verify. Typical evaluations measure current task performance, short-horizon prediction error or the stability of the compressed state, and all three can stay unchanged while a slowly decaying dependence on the past persists. Recurrent networks are known to lose long-term dependencies \cite{m37} and large language models (LLMs) to use long contexts unevenly \cite{m38}, but there is no quantitative account of how long discarded information continues to govern the future.

The theory of Markov chains poses the same question in a form that can be answered. A finite irreducible chain reaches statistical equilibrium eventually; how quickly it forgets its initial condition is governed by the connectivity and transition geometry of its state space \cite{m1,m2,m39}. When a high-dimensional system is described by a single coarse coordinate, such as length, energy or task progress, the distribution of that coordinate can stabilize while states with the same value still occupy poorly connected regions. The system then looks equilibrated at the level of the observable, whereas the full state still remembers where it started.

A rooted tree makes this hidden structure explicit. Depth records the number of operations and branches record early choices. Two states at the same depth on different root branches communicate only through the root, which carries little stationary mass when the walk is biased outward, so the depth distribution may equilibrate quickly while branch identity persists. Real tasks add a second ingredient: operations do not commute, so an outcome depends on their order as well as their number, while different sequences can still lead to the same state. Braid groups are a minimal algebraic model of this combination. The order of crossings determines the group element, the defining relations identify distinct words as one element, and equality of words is decidable, so the merged states can be enumerated \cite{m5,m6}.

Here we determine how long such hidden memory lasts and test the answer in trained and deployed systems. For reversible random walks on spherically symmetric trees, we derive the complete spectrum and prove that the spectral gap is set by the contrast between root branches, a mode orthogonal to every function of depth. A two-sided Hardy bound fixes the relaxation time within a factor of four and yields constant, diffusive and exponential scaling laws; under outward bias, depth equilibrates in order-one time while the earliest choice is remembered exponentially long. The mechanism survives heterogeneous branching and, in Cayley balls of the three- and four-strand braid groups, the mergers and cycles created by group relations, where projection onto length underestimates the relaxation time by factors of up to 247. We then ask what this memory demands of systems that observe the walk. Machine learning models trained on the walk need a context of the order of the relaxation time, with no fitted parameter, and a recurrent state trained on progress alone attains the optimal loss while discarding the slow mode. LLMs that track a long-horizon task generated by the walk forget its choices at the relaxation times and in the order of the spectrum, while reporting progress without error; selecting their context by relaxation time restores what was lost. Together, these results replace a qualitative concern, that a compact state may discard information that still matters, with a computable quantity, the relaxation time of the discarded mode. They provide an exactly solvable reference, with known ground truth, for evaluating state representations and agent memory beyond current task performance, and they indicate that what an agent retains should be chosen by how long it remains relevant rather than by how recent it is.

\section{Results}

\subsection{An exactly solvable mechanism for hidden memory}

Let \(T_{M}\) be a rooted tree of depth \(M\) in which every vertex at level \(\ell <M\) has \(b_{\ell }\geq 2\) children, so that shell \(\ell\) holds \(N_{\ell }\) states. Depth plays the role of progress, and the root branch records the earliest choice. A lazy Metropolis walk \cite{m40} weights each vertex at depth \(\ell\) by \(e^{-\alpha \ell }\); with growth entropy \(h\), its stationary mass is driven outward for \(\alpha <h\), balanced for \(\alpha =h\) and driven inward for \(\alpha >h\) (Methods).

\begin{figure*}[t]
\centering
\includegraphics{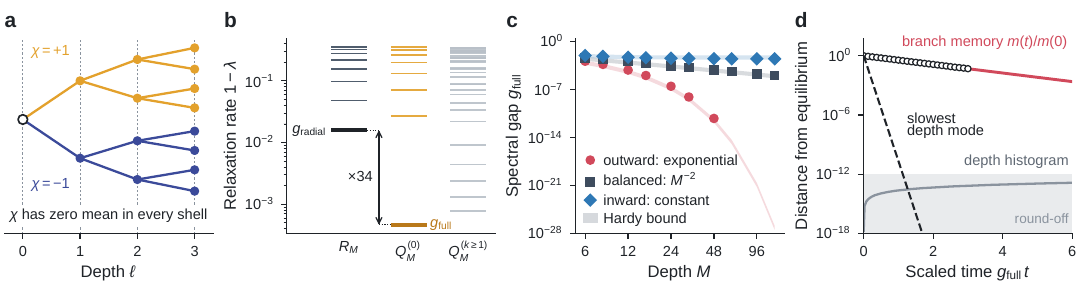}
\caption{\textbf{An exactly solvable mechanism for hidden memory.} \textbf{a,}~On a spherically symmetric tree, the root contrast \(\chi\) takes opposite signs on the root branches within every shell, so its shell means vanish and it is orthogonal to every function of depth. \textbf{b,}~Relaxation rates \(1-\lambda\) of the radial block \(R_{M}\), the root-contrast block \(Q_{M}^{(0)}\) and all later contrast blocks \(Q_{M}^{(k\geq1)}\) for a regular tree (\(b_{0}=6\), \(b_{\ell}=5\), \(M=8\), \(\alpha=\log 5-0.45\)); the slowest rate \(g_{\mathrm{full}}\) belongs to the root contrast and lies 34 times below \(g_{\mathrm{radial}}\) (\thmref{Theorem}{thm:main-gap}). \textbf{c,}~Spectral gaps \(g_{\mathrm{full}}\) of the regular profile (symbols) and the intervals \([1/(4B_M),1/B_M]\) of \thmref{Theorem}{thm:main-hardy} (bands) in the three regimes of \thmref{Corollary}{cor:main-regimes}: exponential decay under outward bias, \(M^{-2}\) under balanced bias and a constant under inward bias; gaps whose upper bound is below \(10^{-13}\) are not drawn, and their intervals are. \textbf{d,}~A start with depth at its stationary law and all non-root mass in one root branch (regular outward tree, \(M=7\)). The branch memory \(m(t)/m(0)\) (red, exact propagation; circles, means of 64,000 sampled trajectories) decays at the rate \(g_{\mathrm{full}}\), whereas the total-variation distance between the depth histogram and its stationary law (grey) stays within accumulated round-off (shaded); the dashed line is the slowest depth mode \((1-g_{\mathrm{radial}})^{t}\).}\label{fig:r1}
\end{figure*}

Spherical symmetry makes this walk exactly solvable. Write \(u_{\ell }\) for the total accepted probability from a level-\(\ell\) vertex to its children and \(d_{\ell +1}\) for the accepted probability from a child to its parent. A function on the children of a vertex splits into its mean and zero-sum contrasts. Iterating this Haar decomposition separates a radial sector of functions of depth, represented by the Jacobi matrix \(R_{M}\), from contrasts among the children of each level-\(k\) vertex, which vanish at the parent and evolve through a Dirichlet block \(Q_{M}^{(k)}\) on depths \(k+1,\ldots ,M\) (Fig.~\ref{fig:r1}a). The sectors are mutually orthogonal and exhaust the state space, which gives the complete spectrum of the walk with its multiplicities (\thmref{Supplementary Theorem}{thm:spectrum}).

The block of every contrast at a level \(k\geq 1\) is a trailing principal submatrix of \(Q_{M}^{(0)}\), so eigenvalue interlacing orders the sectors (Fig.~\ref{fig:r1}b).
\begin{theorem}[root contrast controls the gap]\label{thm:main-gap}
If \(b_{0}\geq 2\), the spectral gap \(g_{\mathrm{full}}\) of the full chain is set by the root contrast and is strictly smaller than the gap \(g_{\mathrm{radial}}\) of the radial block:

\begin{equation}
\begin{aligned}
g_{\mathrm{full}}&=1-\lambda_{\max}(Q_M^{(0)})\\
&<1-\lambda_2(R_M)=g_{\mathrm{radial}}.
\end{aligned}
\tag{1}\label{eq:m5}
\end{equation}
\end{theorem}

The memory that lasts longest is therefore the earliest choice, in every bias regime, and no function of depth registers it. For the root contrast, let \(\mathcal{R}_{m}\) be the resistance between the root and depth \(m\), let \(\mathcal{V}_{m}\) be the stationary mass at depth \(m\) and beyond, and let \(B_{M}=\max_{m}\mathcal{R}_{m}\mathcal{V}_{m}\) (equation~\eqref{eq:m7} in Methods and Supplementary Fig.~\ref{fig:m2}a).
\begin{theorem}[two-sided Hardy bound]\label{thm:main-hardy}
For every finite spherical-tree chain, the spectral gap and the relaxation time \(t_{\mathrm{rel}}=1/g_{\mathrm{full}}\) satisfy

\begin{equation}
\begin{gathered}
\frac{1}{4B_M}\leq g_{\mathrm{full}}\leq\frac{1}{B_M},\\
B_M\leq t_{\mathrm{rel}}\leq4B_M.
\end{gathered}
\tag{2}\label{eq:m8}
\end{equation}
\end{theorem}
The bound follows from a weighted discrete Hardy inequality \cite{m10,m11} and contains no free parameter: the contrast persists when much stationary mass lies beyond a high-resistance path to the root (bands in Fig.~\ref{fig:r1}c). Its scaling with depth is set by the depth ratios \(r_{\ell }=u_{\ell }/d_{\ell +1}\).
\begin{corollary}[periodic trichotomy]\label{cor:main-regimes}
If \(u_{\ell }\) and \(d_{\ell +1}\) are uniformly bounded away from zero and one and \(r_{\ell }\) is periodic with mean log ratio \(\langle\log r_{\ell }\rangle\), then as \(M\to\infty\)

\begin{equation}
g_{\mathrm{full}}=\begin{cases}
\Theta(1),&\langle\log r_\ell\rangle<0,\\
\Theta(M^{-2}),&\langle\log r_\ell\rangle=0,\\
\Theta\!\left[\exp\!\left(-\sum_{\ell=1}^{M-1}\log r_\ell\right)\right],
&\langle\log r_\ell\rangle>0.
\end{cases}
\tag{3}\label{eq:m9}
\end{equation}
\end{corollary}
For the Metropolis walk \(\langle\log r_{\ell}\rangle=h-\alpha\), so the three cases are the inward, balanced and outward regimes, in which \(g_{\mathrm{full}}\) is constant, decays as \(M^{-2}\) or decays exponentially (Fig.~\ref{fig:r1}c). Under outward bias, depth relaxes in order-one time while the root contrast becomes exponentially slow: for a regular tree at \(M=48\), \(g_{\mathrm{full}}=6.1214\times 10^{-12}\) and depth relaxes \(8.03\times 10^{8}\) times faster. The three statements are proved as \thmref{Supplementary Theorem}{thm:gap}, \thmref{Supplementary Theorem}{thm:hardy} and \thmref{Supplementary Corollary}{cor:regimes} (Supplementary Secs.~\ref{note:tree} and \ref{note:hardy}).

A first numerical experiment observes this memory directly. We start with depth at its stationary law and all non-root mass in one root branch. The depth histogram never moves, whereas the branch memory \(m(t)\), the expectation of the root contrast, decays at the rate \(g_{\mathrm{full}}\), far more slowly than the slowest depth mode (Fig.~\ref{fig:r1}d and Supplementary Sec.~\ref{note:memory}); exact propagation agrees with sampled trajectories (256,000 in four cases; Supplementary Sec.~\ref{note:numerics}).

\subsection{The mechanism in heterogeneous and non-commutative state spaces}

\begin{figure*}[t]
\centering
\includegraphics{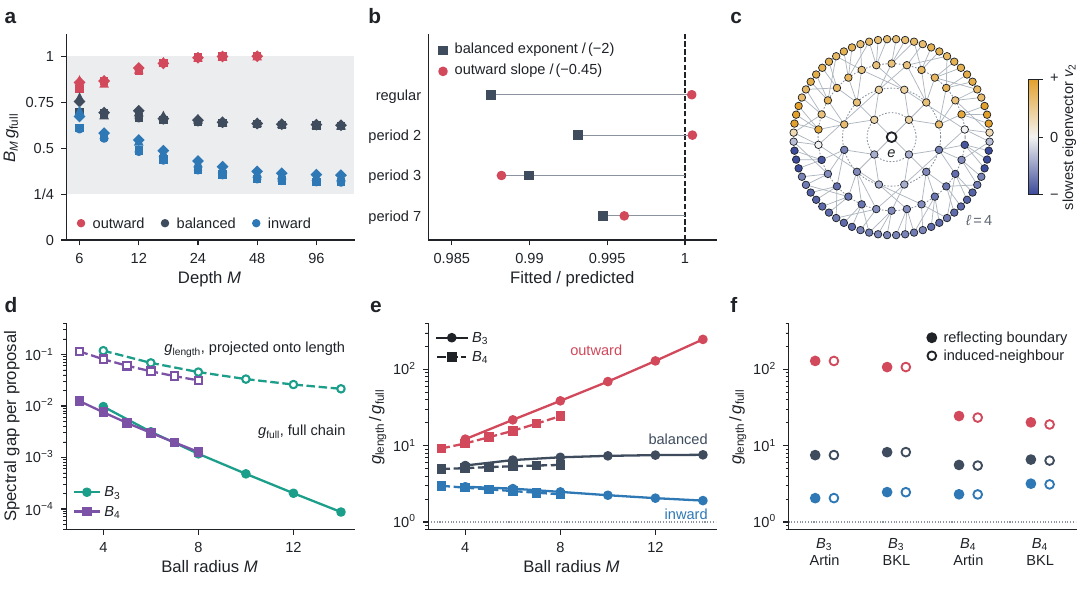}
\caption{\textbf{The mechanism in heterogeneous trees and braid groups.} \textbf{a,}~The 108 resolved products \(B_{M}g_{\mathrm{full}}\) for four periodic branching profiles, ten depths and three values of \(\alpha\) (colours by regime; symbols by profile: regular \(\circ\), period 2 \(\square\), period 3 \(\triangle\), period 7 \(\diamond\)); the shaded band is the interval \([1/4,1]\) guaranteed by \thmref{Theorem}{thm:main-hardy}. \textbf{b,}~Fitted balanced exponents (squares) and outward log-gap slopes (circles) for \(M\geq16\), each divided by its asymptotic prediction, \(-2\) or \(-0.45\); the dashed line marks agreement. \textbf{c,}~Cayley graph of the Artin \(B_{3}\) ball of radius 4 (115 elements), with shells of equal geodesic length drawn as concentric circles and the identity \(e\) at the centre. Node colour is the slowest eigenvector \(v_{2}\) of the outward chain, normalized to \(\pm1\); every shell carries both signs and has zero stationary mean. \textbf{d,}~Spectral gap \(g_{\mathrm{full}}\) of the full chain (filled, solid) and gap \(g_{\mathrm{length}}\) of the chain projected onto length (open, dashed), per proposal, for outward-biased Artin \(B_{3}\) and \(B_{4}\) balls. \textbf{e,}~\(g_{\mathrm{length}}/g_{\mathrm{full}}\), the factor by which projection onto length underestimates the relaxation time, under outward, balanced and inward bias (solid, \(B_{3}\); dashed, \(B_{4}\)). \textbf{f,}~\(g_{\mathrm{length}}/g_{\mathrm{full}}\) for four balls under Artin and Birman--Ko--Lee generators, the generator-reflecting (filled) and induced-neighbour (open) boundary rules and three values of \(\alpha\); all 24 values exceed 2.05.}\label{fig:r2}
\end{figure*}

Two further experiments leave the setting in which the scaling laws are proved. On trees with heterogeneous branching, \thmref{Theorem}{thm:main-hardy} still holds, so the experiment measures how tight the bound is and whether the regimes of \thmref{Corollary}{cor:main-regimes} appear at finite depth. Across four periodic branching profiles, ten depths and three values of \(\alpha\), the 108 products \(B_{M}g_{\mathrm{full}}\) that double precision resolves lie between 0.3125 and 0.99998 and so span almost the whole guaranteed interval \([1/4,1]\) (Fig.~\ref{fig:r2}a). For \(M\geq 16\), the fitted balanced exponents lie between \(-1.989\) and \(-1.975\), against the predicted \(-2\), and the mean outward log-gap slope is \(-0.4483\), against the imposed \(-0.45\) (Fig.~\ref{fig:r2}b). Thirty-two non-periodic profiles, outside the assumptions of \thmref{Corollary}{cor:main-regimes}, give products between 0.41777 and 0.99956 (Methods and Supplementary Fig.~\ref{fig:m3}b).

Braid groups lie outside the theory altogether: their relations merge distinct operation sequences into one state and close cycles that could bypass the root. We enumerated balls of \(B_{3}\) and \(B_{4}\) in the word metric, of up to 188,217 elements, and ran the same Metropolis dynamics with geodesic length as the coarse coordinate (Methods). The slowest eigenvector \(v_{2}\) again takes both signs within every shell of equal length and has zero mean on each (Fig.~\ref{fig:r2}c); its squared projection onto functions of length is below \(10^{-16}\) at every radius (Supplementary Fig.~\ref{fig:m4}a). The chain projected onto length has a gap \(g_{\mathrm{length}}\) that stays well above \(g_{\mathrm{full}}\) (Fig.~\ref{fig:r2}d): in the largest outward-biased balls it relaxes \(g_{\mathrm{length}}/g_{\mathrm{full}}=247.28\) times (\(B_{3}\), \(M=14\)) and 24.48 times (\(B_{4}\), \(M=8\)) faster than the full chain, and this factor grows with radius under outward bias (Fig.~\ref{fig:r2}e). It exceeds 2.05 in all 24 combinations of four balls (Artin and Birman--Ko--Lee generators \cite{m12,m13}), two boundary rules and three values of \(\alpha\) (Fig.~\ref{fig:r2}f and Supplementary Table~\ref{tab:s7}). The size of the effect depends on the geometry; its direction does not.

\subsection{The context length required by machine learning models}

\begin{figure*}[t]
\centering
\includegraphics[width=\textwidth]{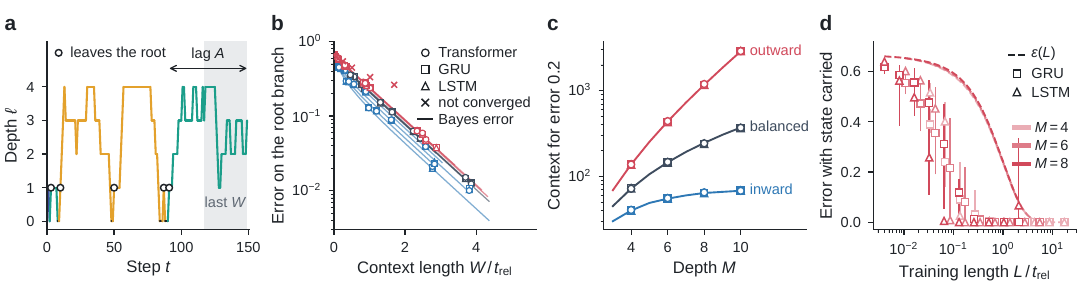}
\caption{\textbf{The context length required by machine learning models.} \textbf{a,}~One observation stream (outward bias, \(M=4\)): depth against step, coloured by root branch. Circles mark the moves that leave the root, the only observations that name the branch. The lag \(A\) is the time since the last of them; a context of the last \(W\) observations (shaded) that does not reach it leaves the branch undetermined. \textbf{b,}~Error on the root branch against context length in units of \(t_{\mathrm{rel}}\), for twelve trees (colours by regime as in Fig.~\ref{fig:r1}c) and three models (symbols, means over the random seeds; crosses, the one run that did not converge); lines are the Bayes error \(\varepsilon (W)\) of each tree. \textbf{c,}~Context needed for an error of 0.2 against depth: exact values (lines, \(M=3\) to 10) and values measured for the models (symbols). \textbf{d,}~Error of the GRU and the LSTM along streams with the hidden state carried, after training on trajectories of \(L\) observations (outward bias; \(M=4\), 6 and 8, light to dark); dashed lines are \(\varepsilon (L)\), the Bayes error of a context of \(L\) observations. In \textbf{c} and \textbf{d}, symbols are means over five seeds and bars run from the smallest to the largest seed value.}\label{fig:r3}
\end{figure*}

The remaining experiments ask what this memory requires of a system that observes the walk. At each step the model receives the current depth and the move just made. The move that leaves the root names the branch entered, and no later observation repeats it (Fig.~\ref{fig:r3}a); the task is to output the current root branch. A context of the last \(W\) observations determines the branch only if the walk left the root within it, so the Bayes error is \(\varepsilon (W)=(1-1/b_{0})\,q(W)\), where \(q(W)\) is the stationary probability that a walk away from the root has stayed away for \(W\) steps (equation~\eqref{eq:m22} in Methods). Such a walk evolves by the root-contrast block \(Q_{M}^{(0)}\), so \(\varepsilon (W)\) decays at the rate \(g_{\mathrm{full}}\) of \thmref{Theorem}{thm:main-gap}, and \(t_{\mathrm{rel}}\) sets the context that the task requires.

We trained a decoder-only Transformer \cite{m28}, a GRU \cite{m29} and an LSTM \cite{m30} on twelve trees (\(b_{0}=3\), \(b_{\ell }=2\); \(M=4\), 6, 8 and 10 under outward, balanced and inward bias; \(t_{\mathrm{rel}}\) from 42 to 2,416 steps), with five random seeds each, and measured their error at every context length up to 8,192 (Methods). In 179 of the 180 runs the error follows \(\varepsilon (W)\) with no fitted parameter: the largest deviation over 3,356 bins of context length is 0.019 (Fig.~\ref{fig:r3}b); the remaining run, a Transformer on the deepest outward tree, did not converge. The context needed for an error of 0.2 follows the three regimes of \thmref{Corollary}{cor:main-regimes}: between \(M=4\) and \(M=10\) it grows from 138 to 2,888 observations under outward bias, from 72 to 372 under balanced bias and from 40 to 68 under inward bias, values that the models reproduce within 6\% (Fig.~\ref{fig:r3}c).

The bound applies to a context, not to a state that is carried forward. Run along streams of 32,768 steps without a reset, the GRU and the LSTM erred on fewer than one position in \(10^{4}\) in each of 120 runs. They acquire this state from training trajectories shorter than the memory it holds. On outward trees with \(t_{\mathrm{rel}}\) of 119, 372 and 987 steps, every seed of the LSTM errs on fewer than 1\% of positions after training on trajectories of 32, 64 and 128 observations, and every seed of the GRU after 128, 256 and 512, lengths at which the Bayes error of a context is 0.22 to 0.58 (Fig.~\ref{fig:r3}d).

\subsection{The slowest mode under a progress objective}

\begin{figure*}[t]
\centering
\includegraphics[width=\textwidth]{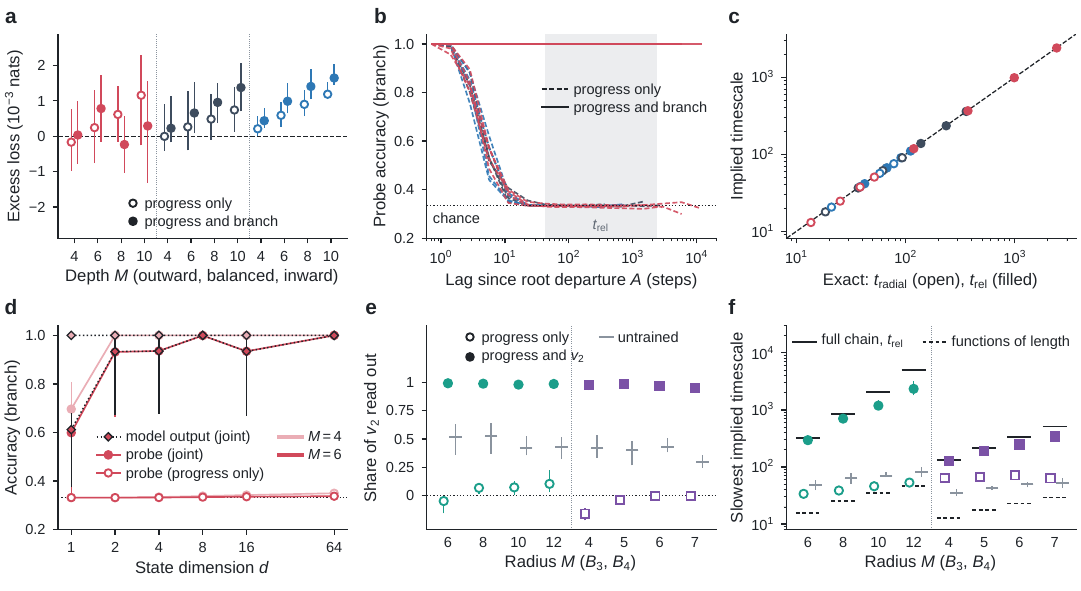}
\caption{\textbf{The slowest mode under a progress objective.} \textbf{a,}~Loss of the GRU on the next depth minus its exact optimum, the entropy rate of the depth chain, on twelve trees (colours by regime as in Fig.~\ref{fig:r1}c), after training on the next depth only (open) or on the next depth and the root branch (filled); here and in \textbf{c}--\textbf{f}, symbols are means over five seeds and bars run from the smallest to the largest seed value. \textbf{b,}~Accuracy of a linear probe of the root branch on the hidden state, against the lag since the walk left the root (dashed, progress only; solid, joint); the band spans the relaxation times of the twelve trees. \textbf{c,}~Implied timescale of the hidden state against the exact relaxation time of the depth chain (open, progress only) or of the full chain (filled, joint); the dashed line marks equality. \textbf{d,}~A recurrent state of \(d\) dimensions (outward bias; \(M=4\), light; \(M=6\), dark): accuracy of the probe after progress-only (open circles) and joint (filled circles) training, and of the model's own branch output after joint training (diamonds); dotted lines in \textbf{b} and \textbf{d} mark chance. \textbf{e,}~Share of the variance of the slowest eigenvector \(v_{2}\) that a linear read-out recovers, on held-out elements, from encoders of eight braid balls trained on future length only (open), on future length and \(v_{2}\) (filled) or not at all (grey bars). \textbf{f,}~Slowest implied timescale of the same representations, with the relaxation time of the full chain (solid lines) and the implied timescale of the functions of length (dashed lines).}\label{fig:r4}
\end{figure*}

On the tree the walk is lumpable onto depth \cite{m16}: depth is itself a Markov chain, and its best prediction uses the current depth alone. An objective that scores progress therefore gives no reason to retain the branch. We trained the GRU on the twelve trees under two objectives: predict the next depth (progress only), or predict the next depth and output the branch (joint). Both attain the optimal loss on the next depth, the entropy rate of the depth chain, to within 0.003 nats in all 120 runs (Fig.~\ref{fig:r4}a).

The hidden states differ. A linear probe \cite{m41} reads the branch from the jointly trained state without error at every lag in all 60 runs. From the progress-trained state the same probe is nearly exact at the step that leaves the root (accuracy at least 0.998) and at chance 32 steps later (0.32 to 0.36 at lags of 32 to 255; Fig.~\ref{fig:r4}b). The implied timescale of the hidden state, estimated from its canonical correlations with later states of the walk (Methods), is 0.95 to 1.03 times \(t_{\mathrm{rel}}\) after joint training and 0.93 to 1.02 times \(t_{\mathrm{radial}}=1/g_{\mathrm{radial}}\) after progress-only training (Fig.~\ref{fig:r4}c). The two objectives thus select the two timescales of \thmref{Theorem}{thm:main-gap}. Capacity does not account for the difference: with a recurrent state of \(d\) dimensions, the probe stays at chance under the progress objective for every \(d\) from 1 to 64, whereas under the joint objective the model outputs the branch at \(M=4\) for every \(d\) and at \(M=6\) in 22 of the 25 runs with \(d\geq 2\) (Fig.~\ref{fig:r4}d).

In braid balls length is not a Markov chain. The slowest eigenvector \(v_{2}\) is nevertheless orthogonal to every function of length (Supplementary Fig.~\ref{fig:m4}a) and, by reversibility, to the conditional expectation of any function of future length, so a progress objective carries no signal about \(v_{2}\) at any horizon. We trained encoders of the elements of eight balls of \(B_{3}\) and \(B_{4}\) to predict the distribution of the length 1 to 32 steps ahead, with or without \(v_{2}\) as a further target (Methods). A linear read-out recovers at least 93\% of the variance of \(v_{2}\) from the jointly trained representations and at most 22\% from the progress-trained ones, less than the 25\% to 64\% carried by untrained encoders (Fig.~\ref{fig:r4}e). The slowest implied timescale of a progress-trained representation is 1.1 to 5.7 times that of the functions of length and 1.8 to 97 times shorter than \(t_{\mathrm{rel}}\), whereas the jointly trained representations reach 37\% to 98\% of \(t_{\mathrm{rel}}\) (Fig.~\ref{fig:r4}f). Outside the lumpable case a progress-trained representation thus retains more than length and still omits the slowest mode.

\subsection{LLM agents with a finite context}

\begin{figure*}[t]
\centering
\includegraphics[width=\textwidth]{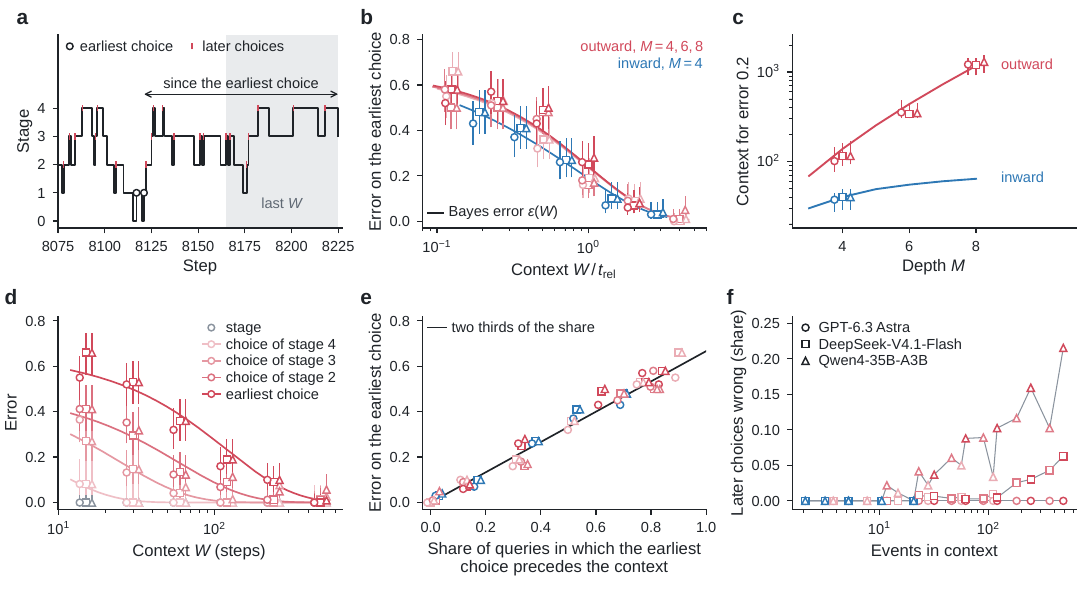}
\caption{\textbf{LLM agents with a finite context.} \textbf{a,}~The last 150 steps of one task (outward bias, \(M=4\)): stage against step. Circles mark the events that carry the earliest choice and ticks those that carry the choices of deeper stages. A context of the last \(W\) steps (shaded) that does not reach the last circle leaves the earliest choice undetermined. \textbf{b,}~Error on the earliest choice against the context length in units of \(t_{\mathrm{rel}}\), for four trees (colours; \(M=4\), 6 and 8 from light to dark) and three models (symbols as in \textbf{f}; bars, 95\% Wilson intervals over 100 histories); lines are the Bayes error \(\varepsilon (W)\) of each tree. \textbf{c,}~Context needed for an error of 0.2 against depth: exact values (lines, \(M=3\) to 8) and values interpolated from \textbf{b} (symbols; bars, 95\% intervals from resampling). \textbf{d,}~Outward tree of depth 4: error on the stage (grey) and on the choice of each stage, with the Bayes error \(\varepsilon _{\ell }(W)\) of each choice (lines). \textbf{e,}~Error on the earliest choice of every model, tree and context length against the share of its queries in which the event that carries this choice precedes the context; the line is two thirds of that share. \textbf{f,}~Share of choices of deeper stages returned wrongly among those whose event was in context, against the number of events in context; one symbol per model, tree and context length.}\label{fig:r5}
\end{figure*}

The system around an LLM agent decides how much of the interaction history the model receives. We cast the walk as a task for such an agent (Fig.~\ref{fig:r5}a). The task moves through stages 0 to \(M\), forward or back, and its stage is the depth of the walk. On entering stage \(\ell\) it makes a choice, among three alternatives at stage 1 and two at each deeper stage, which stays in force until the task falls back below that stage; the choice of stage 1 is the root branch. The environment returns an event at every change of stage, so a choice in force appears once in the history, at the last entry into its stage. A context of the last \(W\) steps loses the choice of stage \(\ell\) at the relaxation time \(t_{\ell }\) of the contrast block \(Q_{M}^{(\ell -1)}\) (Methods). Interlacing orders these times as in Fig.~\ref{fig:r1}b: the earliest choice is lost last, at \(t_{1}=t_{\mathrm{rel}}\), with Bayes error \(\varepsilon (W)\).

GPT-6.3 Astra, DeepSeek-V4.1-Flash and Qwen4-35B-A3B received the last \(W\) steps of the same 2,200 histories, at 22 context lengths on outward trees of depth 4, 6 and 8 and an inward tree of depth 4, and returned the stage and every choice in force in one tool call (Methods). With no fitted parameter, \(\varepsilon (W)\) lies inside the 95\% interval of the measured error on the earliest choice at all 22 context lengths for GPT and DeepSeek and at 20 for Qwen (Fig.~\ref{fig:r5}b). An error of 0.2 requires 138, 438 and 1,173 steps on the outward trees and 40 on the inward tree; the measured contexts are 73\% to 111\% of these values (Fig.~\ref{fig:r5}c).

Choices are lost in the order of the spectrum, and progress is not lost: each model returned the stage correctly in all 2,200 queries. On the outward tree of depth 4, where \(t_{\ell }\) is 119, 59, 25 and 8 steps for stages 1 to 4, a context of 30 steps left every model without error on the choice of stage 4 and with an error of 52\% to 53\% on the earliest choice (Fig.~\ref{fig:r5}d).

Nearly all of the error is accounted for by the position of one event. When the event that carries the earliest choice lay within the context (1,208 queries), GPT and DeepSeek were never wrong and Qwen was wrong 14 times; when it preceded the context (992 queries), the models were right in 35\%, 32\% and 32\% of queries. Apart from those 14 queries, the error is two thirds of the share of queries in which this event precedes the context (Fig.~\ref{fig:r5}e). The models differ in how reliably they use what the context contains \cite{m38}: of 5,286 later choices whose event was in context, GPT returned none wrongly, DeepSeek 1.7\% and Qwen 8.6\%, rising to 6\% and 22\% in contexts of about 490 events (Fig.~\ref{fig:r5}f).

\subsection{Selection by relaxation time and model-maintained state}

\begin{figure*}[t]
\centering
\includegraphics[width=\textwidth]{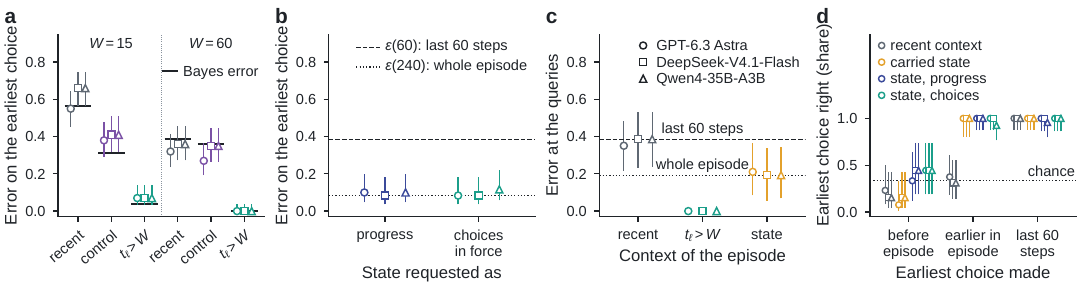}
\caption{\textbf{Selection by relaxation time and model-maintained state.} All panels: outward tree of depth 4, symbols by model as in \textbf{c}. \textbf{a,}~Error on the earliest choice when the same number of events is selected as the most recent events (recent), as events of the deepest stages followed by recent events (control) or as the events that carry the choices with \(t_{\ell }>W\) followed by recent events (\(t_{\ell }>W\)), for the event counts of \(W=15\) and \(W=60\); 100 histories, bars are 95\% Wilson intervals and horizontal marks the Bayes error of each selection (0.565, 0.312 and 0.039 for \(W=15\); 0.387, 0.360 and below 0.001 for \(W=60\)). \textbf{b,}~Error after the model compressed its history into a state of bounded length every 60 steps of a 240-step episode, with the state requested as progress or as the choices in force (60 episodes); lines are the Bayes errors \(\varepsilon (60)\) of the last 60 steps and \(\varepsilon (240)\) of the whole episode. \textbf{c,}~Error at the queries of 20 episodes in which the model acts at every event, with the last 60 steps of its calls as context (recent), with the event of the earliest choice retained (\(t_{\ell }>W\)) or with a state carried by the model (state); bars are 95\% intervals from resampling episodes, and lines are \(\varepsilon (60)\) and the mean of \(\varepsilon (80)\), \(\varepsilon (160)\) and \(\varepsilon (240)\). \textbf{d,}~Share of answers with the right earliest choice, by when that choice was made: before the episode, during the episode but before its last 60 steps, or within them; the dotted line marks chance.}\label{fig:r6}
\end{figure*}

An error set by which events are in context is removed by selecting them by how long their content stays in force. We gave each model the same number of events selected in three ways: the most recent events; the events that carry the choices with \(t_{\ell }>W\), followed by recent events; and, as a control, the same number of events from the deepest stages, followed by recent events (Methods). With the three events of a 15-step context, the error on the earliest choice was 0.55 to 0.66 for the most recent events, 0.38 to 0.41 for the control and 0.07 for the selection by \(t_{\ell }\); with the 14 events of a 60-step context it was 0.32 to 0.36, 0.27 to 0.35 and zero (Fig.~\ref{fig:r6}a).

The models also keep the earliest choice when they maintain a state of their own. Over episodes of 240 steps, each model compressed its history every 60 steps into a state of bounded length and answered the final query from this state and the last 60 steps. Whether the state was requested as the progress of the task or as the choices in force, the model erred on the earliest choice in 5 to 7 of 60 episodes, near \(\varepsilon (240)=0.084\) and far below \(\varepsilon (60)=0.386\) (Fig.~\ref{fig:r6}b). In 20 further episodes each model acted at every event with one tool call and was queried at steps 80, 160 and 240, with the last 60 steps of its own calls as context. Its error on the earliest choice was then 0.35 to 0.39. It was zero at all 57 queries when the event that carries this choice was retained, and 0.19 to 0.21 when the model carried a state that it could rewrite at every call, against a Bayes error of 0.192 for the whole episode (Fig.~\ref{fig:r6}c).

The states written by the models carried the earliest choice when it had been made during the episode but before the last 60 steps: the answer was right in all 27 such episodes under either request (25 for Qwen under the second) and at all 16 such queries with a carried state, against 5 or 6 of 16 without one (Fig.~\ref{fig:r6}d). What is lost and what restores it are thus the same event, the one whose content relaxes most slowly.

\section{Discussion}

A coarse coordinate can be stationary while the system retains a much longer memory in directions orthogonal to every function of it. On spherically symmetric trees this is exact: the spectrum is known in full, the slowest mode is the contrast between root branches in every bias regime, and a two-sided Hardy bound reads its relaxation time from the geometry. Heterogeneous branching leaves the bound in force, and in Cayley balls of \(B_{3}\) and \(B_{4}\), where relations merge histories and close cycles, the slowest eigenvector remains orthogonal to length. The same relaxation times set the context that machine learning models need, separate what a progress objective retains from what it discards, and give, with no fitted parameter, the rate and the order in which LLMs lose the choices of a long-horizon task.

The tree results combine three established ingredients: the control of mixing by state-space geometry \cite{m1,m2}, Jacobi decompositions of spherically homogeneous graphs \cite{m8,m9} and discrete Hardy inequalities \cite{m10,m11}. They agree with projection-based statistical mechanics \cite{m15}, lumpability theory \cite{m16} and variational, information-bottleneck, predictive-state and causal-state accounts of future-relevant information \cite{m17,m3,m4,m18}. The addition is a solvable case in which a coarse coordinate is orthogonal to the eigenfunction that controls the longest memory, with two-sided bounds on its duration.

In the machine learning models and in the LLMs, the loss leaves no trace in the quantities usually monitored. A recurrent state trained on progress reaches the optimal loss without the branch, and an LLM with a finite context returns the stage and the most recent choices correctly while it guesses the earliest. Up to rare errors on events in context, the error of each model is two thirds of the probability that the relevant event precedes the context, so it is fixed before any model is chosen. The remedy follows from the same quantity: an event has to stay in context for as long as its content remains in force.

Block diagonalization requires spherical symmetry, and reversibility with one-half laziness makes the spectral gap the appropriate quantity; non-reversible dynamics may require singular-value or pseudospectral analysis. The braid evidence covers balls up to radius 14 for \(B_{3}\) and 8 for \(B_{4}\). The machine learning models are small, and the task given to the LLMs is generated by the same walk, was run with three LLMs without reasoning tokens and includes only 20 episodes in which the model acts at every event. Here the relaxation times \(t_{\ell }\) are known; in a deployed task they would have to be estimated.

Graphs of finite cone type and controlled perturbations of spherical symmetry could show when mergers preserve the bottleneck at the root, and slow eigenfunctions estimated from trajectories with variational methods \cite{m17,m47} would indicate what the memory of an agent must keep. Confinement guarantees a stationary law, and equilibration of a marginal guarantees marginal stationarity; whether a system, a model or an agent has forgotten its past is decided by the slowest mode of the full dynamics.

\section{Methods}\label{sec:m-methods}

\subsection{Coarse projection of a reversible chain}\label{sec:m-spectral-criterion-for-a-coarse-coordinate}

Let \(\Omega\) be a finite state space and let \(P\) be a lazy reversible Markov operator with stationary distribution \(\pi\), regarded as a self-adjoint operator on \(L^{2}(\pi )\). A coarse coordinate is a map \(\phi :\Omega \to Y\), with stationary coarse distribution \(\Pi (y)=\sum_{x:\phi (x)=y}\pi (x)\). Define the pullback \(C:L^{2}(\Pi )\to L^{2}(\pi )\) and its adjoint by

\begin{equation}
\begin{gathered}
(Cf)(x)=f(\phi(x)),\\
(C^\ast u)(y)=\frac{1}{\Pi(y)}\sum_{x:\phi(x)=y}\pi(x)u(x).
\end{gathered}
\tag{4}\label{eq:m13}
\end{equation}

The map \(C\) is an isometry, \(C^{\ast }C=I\), and

\begin{equation}
\mathsf{\Pi}_\phi=CC^\ast,\qquad P_\phi=C^\ast PC
\tag{5}\label{eq:m14}
\end{equation}

are respectively the orthogonal projection onto functions constant on the fibres of \(\phi\) and the equilibrium coarse operator. The latter is stochastic and reversible with respect to \(\Pi\). It equals the projected Markov dynamics when the partition is strongly lumpable and is, in general, an equilibrium Galerkin projection.

For any linear coarse operator \(K\) and any \(f\in L^{2}(\Pi )\),

\begin{equation}
\begin{aligned}
\lVert PCf-CKf\rVert_\pi^2={}&\lVert PCf-CP_\phi f\rVert_\pi^2\\
&+\lVert C(P_\phi-K)f\rVert_\pi^2.
\end{aligned}
\tag{6}\label{eq:m15}
\end{equation}

The terms on the right are orthogonal because \(CP_{\phi }f=\mathsf{\Pi}_{\phi }PCf\). Thus \(P_{\phi }\) is the unique \(L^{2}(\pi )\)-optimal one-step predictor whose output remains in the coarse observable subspace; this statement holds whether or not an out-of-equilibrium coarse trajectory is Markovian.

Let \(g_{\mathrm{full}}=1-\lambda _{2}(P)\) and \(g_{\phi }=1-\lambda _{2}(P_{\phi })\). Rayleigh--Ritz restriction gives

\begin{equation}
\begin{gathered}
g_\phi=\inf_{\substack{f\perp1\\f\ne0}}
\frac{\langle Cf,(I-P)Cf\rangle_\pi}{\lVert Cf\rVert_\pi^2}
\geq g_{\mathrm{full}},\\
t_\phi:=\frac{1}{g_\phi}\leq\frac{1}{g_{\mathrm{full}}}=t_{\mathrm{rel}}.
\end{gathered}
\tag{7}\label{eq:m16}
\end{equation}

The second eigenvalue of \(P_{\phi }\) thus approximates that of \(P\) from below, as in the variational principle for reversible dynamics \cite{m17}, and the relaxation time \(t_{\phi }\) of the projected dynamics underestimates the relaxation time \(t_{\mathrm{rel}}\) of the full dynamics by the factor \(t_{\mathrm{rel}}/t_{\phi }=g_{\phi }/g_{\mathrm{full}}\). To identify which slow eigenfunctions the projection misses, fix a timescale \(\tau\) and let \(E_{\tau }\) have \(L^{2}(\pi )\)-orthonormal columns spanning the non-stationary eigenspace with \((1-\lambda _{i})^{-1}\geq \tau\), and write \(\mathcal{S}_{\tau }:=\operatorname{range}(E_{\tau })\). Define

\begin{equation}
\begin{aligned}
V_\phi(\tau)&=\lambda_{\min}\!\left(E_\tau^\ast\mathsf{\Pi}_\phi E_\tau\right)\\
&=\inf_{\substack{v\in\mathcal{S}_\tau\\\lVert v\rVert_\pi=1}}
\lVert\mathsf{\Pi}_\phi v\rVert_\pi^2.
\end{aligned}
\tag{8}\label{eq:m17}
\end{equation}

Thus \(V_{\phi }(\tau )\) is the smallest squared projection of a unit vector of the slow eigenspace onto functions of \(\phi\). A value of zero means that some direction in the slow subspace is orthogonal to every function of \(\phi\); a value of one means that the selected slow subspace is retained. If \(\mathcal{S}_{\tau }=\operatorname{span}\{v_{2}\}\)---in particular, when \(\lambda _{2}\) is simple and \(\tau\) lies strictly between the relaxation times of \(\lambda _{2}\) and \(\lambda _{3}\)---equation~\eqref{eq:m17} reduces to the squared projection \(\Vert \mathsf{\Pi}_{\phi }v_{2}\Vert _{\pi }^{2}\).

Equations \eqref{eq:m13}--\eqref{eq:m16} rest on standard con\-di\-tional-ex\-pec\-ta\-tion, Galerkin and Rayleigh--Ritz arguments \cite{m15,m16,m17}. The comparison used here combines the factor \(t_{\mathrm{rel}}/t_{\phi }\) with the squared projection \(V_{\phi }(\tau )\) of a timescale-selected slow subspace, and we evaluate both from the tree-sector decomposition or from the spectra of finite braid balls. In the tree analysis \(\phi\) is depth and \(g_{\phi }=g_{\mathrm{radial}}\); in the braid analysis \(\phi (g)=|g|_{S}\) and \(g_{\phi }=g_{\mathrm{length}}\). The same construction applies to a learned representation once its transition operator and slow subspace are estimated from held-out trajectories.

\subsection{Spherically symmetric tree model}\label{sec:m-spherically-symmetric-tree-model}

For a branching profile \((b_{0},\ldots ,b_{M-1})\), every level-\(\ell\) vertex has \(b_{\ell }\) children. The analytical class assigns total child-directed probability \(u_{\ell }>0\), shared equally among those children, and parent-directed probability \(d_{\ell }>0\), with the remainder held on the diagonal. Per-vertex reversible weights obey \(w_{\ell }u_{\ell }/b_{\ell }=w_{\ell +1}d_{\ell +1}\). We assume stochasticity and at least one-half laziness; branching and rates may vary with level. The reported computations use the symmetric Metropolis specialization: every directed edge receives proposal probability \(p_{\star }=(1-\eta )/(1+\max _{\ell }b_{\ell })\), unused proposal mass, rejected moves and boundary proposals become self-loops, and acceptance targets \(e^{-\alpha \ell }\) per vertex. The proofs use only the resulting reversible totals \(u_{\ell }\) and \(d_{\ell +1}\).

Shell \(\ell\) holds \(N_{\ell }=\prod_{j<\ell }b_{j}\) states, and the stationary depth law is

\begin{equation}
\Pi_\ell=Z_M^{-1}N_\ell e^{-\alpha\ell}.
\tag{9}\label{eq:m2}
\end{equation}

with growth entropy \(h=\lim _{M\to \infty }M^{-1}\log N_{M}\). For the contrast between root branches, define the reversible depth masses \(\nu_{j}\), the depth ratios \(r_{\ell}\) and the edge conductances \(c_{j}\)

\begin{equation}
\begin{gathered}
\nu_1=1,\quad \nu_j=\prod_{\ell=1}^{j-1}r_\ell,\quad r_\ell=\frac{u_\ell}{d_{\ell+1}},\\
c_0=d_1,\qquad c_j=\nu_j u_j.
\end{gathered}
\tag{10}\label{eq:m6}
\end{equation}

and, for a cut at depth \(m\), the cumulative resistance to the cut, the stationary volume beyond it and their maximal product

\begin{equation}
\begin{gathered}
\mathcal{R}_m=\sum_{j=1}^{m}c_{j-1}^{-1},\qquad \mathcal{V}_m=\sum_{j=m}^{M}\nu_j,\\
B_M=\max_{1\leq m\leq M}\mathcal{R}_m\mathcal{V}_m.
\end{gathered}
\tag{11}\label{eq:m7}
\end{equation}

The four periodic profiles were regular \((5)\), period two \((3,7)\), period three \((2,5,9)\) and period seven \((3,\allowbreak 4,\allowbreak 7,\allowbreak 5,\allowbreak 2,\allowbreak 8,\allowbreak 6)\), each with root degree six. Depths were \(M=6,\allowbreak 8,\allowbreak 12,\allowbreak 16,\allowbreak 24,\allowbreak 32,\allowbreak 48,\allowbreak 64,\allowbreak 96,\allowbreak 128\). For each profile, \(\alpha\) was placed 0.45 below, at and 0.45 above its mean log-branching entropy. The non-periodic test fixed \(b_{0}=6\) and used seed 20260821 to draw 32 independent interior branching sequences of length 95 (96 levels including the root), with entries uniform on the integers 2 through 9. For each depth-\(M\) prefix, the reference growth entropy was \(h_{M}^{\mathrm{int}}=(M-1)^{-1}\sum_{\ell =1}^{M-1}\log b_{\ell }\), and the same three offsets were applied. Every draw was retained.

\subsection{Spectra and numerical precision}\label{sec:m-spectra-and-numerical-precision}

Radial and contrast Jacobi blocks were symmetrized in their reversible measures and diagonalized as real symmetric tridiagonal matrices. A full 34-state heterogeneous-tree operator independently validates eigenvalues and multiplicities. Balanced-regime slopes are ordinary least-squares fits of \(\log g_{\mathrm{full}}\) against \(\log M\) for \(M\geq 16\); outward slopes fit \(\log g_{\mathrm{full}}\) against \(M\) over resolved \(M\geq 16\) values. Fits summarize finite-size convergence; the Hardy check uses the interval of equation~\eqref{eq:m8}. If the upper bound \(1/B_{M}\) is below \(10^{-13}\) per step, the gap is reported as the rigorous interval \([1/(4B_{M}),1/B_{M}]\).

\subsection{Stratified Monte Carlo validation}\label{sec:m-stratified-monte-carlo-validation}

The four profile/regime pairs at \(M=7\) each used seeds 20260803--20260810 and 8,000 trajectories per seed. Initial depth masses equal their stationary values, with all non-root mass assigned to root branch zero. Trajectories were allocated across non-zero initial strata by the largest-remainder rule and recombined using the theoretical stratum weights. At 25 fixed step counts, the within-replicate variance estimator was

\begin{equation}
\widehat{\operatorname{Var}}\{\widehat{m}(t)\}=\sum_a p_a^2\,s_a^2(t)/n_a,
\tag{12}\label{eq:m18}
\end{equation}

where \(p_{a}\), \(n_{a}\) and \(s_{a}^{2}(t)\) are the stratum weight, allocated count and sample variance. Eight replicate estimates were averaged and their independent variances summed before division by \(8^{2}\). Trajectories are independent between seeds and reused across time within each seed, so the Bonferroni normal threshold serves as a conservative within-case diagnostic.

\subsection{Braid enumeration and boundary rules}\label{sec:m-exact-braid-enumeration-and-reversible-caps}

Primary breadth-first searches use \(\{\sigma _{i}^{\pm 1}\}\). Robustness searches use the symmetric BKL set \(\{a_{ij}^{\pm 1}:1\leq i<j\leq n\}\), where

\begin{equation}
a_{ij}=\sigma_{j-1}\cdots\sigma_{i+1}\sigma_i\sigma_{i+1}^{-1}\cdots\sigma_{j-1}^{-1}.
\tag{13}\label{eq:m19}
\end{equation}

The generating set defines both the ball and geodesic depth. For \(B_{3}\), two words are equal if they have the same standard integral \(2\times 2\) matrix and the same exponent sum; the latter separates the central kernel. For \(B_{4}\), equality uses the freely reduced images of four free generators under Artin's faithful action \cite{m14}. Tests cover inverses, braid relations, distant commutation and the independent \(B_{3}\) check.

On the geodesic ball \(\mathcal{C}_{M}(B_{n})=\{g\in B_{n}:|g|_{S}\leq M\}\), the generator-reflecting rule is the lazy Metropolis chain

\begin{equation}
\begin{gathered}
\pi_M(g)=Z_M^{-1}e^{-\alpha|g|_S},\\
P(g,gs)=\frac{1-\eta}{|S|}\min\!\left\{1,e^{-\alpha(|gs|_S-|g|_S)}\right\},
\end{gathered}
\tag{14}\label{eq:m12}
\end{equation}

where \(\eta =1/2\) is the holding probability and the off-diagonal entry applies whenever \(gs\in \mathcal{C}_{M}\); rejected and out-of-ball proposals stay at \(g\). In the induced-neighbour rule, \(g\) proposes uniformly among its \(d_{g}\) in-ball generator edges and accepts \(g\to g'\) with

\begin{equation}
A(g,g')=\min\{1,\exp[-\alpha(|g'|_S-|g|_S)]d_g/d_{g'}\}.
\tag{15}\label{eq:m20}
\end{equation}

Both rules target the same per-element stationary law and use \(\eta =1/2\).

\subsection{Braid spectra and coarse projection}\label{sec:m-braid-spectra-and-coarse-projection}

Sparse matrices were transformed to \(D_{\pi }^{1/2}PD_{\pi }^{-1/2}\) and checked for symmetry. The largest eigenpairs were computed with a deterministic start vector and a tolerance of \(2\times 10^{-10}\). For \(\phi (g)=|g|_{S}\), equation~\eqref{eq:m14} was evaluated from stationary fluxes as

\begin{equation}
P_\phi(\ell,m)=\Pi_\ell^{-1}\sum_{\substack{|g|_S=\ell\\|g'|_S=m}}\pi(g)P(g,g').
\tag{16}\label{eq:m21}
\end{equation}

The resulting dense operator was diagonalized. We report the squared \(L^{2}(\pi )\) projections of the slow eigenvector onto functions of geodesic length and of exponent sum. Values below \(10^{-16}\) are reported as numerical nulls. A sweep over each slow eigenfunction records its best conductance cut. Each run also records detailed-balance and eigen-residuals, matrix non-zero counts, storage and solver time. \(B_{3}\) Artin uses the growth entropy \(h=\log 2\) \cite{m7}; \(B_{4}\) Artin and both BKL controls use finite-size estimates of \(h\). The three values of \(\alpha\) are \(h-0.40\), \(h\) and \(h+0.40\). This fixed offset defines a descriptive finite-ball contrast, and all braid conclusions refer to the reported finite designs.

\subsection{Bayes error of a finite context}\label{sec:m-observation-streams-and-exact-window-error}

The machine learning models and the LLMs observe the tree walk with \(b_{0}=3\) and \(b_{\ell }=2\) for \(\ell \geq 1\), started from its stationary law. Call the child entered at depth \(\ell\) the choice of level \(\ell\); it has \(\kappa _{1}=b_{0}\) or \(\kappa _{\ell }=b_{\ell -1}\) alternatives, the choice of level 1 is the root branch, and a choice is observed only at the step that makes it. A context of the last \(W\) steps contains the choice of level \(\ell\) now in force unless the walk has stayed at depth \(\ell\) or deeper throughout them; in that case the subtrees below a vertex of depth \(\ell -1\) are exchangeable and the posterior over the alternatives is uniform. Let \(Q_{\ell }\) be the transition matrix restricted to the states of depth at least \(\ell\) and \(\tilde{\pi }_{\ell }\) the stationary law conditioned on them. The Bayes error of the choice of level \(\ell\) given the last \(W\) steps is

\begin{equation}
\varepsilon_{\ell}(W)=\left(1-\frac{1}{\kappa_{\ell}}\right)q_{\ell}(W),\qquad
q_{\ell}(W)=\tilde{\pi}_{\ell}^{\top}Q_{\ell}^{W}\mathbf{1},
\tag{17}\label{eq:m22}
\end{equation}

in which \(q_{\ell }(W)\) is the stationary probability that a walk at depth \(\ell\) or deeper has stayed there for \(W\) steps. For the root branch we write \(\varepsilon (W)=\varepsilon _{1}(W)\) and \(q(W)=q_{1}(W)\). On functions of depth \(Q_{\ell }\) acts as the contrast block \(Q_{M}^{(\ell -1)}\), so \(\varepsilon _{\ell }(W)\) decays at the relaxation time \(t_{\ell }=1/(1-\lambda _{\max }(Q_{M}^{(\ell -1)}))\) of that block. In particular \(\varepsilon (W)\) decays as \((1-g_{\mathrm{full}})^{W}\), and interlacing gives \(t_{\mathrm{rel}}=t_{1}\geq t_{2}\geq \cdots \geq t_{M}\) (Supplementary Sec.~\ref{note:bayes}).

The walk is lumpable onto depth \cite{m16}, so for \(\phi\) the depth the operator \(P_{\phi }\) of equation~\eqref{eq:m14} is the transition matrix of the depth chain. The smallest expected log loss of a predictor of the next depth is its entropy rate \cite{m42},

\begin{equation}
H_\phi=-\sum_{\ell}\Pi_\ell\sum_{m}P_\phi(\ell,m)\log P_\phi(\ell,m).
\tag{18}\label{eq:m23}
\end{equation}

\subsection{Machine learning models and training}\label{sec:m-machine-learning-models}

The models were trained on twelve trees, \(M=4,\allowbreak 6,\allowbreak 8,\allowbreak 10\) with \(\alpha =\log 2-0.4\), \(\log 2\) and \(\log 2+0.4\). At each step a model receives one token that encodes the depth and the move made: stay, inward, or outward to child \(j\). On leaving the root \(j\) is the root branch; deeper in the tree \(j\) is drawn uniformly, so the root branch is the only choice to be remembered. The target is the root branch of the current vertex, and steps at the root are not scored.

The Transformer \cite{m28} is decoder-only, with two layers of width 64, four heads and a relative-position bias on the attention scores in place of positional embeddings \cite{m31}. The GRU \cite{m29} and the LSTM \cite{m30} have one layer of 64 units. In the experiment on the dimension of the recurrent state, the 64 units of the GRU are compressed to \(d\) numbers between consecutive steps, so that these \(d\) numbers are all that is carried forward.

All models were trained with Adam \cite{m32} on freshly sampled trajectories of the walk that start from the stationary law with an empty state, so that step \(k\) of a trajectory has a context of exactly \(k\) observations. The trajectory length was the power of two at or above \(2.5\,t_{\mathrm{rel}}\), up to 4,096 for the Transformer and 8,192 for the GRU and the LSTM; it was limited to 2,048 in the comparison of objectives and set to 256 in the experiment on the state dimension. The progress objective is the log loss on the next depth, and the joint objective adds the loss on the root branch. The training budget was \(3.2\times 10^{7}\) observations (\(6.4\times 10^{7}\) for the Transformer); runs that had not converged at this budget, namely those on the outward tree with \(M=10\) and the jointly trained runs on the outward trees with \(M=8\) and 10, were trained with four times as many. Every configuration was run with five random seeds (Supplementary Table~\ref{tab:l2setup}).

The error as a function of context length was measured on 8,192 fresh trajectories and grouped in logarithmic bins. The context needed for an error of 0.2 was interpolated between adjacent bins, linearly in the error and in the logarithm of the context length. The GRU and the LSTM were also evaluated with the hidden state carried along 128 streams of 32,768 steps, after a burn-in of \(\min (4t_{\mathrm{rel}},16{,}384)\) steps.

\subsection{Linear probe and implied timescale}\label{sec:m-context-length-error-linear-probe-and-predictive-timescale}

The linear probe \cite{m41} is a least-squares read-out of the root branch from the hidden state (the 64 units, or the \(d\) carried numbers), fitted on 64 streams and tested on the other 64. Let \(\rho _{k}\) be the largest canonical correlation \cite{m33} between the hidden state at step \(t\) and the indicator functions of the state of the walk at step \(t+k\). The implied timescale \cite{m17,m43} of the hidden state is

\begin{equation}
\hat{t}=\frac{\tau}{\log(\rho_{\tau}/\rho_{2\tau})},
\tag{19}\label{eq:m24}
\end{equation}

with \(\tau\) the integer nearest to \(t_{\mathrm{radial}}=1/g_{\mathrm{radial}}\). For a hidden state that determines the state of the walk, \(\hat{t}=-1/\log (1-g_{\mathrm{full}})\); for one that determines only the depth, \(\hat{t}=-1/\log (1-g_{\mathrm{radial}})\) (Supplementary Sec.~\ref{note:bayes}).

\subsection{Encoders of braid-ball elements}\label{sec:m-encoders-of-braid-ball-elements}

For the Artin balls of \(B_{3}\) (\(M=6,8,10,12\)) and \(B_{4}\) (\(M=4,5,6,7\)) under the outward bias used for the braid spectra, each element was presented as one geodesic word and encoded by a network with two hidden layers of 256 units into 16 dimensions. Encoders were trained on all elements, weighted by the stationary law, with exact targets: the distributions of the length 1, 2, 4, 8, 16 and 32 steps ahead (progress only) and, in addition, the slowest eigenvector \(v_{2}\) (joint). The share of the variance of \(v_{2}\) recovered from a representation is the \(R^{2}\) of a stationary-weighted least-squares fit on a random half of the elements, evaluated on the other half. For a representation \(z\), let \(\rho _{z}(\tau )\) be the largest eigenvalue of its time-lagged covariance at lag \(\tau\), computed exactly under the stationary law \cite{m17}. The slowest implied timescale of \(z\) is

\begin{equation}
\hat{t}_z=-\frac{\tau}{\log\rho_z(\tau)},
\tag{20}\label{eq:m25}
\end{equation}

with \(\tau\) the integer nearest to \(1/g_{\mathrm{length}}\). The same quantity is reported for the functions of length.

\subsection{Long-horizon task for LLM agents}\label{sec:m-job-logs-and-the-exact-error-of-a-truncated-log}

The task is the tree walk used for the machine learning models, on outward trees of depth 4, 6 and 8 (\(t_{\mathrm{rel}}=119\), 372 and 987 steps) and on an inward tree of depth 4 (\(t_{\mathrm{rel}}=42\)). Its stage is the depth of the walk, and the choice of stage \(\ell\) is the choice of level \(\ell\): it is made anew at every entry into stage \(\ell\) and stays in force while the task remains at that stage or beyond. The interaction history has one event for each step at which the stage changes. An event that enters stage \(\ell\) carries the choice of that stage, and an event that returns to a lower stage carries the stage alone. The choice of stage \(\ell\) in force at a given step is therefore carried by exactly one event, that of the last entry into stage \(\ell\), and a context of the last \(W\) steps has the Bayes error \(\varepsilon _{\ell }(W)\) of equation~\eqref{eq:m22} on it, attained by returning every choice that the context contains and guessing the others. Histories were drawn from the stationary law, and queries were made at steps above stage 0. Context lengths ran in factors of two from one eighth of \(t_{\mathrm{rel}}\) to four times \(t_{\mathrm{rel}}\) on the outward trees of depth 4 and 6 and to twice \(t_{\mathrm{rel}}\) at depth 8, and from 8 to 120 steps on the inward tree, 22 in all, with 100 independent histories at each.

We used GPT-6.3 Astra (OpenAI; \texttt{gpt-6.3-astra}), DeepSeek-V4.1-Flash (DeepSeek; \texttt{deepseek-flash}) and Qwen4-35B-A3B (QwenCloud; \texttt{qwen4-35b-a3b}) through their providers' interfaces, without reasoning tokens (lowest reasoning effort for the first; reasoning disabled and temperature 0 for the other two). A query gives the model the rules of the task, its current stage and the events in context, and the model returns the state of the task, the stage and the choice of every stage up to the current one, as the arguments of one tool call \cite{m19,m20}; a choice that the context does not contain has to be guessed. The answer is scored separately on the stage and on each choice in force. All models received identical queries; the instructions and tool definitions are provided with the code.

\subsection{Context selection and model-maintained state}\label{sec:m-retention-policies-rewritten-memory-and-step-by-step-sessions}

These experiments used the outward tree of depth 4, on which \(t_{\ell }\) is 119, 59, 25 and 8 steps for stages 1 to 4. For context selection, the histories and query steps were those of the context lengths \(W=15\) and \(W=60\), and every selection contains as many events as lie in the last \(W\) steps (3.1 and 14.4 on average). Selection by relaxation time takes the events that carry the choices in force at the stages with \(t_{\ell }>W\) (stages 1 to 3 for \(W=15\); stage 1 for \(W=60\)) and completes them with the most recent events. The control takes the same number of such events from the deepest stages in force and is completed in the same way. The Bayes error of a selection, attained by guessing every choice whose event is absent, was estimated from 20,000 simulated histories.

For the state compressed by the model, 60 episodes of 240 steps were divided into four parts of 60 steps. After each of the first three parts the model received its previous state and the events of that part and returned a new state of at most 40 words. The final query was answered from the last state and the events of the fourth part. The state was requested either as the progress of the task or as the choices still in force, the earliest first, followed by recent progress.

In 20 further episodes of 240 steps the model received the events one at a time and answered each with a tool call that returns the stage reached; at steps 80, 160 and 240 it was queried for the full state of the task (57 queries above stage 0). In the first condition its context held its own calls and their results for the last 60 steps. In the second, the event that carries the earliest choice, the only one with \(t_{\ell }>60\), was retained as well, within the same number of events and also when it preceded the episode. In the third, every call could rewrite a state of the same length, which was returned to the model at all later calls. The Bayes error on the earliest choice is \(\varepsilon (60)\) for the context of the last 60 steps and \(\varepsilon (t)\) for the whole episode at step \(t\), with a mean of 0.192 over the three queries.

\subsection{Statistical analysis}\label{sec:m-intervals-and-the-content-of-written-memories}

Results of the machine learning models are means over five seeds, with the range over seeds. Error rates of the LLMs over independent histories are given with 95\% Wilson intervals \cite{m45}. The context for an error of 0.2 was interpolated linearly in \(\log W\) between the two measured context lengths that bracket it, with a 95\% interval from 2,000 binomial resamples of the measured errors. Queries of one episode are not independent, and their intervals come from 4,000 bootstrap resamples \cite{m46} of the 20 episodes. Supplementary Secs.~\ref{note:mlmodels} and \ref{note:agents} give the complete results for the machine learning models and for the LLMs.

\section*{Data availability}\label{sec:m-data-availability}

All data were generated by the calculations described in Methods. The numerical tables behind the reported values are provided with this paper as Supplementary Data and are also available in the code repository (\texttt{reference\_data}), which holds in addition the answers of the LLMs to every query (\texttt{reference\_data/agents}).

\section*{Code availability}\label{sec:m-code-availability}

The Python code that performs all calculations and draws the main figures is available at \url{https://github.com/wind-whispered/Confined-Braid-Walk}. An interactive Playground for the three models (the tree and the braid groups \(B_{3}\) and \(B_{4}\)) is hosted from the same repository at \url{https://wind-whispered.github.io/Confined-Braid-Walk/playground/}.

%\section*{Author contributions}
%
%\placeholder{Contribution statement, for example: Y.C. and Z.L. conceived the study; \ldots; both authors wrote the manuscript.}

\section*{Competing interests}
The authors declare no competing interests.

\section*{Declaration of AI use}
The authors used ChatGPT (OpenAI) for language editing and refinement. All revisions were independently reviewed and verified by the authors.

\section*{Additional information}

\textbf{Supplementary information} is available for this paper. \textbf{Correspondence and requests for materials} should be addressed to Zhenzhang Li.
% END MANUSCRIPT

% BEGIN MAIN_REFERENCES
\renewcommand{\ReferenceListID}{m}
\putbib
\end{bibunit}
% END MAIN_REFERENCES

\clearpage

% BEGIN SUPPLEMENT_SETUP
\onecolumngrid
\setcounter{section}{0}\setcounter{subsection}{0}
\setcounter{equation}{0}\setcounter{figure}{0}\setcounter{table}{0}\setcounter{theorem}{0}\renewcommand{\thetheorem}{S\arabic{theorem}}
\renewcommand{\theequation}{S\arabic{equation}}
\renewcommand{\thefigure}{\arabic{figure}}
\renewcommand{\thetable}{\arabic{table}}
\renewcommand{\figurename}{Supplementary Fig.}
\renewcommand{\tablename}{Supplementary Table}
\renewcommand{\bibsection}{\section*{Supplementary references}}
% END SUPPLEMENT_SETUP

\pdfbookmark[0]{Supplementary Information}{supplementary-information}
\begin{center}
    \large{\textbf{Supplementary Information}}
\end{center}

\begin{bibunit}
\UseBibTeXControls
% BEGIN SUPPLEMENTARY

% Contents and Terminology precede Sec. I: list them as first-level bookmarks under
% Supplementary Information (restored to the subsection level after Terminology).
\makeatletter\def\toclevel@subsection{1}\makeatother
\subsection*{Contents}

\begin{enumerate}
\renewcommand{\labelenumi}{\Roman{enumi}.}
\item \hyperref[note:tree]{Exact spectral theory of spherically symmetric trees} (\thmref{Theorem}{thm:spectrum}, \thmref{Theorem}{thm:gap})
\item \hyperref[note:hardy]{The two-sided Hardy bound and relaxation regimes} (\thmref{Theorem}{thm:hardy}, \thmref{Corollary}{cor:regimes})
\item \hyperref[note:memory]{Hidden branch memory under a stationary depth marginal}
\item \hyperref[note:numerics]{Numerical design, precision and sampler validation}
\item \hyperref[note:braidenum]{Exact enumeration of braid Cayley balls}
\item \hyperref[note:braidwalk]{Reversible braid walks and the coarse length projection} (\thmref{Proposition}{prop:shell})
\item \hyperref[note:bayes]{Bayes error of a finite context}
\item \hyperref[note:mlmodels]{Machine learning models: additional results}
\item \hyperref[note:agents]{LLM agents: additional results}
\end{enumerate}

The Supplementary Information follows the order of the main text. Sections~\ref{note:tree}--\ref{note:memory} develop the theory of the tree model: the complete spectrum and the identity of the slowest sector, the two-sided Hardy bound with its asymptotic regimes, and a preparation in which the branch memory is observable while the coarse coordinate is stationary. Section~\ref{note:numerics} gives the numerical design of the tree calculations and the comparison of the trajectory sampler with exact propagation. Sections~\ref{note:braidenum} and \ref{note:braidwalk} turn to the braid groups, first establishing exact enumeration of finite Cayley balls and then analysing reversible walks on them. The last three sections accompany the experiments on systems that observe the tree walk. Section~\ref{note:bayes} derives the Bayes error of a finite context and relates it to the contrast blocks, and Secs.~\ref{note:mlmodels} and \ref{note:agents} give the complete results for the machine learning models and for the LLMs.

The analysis concerns two families of finite reversible Markov chains. The first lives on a rooted tree whose branching depends on the level alone. This spherical symmetry makes the complete spectrum computable in closed form, and it is the setting in which the separation between coarse and full relaxation can be proved (Secs.~\ref{note:tree}--\ref{note:memory}). The second is a Metropolis walk on a finite geodesic Cayley ball of the braid group \(B_{3}\) or \(B_{4}\) (Secs.~\ref{note:braidenum} and \ref{note:braidwalk}). There, group relations create cycles and mergers absent from a tree, so the braid balls test whether the separation proved on the tree survives once such bypasses exist. Standard finite-chain terminology follows ref.~\cite{s1}.

\subsection*{Terminology}\label{sec:S1.1}
\makeatletter\def\toclevel@subsection{2}\makeatother

A \emph{coarse coordinate} is a scalar function on states: the level (graph distance from the root) on the tree, or the geodesic length (word length in the stated generating set) on a braid Cayley ball. A \emph{shell} is a level set of either coordinate; the shared word refers to two distinct geometries. A function is \emph{radial}, or shell-constant, if it depends on the state only through the coarse coordinate, and \emph{non-radial} if it distinguishes states within a shell. For a lazy reversible chain \(P\), the \emph{spectral gap} is \(g = 1 - \lambda_{2}(P)\) and the \emph{relaxation time} is \(t_{\mathrm{rel}} = g^{- 1}\). Supplementary Table~\ref{tab:s2} collects the notation used in the proofs.

\begin{table}[htbp]
\caption{\textbf{Core notation.}}\label{tab:s2}
\centering\small
\setlength{\tabcolsep}{4pt}
\renewcommand{\arraystretch}{1.12}
\begin{tabular}{@{}>{\raggedright\arraybackslash}p{\dimexpr 0.14921\linewidth - 0.29842\tabcolsep\relax}>{\raggedright\arraybackslash}p{\dimexpr 0.85079\linewidth - 1.70158\tabcolsep\relax}@{}}
\toprule
\textbf{Symbol} & \textbf{Meaning} \\
\midrule
\(M\) & maximum level or Cayley-ball radius \\
\(b_{\ell}\) & number of children of each level-\(\ell\) tree vertex \\
\(N_{\ell}\) & number of tree vertices at level \(\ell\) \\
\(w_{\ell}\) & stationary weight per vertex \\
\(\Pi_{\ell}\) & total stationary mass of level \(\ell\) \\
\(u_{\ell}\) & total accepted probability from level \(\ell\) to its children \\
\(d_{\ell + 1}\) & accepted probability from a child at level \(\ell + 1\) to its parent \\
\(R_{M}\) & radial Jacobi block \\
\(Q_{M}^{(k)}\) & contrast block of level \(k\) \\
\(\nu_{j}\) & reversible depth mass of the root contrast \\
\(c_{j}\) & edge conductance in the root contrast \\
\(B_{M}\) & constant of the two-sided Hardy bound, \(\max_{m}\mathcal{R}_{m}\mathcal{V}_{m}\) \\
\(\varepsilon(W)\) & Bayes error of the root branch given the last \(W\) observations \\
\(q(W)\) & stationary probability that a walk away from the root has avoided it for \(W\) steps \\
\(\varepsilon_{\ell}(W)\), \(t_{\ell}\) & Bayes error of the choice of level \(\ell\); relaxation time of the contrast block \(Q_{M}^{(\ell-1)}\) \\
\bottomrule
\end{tabular}
\end{table}

\section{Exact spectral theory of spherically symmetric trees}\label{note:tree}

This section establishes the two statements on which the main text rests. The complete spectrum of the tree chain splits into one radial Jacobi block and a nested family of contrast blocks (\thmref{Theorem}{thm:spectrum}), and the slowest of all these blocks is the root contrast (\thmref{Theorem}{thm:gap}). We first fix the chain at the level of generality used in the proofs, then prove the two theorems and finally check the decomposition against an operator assembled state by state.

\subsection{Reversible walks on level-dependent trees}\label{sec:S2}

Let \(T_{M}\) be a rooted tree of depth \(M\). Every vertex at level \(\ell \in \{ 0,\ldots,M - 1\}\) has \(b_{\ell} \geq 2\) children. Hence

\begin{equation}
N_{0} = 1,\quad\quad N_{\ell} = \prod_{j = 0}^{\ell - 1}b_{j},\quad\quad|T_{M}| = \sum_{\ell = 0}^{M}N_{\ell}.
\tag{S1}\label{eq:sS1}
\end{equation}

The profile \((b_{0},\ldots,b_{M - 1})\) is arbitrary; periodicity is used only for the asymptotic corollary in Sec.~\ref{sec:S6}. All chains are finite and reversible in the standard sense \cite{s1}.

To state the analytical results at their natural level of generality, set \(d_{0} = u_{M} = 0\) and choose level-dependent probabilities \(u_{\ell} > 0\) for \(0 \leq \ell < M\) and \(d_{\ell} > 0\) for \(1 \leq \ell \leq M\). For a vertex \(x\) at level \(\ell\), define

\[
P(x,y) = \left\{ \begin{matrix}
u_{\ell}/b_{\ell}, & y\text{ is a child of }x, \\
d_{\ell}, & y\text{ is the parent of }x, \\
1 - u_{\ell} - d_{\ell}, & y = x, \\
0, & \text{otherwise}.
\end{matrix} \right.\
\]

We assume \(u_{\ell} + d_{\ell} \leq 1 - \eta\) at every level, with the boundary conventions above and \(1/2 \leq \eta < 1\). Thus all edge probabilities are positive and the chain is at least one-half lazy. The spectral decomposition and the finite-depth Hardy bound apply to this entire level-dependent reversible class.

All reported numerical calculations use a symmetric Metropolis specialization. Let \(p_{\star} = (1 - \eta)/(1 + \max _{\ell}b_{\ell})\). Every undirected edge receives proposal probability \(p_{\star}\) in either direction. A proposal from level \(\ell\) to level \(\ell + 1\) is accepted with \(\min (1,e^{- \alpha})\), and the reverse proposal with \(\min (1,e^{\alpha})\). Hence the accepted per-edge probabilities are

\begin{equation}
a^{+} = p_{\star}\min (1,e^{- \alpha}),\quad\quad a^{-} = p_{\star}\min (1,e^{\alpha}),
\tag{S2}\label{eq:sS2}
\end{equation}

and the total outward and parent-directed probabilities are

\begin{equation}
u_{\ell} = b_{\ell}a^{+},\quad\quad d_{\ell + 1} = a^{-}.
\tag{S3}\label{eq:sS3}
\end{equation}

Unused proposal mass, Metropolis rejection and an attempted move beyond level \(M\) are assigned to the self-loop.

\textbf{Stationary law.} For the general chain, choose \(w_{0} > 0\) and define the stationary weight per vertex recursively by

\[
w_{\ell + 1} = w_{\ell}\frac{u_{\ell}}{b_{\ell}d_{\ell + 1}},\quad\quad 0 \leq \ell < M,
\]

with \(w_{0}\) fixed by \(\sum_{\ell = 0}^{M}N_{\ell}w_{\ell} = 1\). For the Metropolis specialization this recursion gives

\begin{equation}
w_{\ell} = Z_{M}^{- 1}e^{- \alpha\ell},\quad\quad Z_{M} = \sum_{\ell = 0}^{M}N_{\ell}e^{- \alpha\ell}.
\tag{S4}\label{eq:sS4}
\end{equation}

For adjacent vertices \(x\) and \(y\) at levels \(\ell\) and \(\ell + 1\), the edgewise balance identity is

\begin{equation}
w_{\ell}\frac{u_{\ell}}{b_{\ell}} = w_{\ell + 1}d_{\ell + 1}.
\tag{S5}\label{eq:sS5}
\end{equation}

In the implemented specialization this reduces to \(w_{\ell}a^{+} = w_{\ell + 1}a^{-}\). Thus detailed balance holds on every edge. The stationary shell mass is

\begin{equation}
\Pi_{\ell} = N_{\ell}w_{\ell} = Z_{M}^{- 1}N_{\ell}e^{- \alpha\ell}.
\tag{S6}\label{eq:sS6}
\end{equation}

More generally,

\begin{equation}
r_{\ell}: = \frac{\Pi_{\ell + 1}}{\Pi_{\ell}} = \frac{u_{\ell}}{d_{\ell + 1}},\quad\quad r_{\ell} = b_{\ell}e^{- \alpha}\quad\text{in the implemented chain}.
\tag{S7}\label{eq:sS7}
\end{equation}

The radial and full chains share these stationary ratios, while their relaxation spectra differ; the rest of this section separates the two.

\textbf{Radial quotient.} The subspace of level-constant functions is invariant. In its orthonormal shell basis in \(L^{2}(T_{M},w)\), equivalently in \(L^{2}(\Pi)\), the restricted transition operator is a symmetric tridiagonal Jacobi matrix \(R_{M}\) with off-diagonal entries

\begin{equation}
(R_{M})_{\ell,\ell + 1} = \sqrt{u_{\ell}d_{\ell + 1}},
\tag{S8}\label{eq:sS8}
\end{equation}

and diagonal entries equal to the corresponding holding probabilities. The radial gap is \(g_{\mathrm{radial}} = 1 - \lambda_{2}(R_{M})\).

\subsection{Contrast sectors and the complete spectrum}\label{sec:S3}

Functions that distinguish siblings lie outside the radial sector. To capture them, fix a vertex \(v\) at level \(k < M\), with children \(v_{1},\ldots,v_{b_{k}}\), and choose a vector \(a = (a_{1},\ldots,a_{b_{k}})\) satisfying

\begin{equation}
\sum_{i = 1}^{b_{k}}a_{i} = 0.
\tag{S9}\label{eq:sS9}
\end{equation}

For an amplitude vector \(z = (z_{k + 1},\ldots,z_{M})\), define a function that is \(a_{i}z_{\ell}\) on every level-\(\ell\) descendant of child \(v_{i}\), is zero at \(v\), and is zero outside the descendants of \(v\). Spherical symmetry makes the span of these functions invariant. Its action on \(z\) is the tridiagonal block \(Q_{M}^{(k)}\) supported on levels \(k + 1,\ldots,M\), with a Dirichlet value zero at level \(k\). In the orthonormal basis of its sector, \(Q_{M}^{(k)}\) is the symmetric Jacobi matrix obtained from \(R_{M}\) by deleting levels \(0,\ldots,k\). For each \(v\), the contrast-vector space has dimension \(b_{k} - 1\). There are \(N_{k}\) choices of \(v\) and \(M - k\) depth amplitudes for each contrast.

\resultanchor{thm:spectrum}{S1}{Theorem S1 (complete spectrum)}
\begin{theorem}[complete spectrum]
For the chain of Sec.~\ref{sec:S2},
\begin{equation}
\operatorname{Spec}(P_{M}) = \operatorname{Spec}(R_{M})\underset{k = 0}{\overset{M - 1}{\uplus}}N_{k}(b_{k} - 1)\operatorname{Spec}(Q_{M}^{(k)}),
\tag{S10}\label{eq:sS10}
\end{equation}
where multiplication before a spectrum denotes eigenvalue multiplicity.
\end{theorem}

\textbf{Proof.} At each parent, choose an orthonormal basis of the zero-sum subspace of functions on its children and adjoin the normalized mean direction. The mean direction propagates into the radial sector, whereas every zero-sum direction generates a descendant-radial contrast sector.

These sectors are mutually orthogonal in \(L^{2}(T_{M},w)\). Contrasts attached to parents with disjoint descendant subtrees have disjoint supports. Two sectors attached to the same parent are orthogonal because their contrast vectors are. If one parent is an ancestor of another, the older contrast is constant across the children of the younger parent at every fixed descendant level, whereas the younger contrast has zero sum across those children. Because all vertices at a fixed level have the same weight and all sibling subtrees have identical level cardinalities, their inner product vanishes level by level. The same zero-sum argument makes every contrast orthogonal to the radial subspace.

Spherical symmetry also gives invariance: all children of a level-\(k\) parent have the same descendant branching profile and the same level-dependent edge probabilities. Consequently, \(P_{M}\) acts as \(R_{M}\) on the radial sector and as \(Q_{M}^{(k)}\) on every level-\(k\) contrast sector.

It remains to check completeness. The right-hand dimension is

\begin{equation}
(M + 1) + \sum_{k = 0}^{M - 1}N_{k}(b_{k} - 1)(M - k).
\tag{S11}\label{eq:sS11}
\end{equation}

Using \(N_{k + 1} - N_{k} = N_{k}(b_{k} - 1)\) and summation by parts,

\begin{equation}
\sum_{k = 0}^{M - 1}(N_{k + 1} - N_{k})(M - k) = \sum_{\ell = 1}^{M}N_{\ell} - M,
\tag{S12}\label{eq:sS12}
\end{equation}

so equation~\eqref{eq:sS11} equals \(\sum_{\ell = 0}^{M}N_{\ell}\). The orthogonal invariant subspaces therefore span the full state space, proving equation~\eqref{eq:sS10}. \(\square\)

This is a direct, self-contained finite-dimensional proof for the present Markov operator. It is consistent with the established Jacobi-block framework for spherically homogeneous graphs \cite{s2,s3}, whose general path-commuting decomposition theorem is corrected in ref.~\cite{s2}.

\subsection{The root contrast sets the spectral gap}\label{sec:S4}

\thmref{Theorem}{thm:spectrum} reduces the search for the slowest mode to a comparison between finitely many tridiagonal blocks. Two interlacing facts settle that comparison.

First, the contrast blocks are nested. The root-contrast block \(Q_{M}^{(0)}\) occupies depths \(1,\ldots,M\), and for \(k \geq 1\), \(Q_{M}^{(k)}\) is a trailing principal submatrix of \(Q_{M}^{(0)}\). Cauchy interlacing therefore gives

\begin{equation}
\lambda_{\max }(Q_{M}^{(k)}) \leq \lambda_{\max }(Q_{M}^{(0)}).
\tag{S13}\label{eq:sS13}
\end{equation}

Non-strict interlacing suffices here.

Second, the root-contrast block sits strictly inside the radial spectrum. Deleting the root row and column from \(R_{M}\) gives \(Q_{M}^{(0)}\), and all off-diagonal entries of \(R_{M}\) are positive. Strict interlacing for an irreducible Jacobi matrix yields

\begin{equation}
\lambda_{1}(R_{M}) > \lambda_{1}(Q_{M}^{(0)}) > \lambda_{2}(R_{M}).
\tag{S14}\label{eq:sS14}
\end{equation}

Because \(\lambda_{1}(R_{M}) = 1\), equation~\eqref{eq:sS14} locates a non-radial eigenvalue strictly between the stationary eigenvalue and the leading non-stationary radial eigenvalue.

\resultanchor{thm:gap}{S2}{Theorem S2 (root contrast controls the gap)}
\begin{theorem}[root contrast controls the gap]
If \(b_{0} \geq 2\), then
\begin{equation}
g_{\mathrm{full}} = 1 - \lambda_{\max }(Q_{M}^{(0)}) < g_{\mathrm{radial}}.
\tag{S15}\label{eq:sS15}
\end{equation}
\end{theorem}

\textbf{Proof.} The root contrast occurs with multiplicity \(b_{0} - 1\), so its largest eigenvalue is in the full spectrum. Equation~\eqref{eq:sS13} excludes a larger eigenvalue from any later contrast. Equation~\eqref{eq:sS14} excludes the radial sector. The result follows from \thmref{Theorem}{thm:spectrum}. \(\square\)

Under the assumption \(\eta \geq 1/2\), the transition matrix can be written as \(P_{M} = \frac{1}{2}I + \frac{1}{2}K\) for a stochastic reversible kernel \(K\). Consequently its spectrum is non-negative, so the spectral gap in equation~\eqref{eq:sS15} is also the absolute relaxation gap. Main-text Fig.~\ref{fig:r1}b displays the three groups of blocks for a regular tree: the slowest rate belongs to \(Q_{M}^{(0)}\), and every later contrast block and the radial block relax faster.

\subsection{Numerical check of the decomposition}\label{sec:S3.3}

\begin{figure}[!htbp]
\centering
\includegraphics[scale=0.979]{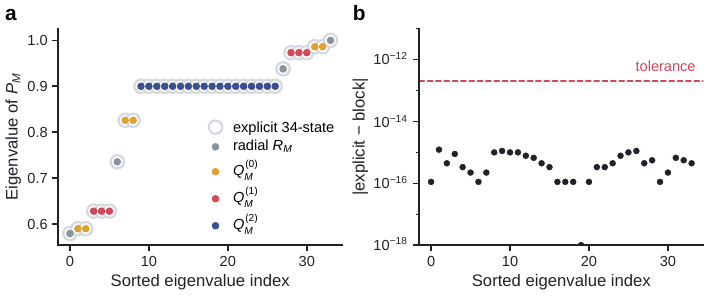}
\caption{\textbf{Numerical check of the sector decomposition.} \textbf{a,}~Sorted eigenvalues of the full 34-state transition matrix for the profile \((3,2,4)\) with \(\alpha=0.7\) (grey rings) and of the radial and contrast Jacobi blocks counted with the multiplicities of \thmref{Theorem}{thm:spectrum} (coloured dots). \textbf{b,}~Absolute differences between the two sorted spectra; the dashed line is the tolerance \(2\times10^{-13}\).}\label{fig:s1}
\end{figure}

The proofs above are analytical, whereas every number reported for the tree model comes from evaluating the Jacobi blocks; this subsection checks that evaluation. For the heterogeneous profile \((3,2,4)\), which has 34 states, we constructed both the full transition matrix and all of its Jacobi blocks. After the stationary similarity transform, every eigenvalue and multiplicity agrees to better than \(2\times10^{-15}\), well inside the tolerance \(2 \times 10^{- 13}\) set for this comparison (Supplementary Fig.~\ref{fig:s1}).

\section{The two-sided Hardy bound and relaxation regimes}\label{note:hardy}

\thmref{Theorem}{thm:gap} reduces the spectral gap to the smallest Dirichlet eigenvalue of a single birth--death block. This section converts that eigenvalue into geometric quantities that can be read off the rates: a cumulative resistance and a stationary volume. The resulting two-sided bound (\thmref{Theorem}{thm:hardy}) holds for every finite profile; under periodic coefficients it yields the three asymptotic regimes of main-text equation~\eqref{eq:m9} (\thmref{Corollary}{cor:regimes}).

\subsection{Variational form and the weighted Hardy inequality}\label{sec:S5}

Index the root contrast by \(j = 1,\ldots,M\) and impose \(f_{0} = 0\). Normalize its reversible measure by

\begin{equation}
\nu_{1} = 1,\quad\quad\nu_{j} = \prod_{\ell = 1}^{j - 1}\frac{u_{\ell}}{d_{\ell + 1}},\quad j \geq 2.
\tag{S16}\label{eq:sS16}
\end{equation}

Define conductances

\begin{equation}
c_{0} = \nu_{1}d_{1} = d_{1},\quad\quad c_{j} = \nu_{j}u_{j} = \nu_{j + 1}d_{j + 1},\quad 1 \leq j < M.
\tag{S17}\label{eq:sS17}
\end{equation}

The Dirichlet form and squared norm are

\begin{equation}
\mathcal{E}(f,f) = \sum_{j = 1}^{M}c_{j - 1}(f_{j} - f_{j - 1})^{2},\quad\quad \parallel f \parallel_{\nu}^{2} = \sum_{j = 1}^{M}\nu_{j}f_{j}^{2}.
\tag{S18}\label{eq:sS18}
\end{equation}

The root-contrast gap is the smallest Dirichlet eigenvalue,

\begin{equation}
g_{\mathrm{full}} = \underset{f \neq 0,\ f_{0} = 0}{\inf }\frac{\mathcal{E}(f,f)}{\parallel f \parallel_{\nu}^{2}}.
\tag{S19}\label{eq:sS19}
\end{equation}

For positive \(\nu_{j}\) and \(c_{j - 1}\), set

\begin{equation}
\mathcal{R}_{m} = \sum_{j = 1}^{m}c_{j - 1}^{- 1},\quad\quad\mathcal{V}_{m} = \sum_{j = m}^{M}\nu_{j},\quad\quad B_{M} = \underset{1 \leq m \leq M}{\max }\mathcal{R}_{m}\mathcal{V}_{m}.
\tag{S20}\label{eq:sS20}
\end{equation}

The weighted discrete Hardy lemma \cite{s4,s5} states that the optimal constant \(A_{M}\) in

\begin{equation}
\sum_{j = 1}^{M}\nu_{j}f_{j}^{2} \leq A_{M}\sum_{j = 1}^{M}c_{j - 1}(f_{j} - f_{j - 1})^{2},\quad\quad f_{0} = 0,
\tag{S21}\label{eq:sS21}
\end{equation}

satisfies

\begin{equation}
B_{M} \leq A_{M} \leq 4B_{M}.
\tag{S22}\label{eq:sS22}
\end{equation}

The lower estimate follows by choosing

\begin{equation}
f_{j} = \sum_{i = 1}^{\min (j,m)}c_{i - 1}^{- 1}.
\tag{S23}\label{eq:sS23}
\end{equation}

Its energy is \(\mathcal{R}_{m}\), while its squared norm is at least \(\mathcal{V}_{m}\mathcal{R}_{m}^{2}\), hence \(A_{M} \geq \mathcal{R}_{m}\mathcal{V}_{m}\). Maximizing over \(m\) gives the left inequality in equation~\eqref{eq:sS22}.

The upper estimate is the weighted finite-sequence Hardy theorem of refs.~\cite{s4,s5}. In the present notation it applies to \(f_{j} = \sum_{i \leq j}\Delta_{i}\), cumulative reciprocal weights \(\mathcal{R}_{j}\), and tail weights \(\mathcal{V}_{j}\), and gives

\begin{equation}
\sum_{j}\nu_{j}f_{j}^{2} \leq 4B_{M}\sum_{i}c_{i - 1}\Delta_{i}^{2}.
\tag{S24}\label{eq:sS24}
\end{equation}

This finite-sequence lemma is independent of the tree interpretation; we quote the upper bound from refs.~\cite{s4,s5}, where it is proved.

\subsection{The two-sided Hardy bound and a simpler root-cut bound}\label{sec:S5.3}

\resultanchor{thm:hardy}{S3}{Theorem S3 (two-sided Hardy bound)}
\begin{theorem}[two-sided Hardy bound]
For the spherical-tree chain,
\begin{equation}
\frac{1}{4B_{M}} \leq g_{\mathrm{full}} \leq \frac{1}{B_{M}},\quad\quad B_{M} \leq t_{\mathrm{rel}} \leq 4B_{M}.
\tag{S25}\label{eq:sS25}
\end{equation}
\end{theorem}

\textbf{Proof.} The reciprocal of the variational infimum in equation~\eqref{eq:sS19} is the optimal constant \(A_{M}\) in equation~\eqref{eq:sS21}. Substitute equation~\eqref{eq:sS22} and invert. \(\square\)

The upper gap bound has the interpretation of a root bottleneck. The resistance \(\mathcal{R}_{m}\) measures the cost of transmitting a contrast from the root through level \(m\), while \(\mathcal{V}_{m}\) is the reversible mass that retains that contrast beyond the cut (Supplementary Fig.~\ref{fig:m2}a).

A cruder but more transparent bound uses a test function that is constant on all depths \(1,\ldots,M\). Its energy is \(d_{1}\) and its norm is \(\sum_{j = 1}^{M}\nu_{j}\), giving

\begin{equation}
g_{\mathrm{full}} \leq \frac{d_{1}}{\sum_{j = 1}^{M}\nu_{j}}.
\tag{S26}\label{eq:sS26}
\end{equation}

\begin{figure}[!htbp]
\centering
\includegraphics[scale=0.979]{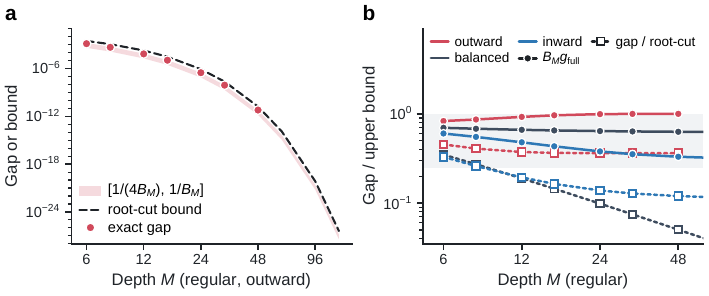}
\caption{\textbf{Hardy interval and root-cut bound.} \textbf{a,}~Regular outward profile: computed gaps (symbols), the Hardy interval \([1/(4B_{M}),1/B_{M}]\) (band) and the root-cut Rayleigh bound of equation~\eqref{eq:sS26} (dashed). Point gaps below the precision threshold (Sec.~\ref{sec:S8.4}) are omitted while their intervals remain. \textbf{b,}~Tightness of the two upper bounds for the regular profile in all three regimes: \(B_{M}g_{\mathrm{full}}\) (filled circles, solid), which \thmref{Theorem}{thm:hardy} confines to the shaded band \([1/4,1]\), and \(g_{\mathrm{full}}\) divided by the root-cut bound (open squares, dotted).}\label{fig:s2}
\end{figure}

This root-cut bound captures the outward regime, where the deepest shells dominate the volume; it places the bottleneck at the root cut, whereas \(B_{M}\) locates it along the branch. Supplementary Fig.~\ref{fig:s2} compares the two bounds: in the outward regime both track the exact gap, whereas in the balanced and inward regimes the root-cut bound overestimates the gap by an amount that grows with depth while \(B_{M}g_{\mathrm{full}}\) stays inside \([1/4,1]\).

\subsection{Periodic coefficients and the three regimes}\label{sec:S6}

Assume that \(u_{j}\) and \(d_{j + 1}\) are bounded away from zero and one uniformly in \(j\), and that their ratio \(r_{j} = u_{j}/d_{j + 1}\) is periodic with period \(p\). Define

\begin{equation}
\gamma = \frac{1}{p}\sum_{j = 1}^{p}\log r_{j}.
\tag{S27}\label{eq:sS27}
\end{equation}

Products over an incomplete period change only multiplicative constants.

\resultanchor{cor:regimes}{S4}{Corollary S4 (periodic trichotomy)}
\begin{corollary}[periodic trichotomy]
Under these assumptions there exist constants \(0 < c < C < \infty\), depending on one period but independent of \(M\), such that
\begin{equation}
c \leq B_{M} \leq C,\quad\quad\gamma < 0,
\tag{S28}\label{eq:sS28}
\end{equation}
\begin{equation}
cM^{2} \leq B_{M} \leq CM^{2},\quad\quad\gamma = 0,
\tag{S29}\label{eq:sS29}
\end{equation}
and
\begin{equation}
c\prod_{j = 1}^{M - 1}r_{j} \leq B_{M} \leq C\prod_{j = 1}^{M - 1}r_{j},\quad\quad\gamma > 0.
\tag{S30}\label{eq:sS30}
\end{equation}
Consequently, \thmref{Theorem}{thm:hardy} gives \(g_{\mathrm{full}} = \Theta(1)\), \(\Theta(M^{- 2})\) and \(\Theta(e^{- \gamma M})\) in the inward, balanced and outward regimes, respectively.
\end{corollary}

\textbf{Proof.} Periodicity and equation~\eqref{eq:sS27} imply, uniformly in \(j\), \(\nu_{j} \asymp e^{\gamma(j - 1)}\) and \(c_{j} = \nu_{j}u_{j} \asymp \nu_{j}\), where the comparison constants account for incomplete periods. If \(\gamma < 0\), then \(\mathcal{R}_{m} \asymp \nu_{m}^{- 1}\) and \(\mathcal{V}_{m} \asymp \nu_{m}\), so their product is uniformly of order one. If \(\gamma = 0\), then \(\nu_{j} \asymp c_{j} \asymp 1\), whence \(\mathcal{R}_{m} \asymp m\) and \(\mathcal{V}_{m} \asymp M - m + 1\); maximizing their product gives \(B_{M} \asymp M^{2}\). If \(\gamma > 0\), a maximizing cut has \(\mathcal{R}_{m} \asymp 1\) and \(\mathcal{V}_{m} \asymp \nu_{M}\), so \(B_{M} \asymp \nu_{M} = \prod_{j = 1}^{M - 1}r_{j} \asymp e^{\gamma(M - 1)}\). Substitution into equation~\eqref{eq:sS25} proves the three gap scalings. \(\square\)

\subsection{The balanced constant and the role of periodicity}\label{sec:S6.3}

For the homogeneous balanced chain \(u_{j} = d_{j + 1} = q\), the scaling constant has a closed form. The root-contrast operator then has a Dirichlet condition at depth zero and the natural reflecting condition at depth \(M\). Its eigenangles are

\[
\theta_{r} = \frac{(2r - 1)\pi}{2M + 1},\quad\quad r = 1,\ldots,M,
\]

and therefore

\begin{equation}
g_{\mathrm{full}} = 2q\left\lbrack 1 - \text{cos}\left( \frac{\pi}{2M + 1} \right) \right\rbrack \sim \frac{q\pi^{2}}{4M^{2}}.
\tag{S30a}\label{eq:sS30a}
\end{equation}

\begin{figure}[!htbp]
\centering
\includegraphics[scale=0.979]{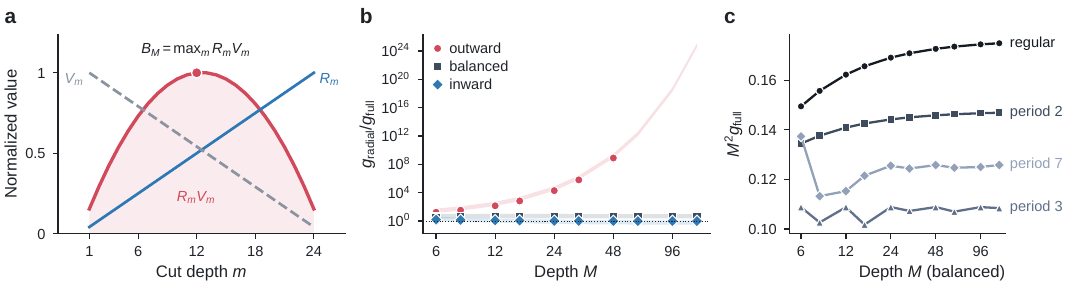}
\caption{\textbf{Constant of the Hardy bound, separation of timescales and the balanced regime.} \textbf{a,}~Resistance \(\mathcal{R}_m\) between the root and a cut at depth \(m\), stationary mass \(\mathcal{V}_m\) beyond the cut and their product for a balanced regular tree (\(M=24\)), each normalized to its maximum; the maximal product is the constant \(B_M\) of main-text equation~\eqref{eq:m7}. \textbf{b,}~Relaxation time of the full dynamics divided by that of the radial dynamics, \(g_{\mathrm{radial}}/g_{\mathrm{full}}\), for the regular profile in the three regimes; bands show the interval of \thmref{Theorem}{thm:hardy}, and points whose upper gap bound is below \(10^{-13}\) are omitted while their bands are retained. \textbf{c,}~Balanced rescaling \(M^{2}g_{\mathrm{full}}\) for the four periodic branching profiles.}\label{fig:m2}
\end{figure}

The coefficient \(\pi^{2}/4\) thus refers to the gap after division by the per-direction rate \(q\); the unscaled discrete-time gap retains the factor \(q\). For the implemented Metropolis chain, \(r_{j} = b_{j}e^{- \alpha}\), so \(\gamma = \langle\log b\rangle - \alpha\). For the heterogeneous profiles, \(M^{2}g_{\mathrm{full}}\) approaches a profile-dependent constant (Supplementary Fig.~\ref{fig:m2}c).

The decomposition and the factor-four bound hold for every branching profile. Periodicity is a transparent sufficient condition for equations~\eqref{eq:sS28}--\eqref{eq:sS30}; related conclusions hold under uniform product bounds, whereas an arbitrary non-periodic profile can show long crossovers and an effective exponent that drifts with depth. The period-seven profile in this study is therefore called a \textbf{period-7 motif}, and the non-periodic profiles of Sec.~\ref{sec:S8.1} test the finite-depth bound.

\section{Hidden branch memory under a stationary depth marginal}\label{note:memory}

The preceding sections identify a slow non-radial sector and bound its timescale. This section constructs such a preparation and proves that its branch memory decays at the rate \(g_{\mathrm{full}}\), with a positive amplitude.

\subsection{A preparation with stationary depth}\label{sec:S7}

Let the root have \(q = b_{0}\) branches. Define the branch contrast

\begin{equation}
\chi(x) = \left\{ \begin{matrix}
0, & x\text{ is the root }, \\
1, & x\text{ lies in branch }0, \\
 - 1/(q - 1), & x\text{ lies in another root branch }.
\end{matrix} \right.\
\tag{S31}\label{eq:sS31}
\end{equation}

Construct an initial distribution \(\mu_{0}\) by retaining the stationary root mass, placing the entire non-root shell mass of every depth in branch zero, and distributing it uniformly within that branch's shell. The depth coordinate is strongly lumpable on a spherical tree, and the initial level marginal equals \(\Pi\), so for every \(t\)

\begin{equation}
\Pr \lbrack L_{t} = \ell\rbrack = \Pi_{\ell}.
\tag{S32}\label{eq:sS32}
\end{equation}

A depth histogram therefore coincides with its equilibrium value at every time (main-text Fig.~\ref{fig:r1}d).

\subsection{Decay at the rate of the spectral gap}\label{sec:S7.2}

The depth marginal is stationary, whereas the full law evolves. Define the centred density of \(\mu_{0}\) relative to stationarity by

\[
F_{0}(x): = \frac{\mu_{0}(x)}{\pi(x)} - 1.
\]

At the root \(F_{0} = 0\); on branch zero, \(F_{0} = q - 1\); and on every other root branch, \(F_{0} = - 1\). Hence

\begin{equation}
F_{0} = (q - 1)\chi.
\tag{S33}\label{eq:sS33}
\end{equation}

Because \(\langle\chi,1\rangle_{\pi} = 0\) and \(P_{M}\) is self-adjoint in \(L^{2}(\pi)\),

\begin{equation}
m(t): = \mathbb{E}_{\mu_{0}}\lbrack\chi(X_{t})\rbrack = (q - 1)\langle\chi,P_{M}^{t}\chi\rangle_{\pi}.
\tag{S34}\label{eq:sS34}
\end{equation}

Both \(\chi\) and \(F_{0}\) lie entirely in the root-contrast sector. Under the depth-coordinate identification, \(\chi\) has a strictly positive constant amplitude on depths \(1,\ldots,M\). By Perron--Frobenius, the irreducible non-negative Jacobi matrix \(Q_{M}^{(0)}\) has a simple leading eigenvalue \(\lambda_{\star} = 1 - g_{\mathrm{full}}\) and a strictly positive depth eigenvector \(\psi_{\star}\). Let \(\Psi_{\star}\) be its \(L^{2}(\pi)\)-normalized lift to the same root-contrast direction as \(\chi\). Then

\[
m(t) = a_{\star}(1 - g_{\mathrm{full}})^{t} + O(\lambda_{\mathrm{next}}^{t}),\quad\quad a_{\star} = (q - 1)|\langle\chi,\Psi_{\star}\rangle_{\pi}|^{2} > 0,
\]

where \(0 \leq \lambda_{\mathrm{next}} < 1 - g_{\mathrm{full}}\). Thus the stationary-depth preparation excites the slowest timescale \(t_{\mathrm{rel}}\): a stationary histogram of the coarse coordinate can coexist with non-stationary branch information. Main-text Fig.~\ref{fig:r1}d compares \(m(t)\) with an independent trajectory estimate, whose design is described in Sec.~\ref{sec:S9}.

The branch label is a state-space observable of the tree model, tied to its root branches. On braid Cayley balls the corresponding object is the slow eigenvector itself, which Secs.~\ref{note:braidenum} and \ref{note:braidwalk} compute as a separate test on finite braid balls.

\section{Numerical design, precision and sampler validation}\label{note:numerics}

This section gives the design of the tree calculations, explains how gaps far below double precision are reported, summarizes the finite-size fits and the comparison with the Hardy bound, and describes the validation of the trajectory sampler against exact propagation.

\subsection{Branching profiles and parameter grid}\label{sec:S8.1}

The four periodic profiles share root degree six and differ in their repeated interior motif (Supplementary Table~\ref{tab:s3}); the regular profile is the reference, and the other three probe non-constant branching with increasing period.

\begin{table}[htbp]
\caption{\textbf{Periodic branching profiles.} The root degree is held fixed while the repeated interior motif probes three non-constant profiles in addition to the regular reference.}\label{tab:s3}
\centering\small
\setlength{\tabcolsep}{4pt}
\renewcommand{\arraystretch}{1.12}
\begin{tabular}{@{}>{\raggedright\arraybackslash}p{\dimexpr 0.23710\linewidth - 1.42259\tabcolsep\relax}>{\raggedright\arraybackslash}p{\dimexpr 0.22769\linewidth - 1.36612\tabcolsep\relax}>{\raggedright\arraybackslash}p{\dimexpr 0.39845\linewidth - 2.39071\tabcolsep\relax}>{\raggedright\arraybackslash}p{\dimexpr 0.13676\linewidth - 0.82058\tabcolsep\relax}@{}}
\toprule
\textbf{Label} & \textbf{Root degree} & \textbf{Repeated interior motif} & \textbf{Period} \\
\midrule
regular & 6 & \((5)\) & 1 \\
alternating & 6 & \((3,7)\) & 2 \\
period-3 & 6 & \((2,5,9)\) & 3 \\
period-7 motif & 6 & \((3,\allowbreak 4,\allowbreak 7,\allowbreak 5,\allowbreak 2,\allowbreak 8,\allowbreak 6)\) & 7 \\
\bottomrule
\end{tabular}
\end{table}

The tested depths are

\begin{equation}
M \in \{ 6,8,12,16,24,32,48,64,96,128\}.
\tag{S35}\label{eq:sS35}
\end{equation}

For each profile, let \(h\) be the mean of \(\log b\) over its interior motif. The three cases use \(\alpha = h - 0.45\), \(h\) and \(h + 0.45\). Consequently the predicted outward logarithmic slope is \(- 0.45\) per level.

The finite-depth Hardy inequality holds for arbitrary profiles, whereas periodicity enters the asymptotic classification of Sec.~\ref{sec:S6}. To test the inequality on its own, 32 profiles of 96 levels were generated with one fixed seed (20260821): the root degree was fixed at six and the 95 interior branching numbers were drawn independently and uniformly from the integers 2 through 9. Prefixes at \(M = 16,32,64,96\) were evaluated. For each prefix, the reference growth entropy was defined from the ratios that enter the root-contrast block,

\[
h_{M}^{\mathrm{int}} = \frac{1}{M - 1}\sum_{\ell = 1}^{M - 1}\log b_{\ell}.
\]

The root degree \(b_{0}\) is excluded because it fixes the multiplicity of the root-contrast sector, whereas the depth ratios \(r_{\ell}\) for \(\ell = 1,\ldots,M - 1\) involve only interior branching numbers. The offsets were \(- 0.45,0, + 0.45\). This gives

\begin{equation}
32\ \text{profiles} \times 4\ \text{depths} \times 3\ \text{regimes} = 384\quad\text{conditions}.
\tag{S35a}\label{eq:sS35a}
\end{equation}

All 32 profiles were analysed as drawn. Their resolved Hardy products span

\begin{equation}
0.4177691 \leq B_{M}g_{\mathrm{full}} \leq 0.9995626.
\tag{S35b}\label{eq:sS35b}
\end{equation}

The result is a finite-\(M\) test of \thmref{Theorem}{thm:hardy}; the asymptotic trichotomy of \thmref{Corollary}{cor:regimes} retains its periodic hypothesis.

\begin{figure}[!htbp]
\centering
\includegraphics[scale=0.979]{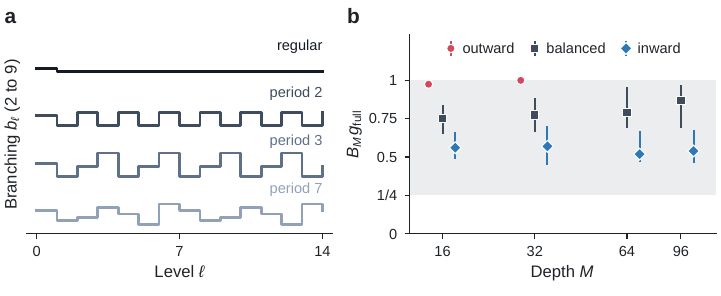}
\caption{\textbf{The two-sided Hardy bound under branching heterogeneity.} \textbf{a,}~Branching numbers \(b_\ell\) of the four periodic profiles (root degree 6), each drawn on the same scale from 2 to 9. \textbf{b,}~Median and 5--95\% range of \(B_{M}g_{\mathrm{full}}\) across the 32 non-periodic profiles in the three regimes; the shaded band is the interval \([1/4,1]\) guaranteed by main-text equation~\eqref{eq:m8}. Outward conditions at \(M=64\) and 96 lie below the point-gap threshold, where only this interval is known.}\label{fig:m3}
\end{figure}

\subsection{Exact counts and the point-gap precision threshold}\label{sec:S8.4}

The largest trees have far more vertices than could be stored, and the theory works with shell-level quantities alone. Shell counts are arbitrary-precision integers, while spectra are obtained from Jacobi blocks of dimension at most 129. For example, the regular depth-128 tree has

\[
4.4081 \times 10^{89}
\]

vertices, yet its spectral gap is obtained from one-dimensional Jacobi blocks alone.

The opposite difficulty arises for small gaps: for a stochastic matrix whose second eigenvalue is extremely close to one, forming \(1 - \lambda_{2}\) loses relative precision, and below about \(10^{-13}\) a double-precision point gap is dominated by rounding error. We therefore use the following reporting rule. If the upper bound satisfies \(1/B_{M} \geq 10^{- 13}\), the double-precision Jacobi point gap is reported. Otherwise the gap is characterized by the rigorous interval \(\lbrack 1/(4B_{M}),1/B_{M}\rbrack\) of \thmref{Theorem}{thm:hardy}, which avoids eigenvalue subtraction. This is why the largest outward depths appear as intervals without points in main-text Fig.~\ref{fig:r1}c and in Supplementary Figs.~\ref{fig:m2}b, \ref{fig:m3}b and \ref{fig:s2}a. At regular outward \(M = 128\), the reported interval, rounded outward, is

\begin{equation}
3.54 \times 10^{- 28} \leq g_{\mathrm{full}} \leq 1.42 \times 10^{- 27}.
\tag{S36}\label{eq:sS36}
\end{equation}

\subsection{Finite-size fits and parameter-free Hardy checks}\label{sec:S8.5}

Balanced-regime slopes are fitted over all \(M \geq 16\) because their point gaps remain resolved. The four slopes lie between \(- 1.98943\) and \(- 1.97502\), with mean \(- 1.98266\). Outward fits use only resolved \(M \geq 16\) points and have a mean log-gap slope \(- 0.44834\), close to the imposed \(- 0.45\). These fits check convergence towards the asymptotic regimes; the theorems are proved independently of them.

The Hardy check, by contrast, is parameter-free. Across all 120 combinations of profile, depth and regime, every resolved product satisfies

\begin{equation}
0.3125469 \leq B_{M}g_{\mathrm{full}} \leq 0.9999771,
\tag{S37}\label{eq:sS37}
\end{equation}

within the theorem's interval \(\lbrack 1/4,1\rbrack\). At regular outward \(M = 48\),

\begin{equation}
g_{\mathrm{full}} = 6.1214 \times 10^{- 12},\quad\quad g_{\mathrm{radial}} = 4.9182 \times 10^{- 3},
\tag{S38}\label{eq:sS38}
\end{equation}

so the relaxation time of the full chain exceeds that of the radial chain by a factor of \(8.0345 \times 10^{8}\).

\subsection{Stratified Monte Carlo validation}\label{sec:S9}

The validation compares the branch-contrast estimate of a trajectory sampler with independent matrix propagation, so the two estimates share no update routine. It tests the transition sampler and the construction of the observable; the theorems are established analytically. Four profile/regime pairs, one for each profile and covering all three regimes, were fixed before the validation was run (Supplementary Table~\ref{tab:s4}).

\begin{table}[htbp]
\caption{\textbf{Stratified Monte Carlo design.} Each case uses the same depth and observation schedule but an independent set of eight fixed seeds.}\label{tab:s4}
\centering\small
\setlength{\tabcolsep}{4pt}
\renewcommand{\arraystretch}{1.12}
\begin{tabular}{@{}>{\raggedright\arraybackslash}p{\dimexpr 0.28489\linewidth - 2.27915\tabcolsep\relax}>{\raggedright\arraybackslash}p{\dimexpr 0.11391\linewidth - 0.91130\tabcolsep\relax}>{\raggedright\arraybackslash}p{\dimexpr 0.13406\linewidth - 1.07249\tabcolsep\relax}>{\raggedright\arraybackslash}p{\dimexpr 0.14824\linewidth - 1.18595\tabcolsep\relax}>{\raggedright\arraybackslash}p{\dimexpr 0.31889\linewidth - 2.55110\tabcolsep\relax}@{}}
\toprule
\textbf{Case} & \textbf{Profile} & \textbf{Regime} & \textbf{Replicates} & \textbf{Trajectories per replicate} \\
\midrule
regular \(\mid\) outward & regular & \(\alpha = h - 0.45\) & 8 & 8,000 \\
alternating \(\mid\) balanced & period 2 & \(\alpha = h\) & 8 & 8,000 \\
period-3 \(\mid\) inward & period 3 & \(\alpha = h + 0.45\) & 8 & 8,000 \\
period-7 motif \(\mid\) outward & period 7 & \(\alpha = h - 0.45\) & 8 & 8,000 \\
\bottomrule
\end{tabular}
\end{table}

All simulations use \(M = 7\), 25 fixed observation step counts and seeds 20260803--20260810. Every case thus contains 64,000 trajectories and the whole validation 256,000. The same trajectories are followed over time within each replicate.

Let \(p_{a}\) be the exact probability of initial stratum \(a\). Integer counts are allocated by

\[
n_{a} = \lfloor 8000p_{a}\rfloor
\]

followed by assigning the remaining trajectories to the largest fractional remainders. If \({\overline{\chi}}_{a}(t)\) is the conditional sample mean, the stratified estimator is

\begin{equation}
\widehat{m}(t) = \sum_{a}p_{a}{\overline{\chi}}_{a}(t).
\tag{S39}\label{eq:sS39}
\end{equation}

Using the exact \(p_{a}\) in place of \(n_{a}/8000\) removes integer-allocation bias. The estimated variance is

\begin{equation}
\widehat{\operatorname{Var}}\{\widehat{m}(t)\} = \sum_{a}p_{a}^{2}\frac{s_{a}^{2}(t)}{n_{a}}.
\tag{S40}\label{eq:sS40}
\end{equation}

At \(t = 0\), \(\chi\) is constant within every stratum, so equation~\eqref{eq:sS39} equals the exact value and equation~\eqref{eq:sS40} is zero.

\begin{figure}[!htbp]
\centering
\includegraphics[scale=0.979]{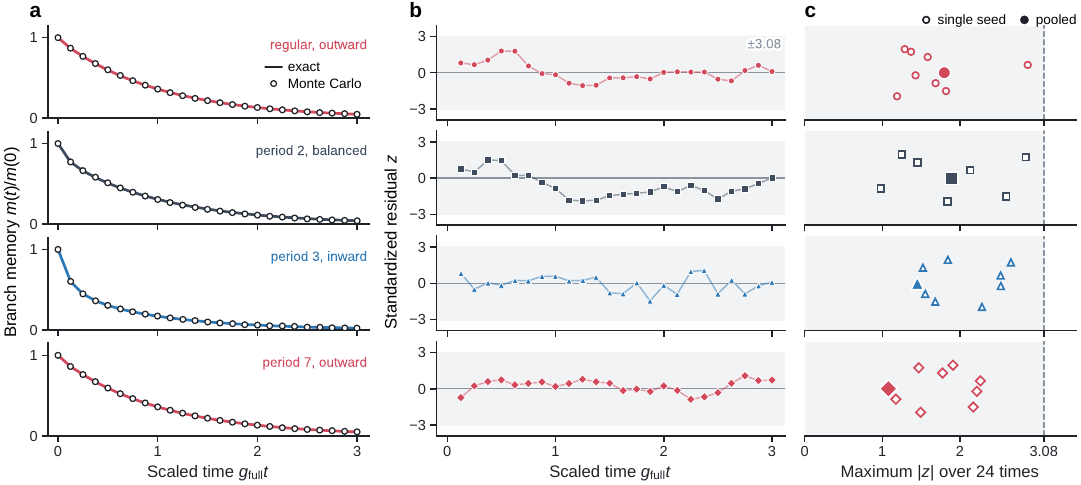}
\caption{\textbf{Independent-seed validation of the trajectory sampler.} Each row is one of the four cases at \(M=7\) (8 seeds \(\times\) 8,000 trajectories each); colours denote the regime and symbols the branching profile. \textbf{a,}~Root-branch memory from exact propagation (lines) and from the pooled stratified sampler (open circles; pointwise 95\% normal intervals). \textbf{b,}~Standardized residuals \(z\) of the pooled estimate at the 24 non-zero-variance observation times; the shaded band is the within-case Bonferroni threshold \(\pm3.078\). Residuals at different times share trajectories and are therefore correlated. \textbf{c,}~Maximum \(|z|\) over the 24 times for each of the eight independent seeds (open symbols) and for the pooled estimate (filled symbol); the dashed line is the same threshold.}\label{fig:s3}
\end{figure}

After the eight independent replicate estimates are averaged and their variances combined, the sampler agrees with exact propagation in all four cases: the pooled estimates follow the exact curves throughout the decay, and every standardized residual, pooled or from a single seed, stays below the Bonferroni threshold (Supplementary Fig.~\ref{fig:s3}). Supplementary Table~\ref{tab:s5} lists the largest standardized residuals over the 24 non-zero-variance observation times.

\begin{table}[htbp]
\caption{\textbf{Monte Carlo agreement with exact propagation.} The threshold is a conservative within-case diagnostic for the 24 non-zero-variance observation times.}\label{tab:s5}
\centering\small
\setlength{\tabcolsep}{4pt}
\renewcommand{\arraystretch}{1.12}
\begin{tabular}{@{}>{\raggedright\arraybackslash}p{\dimexpr 0.25806\linewidth - 1.54837\tabcolsep\relax}>{\raggedright\arraybackslash}p{\dimexpr 0.21630\linewidth - 1.29777\tabcolsep\relax}>{\raggedright\arraybackslash}p{\dimexpr 0.27851\linewidth - 1.67107\tabcolsep\relax}>{\raggedright\arraybackslash}p{\dimexpr 0.24713\linewidth - 1.48280\tabcolsep\relax}@{}}
\toprule
\textbf{Case} & \textbf{Aggregate max} \(|z|\) & \textbf{Largest replicate max} \(|z|\) & \textbf{Bonferroni threshold} \\
\midrule
regular \(\mid\) outward & 1.7980 & 2.8719 & 3.0781 \\
alternating \(\mid\) balanced & 1.8946 & 2.8460 & 3.0781 \\
period-3 \(\mid\) inward & 1.4511 & 2.6562 & 3.0781 \\
period-7 motif \(\mid\) outward & 1.0784 & 2.2629 & 3.0781 \\
\bottomrule
\end{tabular}
\end{table}

The root-mean-square difference between the pooled estimate and exact propagation is at most \(2.3\times10^{-3}\) in every case, and the mean signed errors of individual seeds take both signs, as expected for an unbiased sampler. The comparison involves no fitted parameter. All pooled maxima, and each replicate maximum considered separately, lie below the two-sided 95\% Bonferroni normal threshold for 24 time points; the threshold applies within each series of 24 times. Residuals from different seeds are independent, whereas observation times within a seed are correlated because they reuse trajectories. The intervals are therefore pointwise sampler diagnostics, and the Bonferroni calculation serves as a conservative within-series check. Agreement validates the trajectory sampler against the exact model.

% Supplementary Fig. 3 and Supplementary Table 5 belong to Sec. IV: place them before Sec. V starts.
\FloatBarrier
\section{Exact enumeration of braid Cayley balls}\label{note:braidenum}

The tree model is acyclic, so testing whether hidden memory survives when algebraic relations identify distinct histories requires state spaces whose vertices are group elements. This section specifies the generating systems, proves that the representations used to test equality in \(B_{3}\) and \(B_{4}\) are faithful, and explains why breadth-first search returns the geodesic ball.

\subsection{Presentations and generating systems}\label{sec:S10}

The braid group \(B_{n}\) has presentation

\begin{equation}
B_{n} = \left\langle \sigma_{1},\ldots,\sigma_{n - 1}\ |\ \begin{matrix}
\sigma_{i}\sigma_{i + 1}\sigma_{i} & = \sigma_{i + 1}\sigma_{i}\sigma_{i + 1}, \\
\sigma_{i}\sigma_{j} & = \sigma_{j}\sigma_{i}\quad(|i - j| \geq 2)
\end{matrix} \right\rangle.
\tag{S41}\label{eq:sS41}
\end{equation}

The exact \(B_{3}\) Artin growth value used below follows ref.~\cite{s6}. The primary signed Artin set has \(2(n - 1)\) elements. The robustness analysis uses the symmetric Birman--Ko--Lee band set \cite{s7,s8}

\begin{equation}
S_{\mathrm{BKL}} = \{ a_{ij}^{\pm 1}:1 \leq i < j \leq n\},\quad\quad a_{ij} = \sigma_{j - 1}\cdots\sigma_{i + 1}\sigma_{i}\sigma_{i + 1}^{- 1}\cdots\sigma_{j - 1}^{- 1}.
\tag{S41a}\label{eq:sS41a}
\end{equation}

This set has \(n(n - 1)\) signed elements. Changing the set changes geodesic length and Cayley-ball geometry and leaves equality in the group unchanged. For either set, the geodesic ball is

\begin{equation}
\mathcal{C}_{M}(B_{n}) = \{ g:|g|_{S} \leq M\}.
\tag{S42}\label{eq:sS42}
\end{equation}

\subsection{Faithful equality tests}\label{sec:S10.2}

Enumerating group elements requires deciding when two words represent the same braid. For \(B_{3}\), use

\begin{equation}
\rho(\sigma_{1}) = \begin{pmatrix}
1 & 1 \\
0 & 1
\end{pmatrix},\quad\quad\rho(\sigma_{2}) = \begin{pmatrix}
1 & 0 \\
 - 1 & 1
\end{pmatrix}.
\tag{S43}\label{eq:sS43}
\end{equation}

The matrices satisfy the braid relation. With the convention that the full twist is \(\Delta^{2} = (\sigma_{1}\sigma_{2})^{3}\), its image is \(- I\) and the kernel of this \(B_{3} \rightarrow {SL}_{2}(\mathbb{Z})\) representation is generated by \(\Delta^{4}\), the square of the full twist \cite{s9}. Its exponent sum is 12 and is therefore non-zero. Consequently,

\begin{equation}
g \mapsto (\rho(g),\exp (g))
\tag{S44}\label{eq:sS44}
\end{equation}

is injective: if two braids have the same matrix, their quotient is in the central kernel; equality of exponent sums forces its power to be zero. Five integers (four matrix entries and the exponent sum) thus decide equality in \(B_{3}\) exactly.

As an implementation-level check independent of this argument, a second breadth-first traversal carried both the five-integer representation and the faithful Artin action on \(F_{3}\). It required a one-to-one correspondence between the two representations and identical in-ball generator transitions. The correspondence holds for all 2,589 Artin states through radius eight (4,932 transitions) and all 2,929 BKL states through radius seven (7,602 transitions). The largest freely reduced image lengths in those checks are 175 and 113, respectively. The resulting shell counts begin

\begin{equation}
1,4,12,30,68,148,314,656,\ldots
\tag{S45}\label{eq:sS45}
\end{equation}

and agree with the reference values stored with the code. The exact spherical growth rate is \(2\), so the growth entropy is \(h=\log 2\).

For \(B_{4}\) we use Artin's action, which embeds \(B_{n}\) faithfully in \(\operatorname{Aut}(F_{n})\) \cite{s10}. With free generators \(x_{1},\ldots,x_{n}\),

\begin{equation}
\begin{matrix}
\sigma_{i}:\quad x_{i} & \mapsto x_{i}x_{i + 1}x_{i}^{- 1}, & x_{i + 1} & \mapsto x_{i}, \\
x_{j} & \mapsto x_{j} & & (j \neq i,i + 1).
\end{matrix}
\tag{S46}\label{eq:sS46}
\end{equation}

The inverse action is implemented explicitly. Each element is represented by the tuple of freely reduced images of all four free generators. Composition followed by free reduction gives a faithful equality test. Automated tests verify inverses, adjacent braid relations and the distant relation \(\sigma_{1}\sigma_{3} = \sigma_{3}\sigma_{1}\).

\subsection{Breadth-first enumeration and ball sizes}\label{sec:S10.4}

Starting from the identity, breadth-first search appends every signed generator. An element is added only on first encounter. Induction on word length shows that every element with a representative of length at most \(M\) is visited. Because breadth-first search visits non-decreasing word lengths, the first depth assigned to an element is its geodesic length. Because equality is tested exactly, all words equal in the group map to a single vertex.

\begin{figure}[!htbp]
\centering
\includegraphics[scale=0.979]{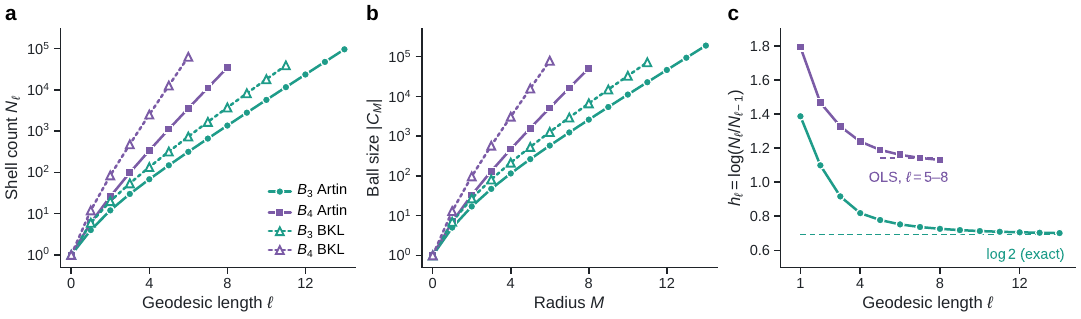}
\caption{\textbf{Cayley-ball enumeration.} \textbf{a,}~Shell counts and \textbf{b,}~ball sizes for the primary Artin balls (\(B_{3}\) to \(M=14\), \(B_{4}\) to \(M=8\); solid) and the BKL robustness balls (dotted), obtained by breadth-first search with faithful equality tests. \textbf{c,}~Local growth \(h_{\ell} = \log (N_{\ell}/N_{\ell - 1})\) of the primary Artin balls with the exact \(B_{3}\) entropy \(\log 2\) and the finite-size \(B_{4}\) reference (ordinary least squares over \(\ell = 5\)--8).}\label{fig:s4}
\end{figure}

Supplementary Table~\ref{tab:s6} lists the balls used in the main text. The primary radius series pushes each Artin ball to the largest radius for which sparse spectra remain practical; the robustness controls are chosen to have comparable numbers of states under each generating set, so that differences between them reflect geometry at matched size. Supplementary Fig.~\ref{fig:s4} shows the radius-by-radius growth of every ball.

\begin{table}[htbp]
\caption{\textbf{Finite braid balls.} Counts refer to distinct group elements under the equality tests of Sec.~\ref{sec:S10.2}.}\label{tab:s6}
\centering\small
\setlength{\tabcolsep}{4pt}
\renewcommand{\arraystretch}{1.12}
\begin{tabular}{@{}>{\raggedright\arraybackslash}p{\dimexpr 0.10000\linewidth - 0.80000\tabcolsep\relax}>{\raggedright\arraybackslash}p{\dimexpr 0.19000\linewidth - 1.52000\tabcolsep\relax}>{\raggedright\arraybackslash}p{\dimexpr 0.10000\linewidth - 0.80000\tabcolsep\relax}>{\raggedright\arraybackslash}p{\dimexpr 0.23000\linewidth - 1.84000\tabcolsep\relax}>{\raggedright\arraybackslash}p{\dimexpr 0.38000\linewidth - 3.04000\tabcolsep\relax}@{}}
\toprule
\textbf{Group} & \textbf{Generator system} & \textbf{Radius} & \textbf{Number of elements} & \textbf{Role} \\
\midrule
\(B_{3}\) & Artin & 14 & 188,217 & primary radius series \\
\(B_{3}\) & Artin & 12 & 45,933 & comparable robustness control \\
\(B_{3}\) & BKL & 11 & 71,657 & comparable robustness control \\
\(B_{4}\) & Artin & 8 & 50,581 & primary and robustness control \\
\(B_{4}\) & BKL & 6 & 78,257 & comparable robustness control \\
\bottomrule
\end{tabular}
\end{table}

For \(B_{3}\) Artin, \(h=\log 2\) is the exact asymptotic growth entropy. For \(B_{4}\) Artin, \(h=1.143985\) is a finite-size ordinary least-squares slope of log shell count over levels 5--8, and for \(B_{3}\) and \(B_{4}\) BKL, \(h=0.783355\) and 1.624165 are corresponding fits over the last four non-root shells of the robustness balls. The three bias regimes are defined relative to these values.

\section{Reversible braid walks and the coarse length projection}\label{note:braidwalk}

With the finite balls in hand, this section defines the reversible dynamics on them, shows that the length-projected operator is the optimal equilibrium compression of that dynamics (\thmref{Proposition}{prop:shell}), describes how its spectra are computed and checked, and reports the finite-ball results and controls summarized in the main text.

\subsection{Metropolis operators and boundary rules}\label{sec:S11}

For \(g \in \mathcal{C}_{M}\), target

\begin{equation}
\pi(g) = Z^{- 1}e^{- \alpha|g|_{S}}.
\tag{S47}\label{eq:sS47}
\end{equation}

For each exact or finite-size growth entropy \(h\), the three braid conditions use \(\alpha = h - 0.40\), \(h\) and \(h + 0.40\). The offset 0.40 is a fixed descriptive finite-ball contrast, and every braid conclusion refers to these reported finite designs.

Two rules handle the finite boundary. Under the generator-reflecting rule, a generator in the chosen symmetric set is proposed with probability \((1 - \eta)/|S|\). If \(gs\) remains in the ball, acceptance is

\begin{equation}
A(g,gs) = \min \{ 1,e^{- \alpha(|gs|_{S} - |g|_{S})}\}.
\tag{S48}\label{eq:sS48}
\end{equation}

Rejected or out-of-ball proposals stay at \(g\). The induced-neighbour control instead proposes uniformly among the \(d_{g}\) in-ball generator edges of \(g\) and uses

\begin{equation}
A_{\mathrm{ind}}(g,g') = \min \{ 1,e^{- \alpha(|g'|_{S} - |g|_{S})}d_{g}/d_{g'}\}.
\tag{S48a}\label{eq:sS48a}
\end{equation}

Because the generating sets are symmetric and the degree factor is the usual Metropolis--Hastings correction, both rules satisfy

\begin{equation}
\pi(g)P(g,g') = \pi(g')P(g',g).
\tag{S49}\label{eq:sS49}
\end{equation}

The maximum numerical detailed-balance residual in all primary and robustness matrices is \(8.68 \times 10^{- 19}\).

\begin{figure}[!htbp]
\centering
\includegraphics[scale=0.979]{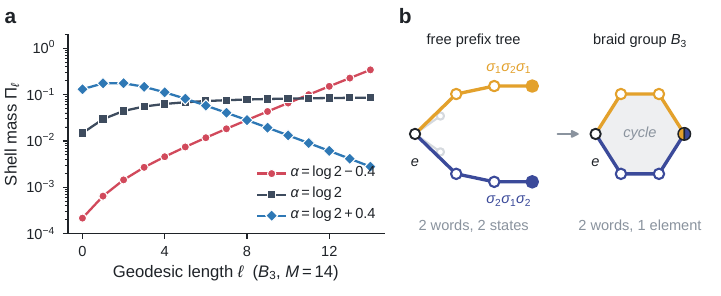}
\caption{\textbf{Confinement and algebraic relations are distinct.} \textbf{a,}~Stationary \(B_{3}\) shell laws at radius \(M=14\) (main-text equation~\eqref{eq:m2}) for \(\alpha\) below, at and above the growth entropy \(\log 2\); the cap normalizes all three. \textbf{b,}~In a free prefix tree, differently ordered histories end at different states; in \(B_{3}\) the relation \(\sigma_{1}\sigma_{2}\sigma_{1}=\sigma_{2}\sigma_{1}\sigma_{2}\) merges the two word paths (gold and indigo) into one group element and closes a cycle. Shell counts and local growth rates of the balls are shown in Supplementary Fig.~\ref{fig:s4}.}\label{fig:m1}
\end{figure}

Supplementary Fig.~\ref{fig:m1} shows the stationary shell laws of the largest \(B_{3}\) ball in the three regimes, together with the feature that distinguishes a braid ball from a tree: a braid relation merges two word paths into one element and closes a cycle.

\subsection{Equilibrium shell compression}\label{sec:S11.2}

For the coarse coordinate \(\phi(g)=|g|_{S}\), which may fail to be lumpable, the natural comparison is the equilibrium one-step projection \(P_{\phi}\) of Methods, defined by stationary flux:

\begin{equation}
P_{\phi}(\ell,m) = \Pi_{\ell}^{- 1}\sum_{\substack{|g|_{S} = \ell \\ |g'|_{S} = m}}\pi(g)P(g,g'),\quad\quad\Pi_{\ell} = \sum_{|g|_{S} = \ell}\pi(g).
\tag{S50}\label{eq:sS50}
\end{equation}

This is a stochastic reversible operator on shell labels. \thmref{Proposition}{prop:shell} below gives its \(L^{2}(\pi)\)-optimal meaning, which concerns the stationary regime.

Let \(\mathcal{H}_{\phi} \subset L^{2}(\pi)\) be the subspace of functions constant on each geodesic shell and define the isometric lifting and its adjoint by

\[
(Cf)(g) = f_{|g|_{S}},\quad\quad(C^{\ast}u)_{\ell} = \Pi_{\ell}^{- 1}\sum_{|g|_{S} = \ell}\pi(g)u(g).
\]

Write \(\mathsf{\Pi}_{\phi}: = CC^{\ast}\) for the orthogonal projection from \(L^{2}(\pi)\) onto \(\mathcal{H}_{\phi}\). This operator is distinct from the scalar shell masses \(\Pi_{\ell}\).

\resultanchor{prop:shell}{S5}{Proposition S5 (equilibrium shell compression)}
\begin{proposition}[equilibrium shell compression]
The stationary-flux operator in equation~\eqref{eq:sS50} satisfies \(P_{\phi} = C^{\ast}PC\). It is the orthogonal Galerkin compression of \(P\) to \(\mathcal{H}_{\phi}\), is stochastic and reversible with stationary law \(\Pi\), and obeys
\begin{equation}
\lambda_{2}(P_{\phi}) = \underset{\begin{matrix}
f \in \mathcal{H}_{\phi} \\
\langle f,1\rangle_{\pi} = 0,\ f \neq 0
\end{matrix}}{\sup }\frac{\langle f,Pf\rangle_{\pi}}{\parallel f \parallel_{\pi}^{2}} \leq \lambda_{2}(P),\quad\quad g_{\mathrm{length}} \geq g_{\mathrm{full}}.
\tag{S50a}\label{eq:sS50a}
\end{equation}
For a normalized simple slow eigenvector \(v_{2}\), its squared projection onto functions of length is
\begin{equation}
\parallel \mathsf{\Pi}_{\phi}v_{2} \parallel_{\pi}^{2} = \underset{\begin{matrix}
f \in \mathcal{H}_{\phi} \\
 \parallel f \parallel_{\pi} = 1
\end{matrix}}{\sup }|\langle f,v_{2}\rangle_{\pi}|^{2}.
\tag{S50b}\label{eq:sS50b}
\end{equation}
\end{proposition}

\textbf{Proof.} Substitution of the definitions of \(C\) and \(C^{\ast}\) gives \(P_{\phi} = C^{\ast}PC\). Stochasticity follows from \(P1 = 1\) and self-adjointness from reversibility of \(P\). Equation~\eqref{eq:sS50a} is the Rayleigh--Ritz restriction of the full variational problem, and equation~\eqref{eq:sS50b} is the defining property of an orthogonal projection. \(\square\)

More generally, for a timescale-selected slow eigenspace with orthonormal basis \(E_{\tau}\), the smallest squared projection \(V_{\phi}(\tau)=\lambda_{\min }(E_{\tau}^{\ast}\mathsf{\Pi}_{\phi}E_{\tau})\) is basis invariant; this is the quantity reported if the leading non-stationary eigenvalue is numerically clustered. The gap \(g_{\mathrm{length}}\) of \(P_{\phi}\) is therefore a controlled equilibrium spectral compression; it coincides with the relaxation gap of the length process when geodesic length is strongly lumpable.

\subsection{Sparse spectra and slow-subspace projections}\label{sec:S11.3}

The similarity transform

\begin{equation}
S = D_{\pi}^{1/2}PD_{\pi}^{- 1/2}
\tag{S51}\label{eq:sS51}
\end{equation}

is symmetric. Small matrices are diagonalized densely. Larger matrices use ARPACK through SciPy's symmetric eigensolver, with tolerance \(2 \times 10^{- 10}\), a deterministic sine--cosine start vector and at least 20 times the state count as the iteration limit. The observed slow cluster contains every non-stationary eigenvalue within \(\delta = \max \{ 2 \times 10^{- 8},2 \times 10^{- 6}g_{\mathrm{full}}\}\) of \(\lambda_{2}\). For a single-member cluster, the stored \(\lambda_{2} - \lambda_{3}\) separation is also required to exceed both \(\delta\) and the eigen-residual before equation~\eqref{eq:sS50b} is interpreted for \(v_{2}\). For a multi-member cluster, we form \(E_{\tau}^{\ast}\mathsf{\Pi}_{\phi}E_{\tau}\) and report its smallest eigenvalue, as defined after \thmref{Proposition}{prop:shell}. Raw squared projections below \(10^{- 16}\) are reported as numerical nulls (Supplementary Fig.~\ref{fig:m4}a).

A small projection onto length shows that the slow mode is nearly orthogonal to every function of the coarse coordinate; locating the mode in the state graph requires a coordinate-free complement. For this, the states are ordered by the value of each slow eigenvector and every prefix cut is evaluated; the minimum stationary cut flux divided by the smaller side mass is retained as a sweep conductance \(\Phi\). For a lazy reversible chain, \(\Phi^{2}/2 \leq g_{\mathrm{full}} \leq 2\Phi\), so a small sweep conductance shows that the slow mode is carried by a bottleneck. Outward Artin controls at \(B_{3}\) radius 12 and \(B_{4}\) radius eight are repeated at tolerances \(10^{- 8}\), \(2 \times 10^{- 10}\) and \(10^{- 11}\).

\subsection{Finite-ball results and controls}\label{sec:S11.4}

At outward-biased \(B_{3}\) under the primary Artin/reflection construction, \(M = 14\):

\begin{equation}
\begin{matrix}
g_{\mathrm{full}} & = 8.6962195 \times 10^{- 5}, \\
g_{\mathrm{length}} & = 2.1503642 \times 10^{- 2}, \\
g_{\mathrm{length}}/g_{\mathrm{full}} & = 247.2757, \\
{\widehat{V}}_{\phi} & = \text{numerical null at the }10^{- 16}\text{ reporting threshold}, \\
\Phi_{\mathrm{sweep}}(v_{2}) & = 2.11 \times 10^{- 4}.
\end{matrix}
\tag{S52}\label{eq:sS52}
\end{equation}

Raw projection values below \(10^{- 16}\) vary with eigensolver dimension, tolerance and floating-point round-off; the supported conclusion is numerical indistinguishability from zero. For the primary outward \(B_{3}\) calculation, \(\lambda_{2} - \lambda_{3} \simeq 3.31 \times 10^{- 5}\), well above the recorded eigen-residual.

At outward-biased \(B_{4}\), \(M = 8\):

\begin{equation}
\begin{matrix}
g_{\mathrm{full}} & = 1.2788723 \times 10^{- 3}, \\
g_{\mathrm{length}} & = 3.1303760 \times 10^{- 2}, \\
g_{\mathrm{length}}/g_{\mathrm{full}} & = 24.4776, \\
{\widehat{V}}_{\phi} & = \text{numerical null at the }10^{- 16}\text{ reporting threshold}, \\
\Phi_{\mathrm{sweep}}(v_{2}) & = 4.01 \times 10^{- 3}.
\end{matrix}
\tag{S53}\label{eq:sS53}
\end{equation}

For this \(B_{4}\) calculation, \(\lambda_{2} - \lambda_{3} = 3.8237452 \times 10^{- 4}\), again well above the recorded eigen-residual. In equations~\eqref{eq:sS52} and \eqref{eq:sS53}, \({\widehat{V}}_{\phi}\) denotes the double-precision estimator of \(\parallel \mathsf{\Pi}_{\phi}v_{2} \parallel_{\pi}^{2}\); the numerical-null label follows the reporting rule of Sec.~\ref{sec:S11.3}.

\begin{figure}[!htbp]
\centering
\includegraphics[scale=0.979]{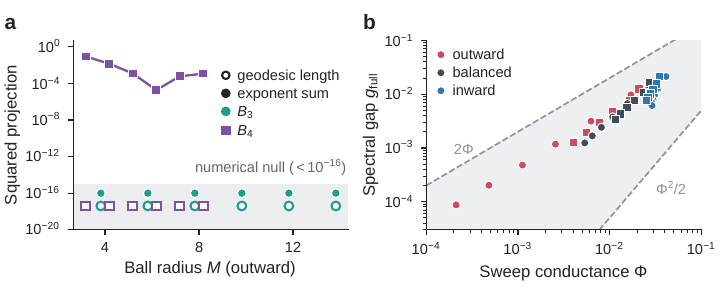}
\caption{\textbf{Non-radial slow sectors survive in the finite braid balls tested.} \textbf{a,}~Squared projection of the slow eigenvector onto functions of geodesic length (open) and of exponent sum (filled) in the outward series of Artin \(B_{3}\) and \(B_{4}\) balls; values below \(10^{-16}\) are drawn in the shaded band as numerical nulls, and the symbols of the two groups are set slightly apart in radius. \textbf{b,}~\(g_{\mathrm{full}}\) against the conductance \(\Phi\) of the best sweep cut of the slow eigenvector for all 36 primary calculations (colours by regime; circles, \(B_{3}\); squares, \(B_{4}\)); the shaded region is the Cheeger interval \(\Phi^{2}/2\leq g_{\mathrm{full}}\leq2\Phi\).}\label{fig:m4}
\end{figure}

\begin{figure}[!htbp]
\centering
\includegraphics[scale=0.979]{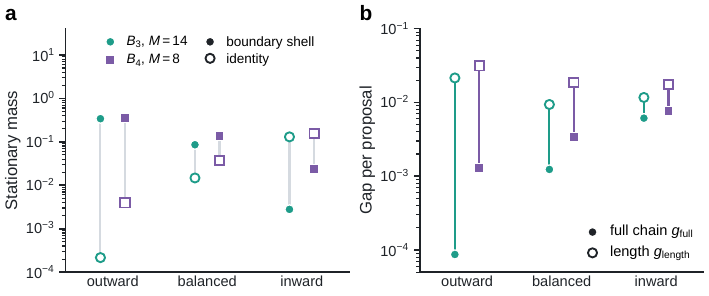}
\caption{\textbf{Boundary statistics and raw gaps of the largest balls.} \textbf{a,}~Stationary mass of the identity (open) and of the boundary shell (filled) in the Artin \(B_{3}\) ball of radius 14 and the \(B_{4}\) ball of radius 8 for the three values of \(\alpha\). \textbf{b,}~Spectral gaps of the full chain (filled) and of the length projection (open) for the same balls; vertical segments show the separation summarized in main-text Fig.~\ref{fig:r2}e.}\label{fig:s5}
\end{figure}

The boundary of a finite ball is where an artefact would most likely arise, so Supplementary Fig.~\ref{fig:s5} reports how much stationary mass sits there and at the identity in each regime, together with the paired gaps of the largest balls. Under outward bias about a third of the stationary mass lies on the boundary shell. The sweep conductances nevertheless show that the slow mode is a bulk bottleneck: in all 36 primary calculations \(g_{\mathrm{full}}\) lies inside the Cheeger interval of its sweep conductance and within a factor of 3.3--9.4 of the upper end \(2\Phi\) (Supplementary Fig.~\ref{fig:m4}b).

\begin{figure}[!htbp]
\centering
\includegraphics[scale=0.979]{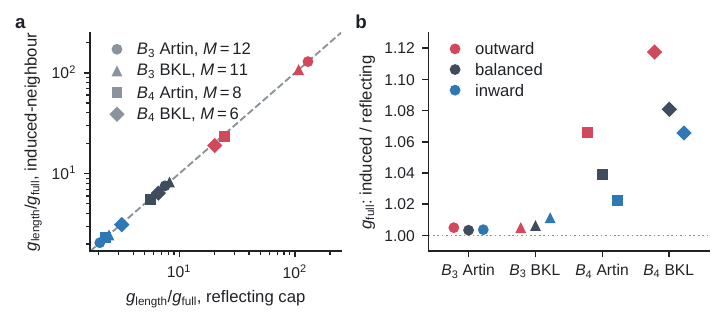}
\caption{\textbf{Generator-system and boundary-rule controls.} \textbf{a,}~\(g_{\mathrm{length}}/g_{\mathrm{full}}\) under the induced-neighbour rule against its value under the generator-reflecting rule, for four comparable balls (symbols) and three values of \(\alpha\) (colours, as in \textbf{b}); the dashed line is equality. \textbf{b,}~\(g_{\mathrm{full}}\) under the induced-neighbour rule divided by its value under the generator-reflecting rule.}\label{fig:s6}
\end{figure}

The two controls of the main text then change one ingredient at a time. Replacing the Artin generators by the BKL band generators changes the Cayley geometry, and replacing reflection by the induced-neighbour rule changes the boundary operator. Supplementary Table~\ref{tab:s7} lists the outward values of \(g_{\mathrm{length}}/g_{\mathrm{full}}\) for the four comparable balls; Supplementary Fig.~\ref{fig:s6} shows all three regimes and the direct effect of the boundary rule on \(g_{\mathrm{full}}\).

\begin{table}[htbp]
\caption{\textbf{Outward \(g_{\mathrm{length}}/g_{\mathrm{full}}\) under generator and boundary controls.} Entries are the length-projected gap divided by the spectral gap of the full chain; values above one indicate slower relaxation of the full chain.}\label{tab:s7}
\centering\small
\setlength{\tabcolsep}{4pt}
\renewcommand{\arraystretch}{1.12}
\begin{tabular}{@{}>{\raggedright\arraybackslash}p{\dimexpr 0.34620\linewidth - 1.38479\tabcolsep\relax}>{\raggedright\arraybackslash}p{\dimexpr 0.33569\linewidth - 1.34274\tabcolsep\relax}>{\raggedright\arraybackslash}p{\dimexpr 0.31812\linewidth - 1.27247\tabcolsep\relax}@{}}
\toprule
\textbf{Group and generator} & \textbf{Generator-reflecting} & \textbf{Induced-neighbour} \\
\midrule
\(B_{3}\) Artin, \(M = 12\) & 129.10 & 128.89 \\
\(B_{3}\) BKL, \(M = 11\) & 107.25 & 107.30 \\
\(B_{4}\) Artin, \(M = 8\) & 24.48 & 23.37 \\
\(B_{4}\) BKL, \(M = 6\) & 20.23 & 18.97 \\
\bottomrule
\end{tabular}
\end{table}

All 24 combinations of these balls, two boundary rules and three bias regimes have \(g_{\mathrm{length}}/g_{\mathrm{full}}\geq 2.053\), and the boundary rule changes \(g_{\mathrm{full}}\) by at most 12\%. The values cluster tightly around the equality line in Supplementary Fig.~\ref{fig:s6}a, so the size of the separation is set by the generating set and the radius, with the boundary rule contributing little.

\begin{figure}[!htbp]
\centering
\includegraphics[scale=0.979]{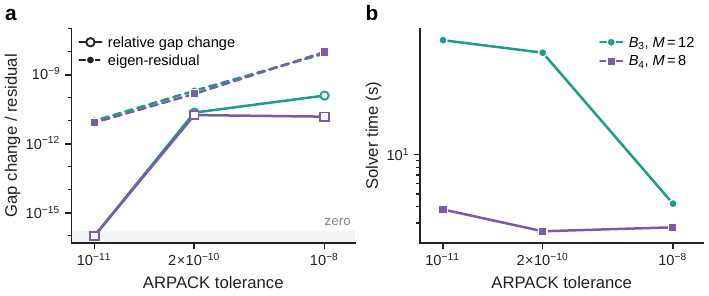}
\caption{\textbf{Eigensolver tolerance check.} \textbf{a,}~Relative change of the outward \(g_{\mathrm{full}}\) from its value at the strictest tolerance (open symbols, solid) and maximal eigen-residual (filled symbols, dashed) at three ARPACK tolerances for the controlled \(B_{3}\) (\(M=12\)) and \(B_{4}\) (\(M=8\)) balls; exact zeros are drawn at the \(10^{-16}\) display floor. \textbf{b,}~Eigensolver time of the same calculations.}\label{fig:s7}
\end{figure}

Finally, Supplementary Fig.~\ref{fig:s7} separates numerical from algebraic sources of error. Across the three tolerances the reported gap changes by at most \(1.25 \times 10^{- 10}\) relatively (\(1.44\times10^{-10}\) on a second BLAS/ARPACK build), and the largest primary eigen-residual is \(2.00 \times 10^{- 10}\). The tested Cayley balls therefore retain non-radial slow modes across both generating sets, both boundary rules and all three solver tolerances; the infinite-radius exponent remains open.

\FloatBarrier
\section{Bayes error of a finite context}\label{note:bayes}

Sections~\ref{note:tree}--\ref{note:braidwalk} concern the chain itself. This section derives what the chain implies for a system that observes it through a finite context: the Bayes error against which the machine learning models and the LLMs are measured, its decay at the spectral gap, its extension to the choices of deeper levels, and the two properties of a progress objective that the main text uses. The statements are elementary consequences of \thmref{Theorem}{thm:spectrum} and \thmref{Theorem}{thm:gap}. They are collected here because the experiments of Secs.~\ref{note:mlmodels} and \ref{note:agents} are compared with them without fitted parameters.

\subsection{The branch given the last \(W\) observations}\label{sec:S12.1}

Let \(X_{t}\) be the stationary tree walk of Sec.~\ref{sec:S2}, \(\ell_{t}\) its depth and \(\beta_{t}\in\{1,\ldots,b_{0}\}\) the root branch of \(X_{t}\), defined when \(\ell_{t}\geq 1\). Observation \(o_{t}\) records \(\ell_{t}\) and the move of step \(t\): stay, inward, or outward to a child. The index of the child is reported when the move leaves the root and is replaced by an independent uniform index otherwise. A context of length \(W\) is \((o_{t-W+1},\ldots,o_{t})\).

If \(\ell_{s}=0\) for some \(s\in\{t-W,\ldots,t-1\}\), the context contains a move that leaves the root, and the last such move names \(\beta_{t}\). Otherwise the walk has stayed away from the root at the \(W+1\) times \(t-W,\ldots,t\). A permutation of the root branches is an automorphism of the chain under which the observations made away from the root keep their law, so in that event the posterior of \(\beta_{t}\) given the context is uniform, and every predictor errs with probability \(1-1/b_{0}\). Let \(Q\) be the transition matrix restricted to the non-root states and \(\tilde{\pi}\) the stationary law conditioned on them. By stationarity,

\begin{equation}
q(W)=\mathbb{P}\left(\ell_{t-W}\geq 1,\ldots,\ell_{t}\geq 1\mid \ell_{t}\geq 1\right)=\tilde{\pi}^{\top}Q^{W}\mathbf{1},\qquad
\varepsilon(W)=\left(1-\frac{1}{b_{0}}\right)q(W).
\tag{S54}\label{eq:sS54}
\end{equation}

A predictor that outputs the branch named by the last departure in its context, and guesses when there is none, attains \(\varepsilon(W)\). It is therefore the Bayes error of the branch given the last \(W\) observations, which is equation~\eqref{eq:m22} of Methods for \(\ell=1\).

\subsection{Decay at the spectral gap}\label{sec:S12.2}

The non-root states split into the \(b_{0}\) root branches, which communicate only through the root. On functions of depth within a branch, \(Q\) acts as the root-contrast block \(Q_{M}^{(0)}\) of Sec.~\ref{sec:S3}, and \(\mathbf{1}\) is such a function. With \(\tilde{\Pi}_{\ell}=\Pi_{\ell}/(1-\Pi_{0})\) for \(\ell=1,\ldots,M\),

\begin{equation}
q(W)=\tilde{\Pi}^{\top}\left(Q_{M}^{(0)}\right)^{W}\mathbf{1}.
\tag{S55}\label{eq:sS55}
\end{equation}

The block is self-adjoint in \(\ell^{2}(\tilde{\Pi})\). Its eigenvalues satisfy \(1-g_{\mathrm{full}}=\lambda_{1}>\lambda_{2}\geq\cdots\geq\lambda_{M}\geq 0\): the first is simple because the block is an irreducible Jacobi matrix, and laziness \(\eta\geq 1/2\) makes all of them non-negative. With orthonormal eigenvectors \(\varphi_{i}\),

\begin{equation}
q(W)=\sum_{i=1}^{M}\omega_{i}\lambda_{i}^{W},\qquad \omega_{i}=\langle\mathbf{1},\varphi_{i}\rangle_{\tilde{\Pi}}^{2},\qquad \sum_{i=1}^{M}\omega_{i}=1,
\tag{S56}\label{eq:sS56}
\end{equation}

and therefore, with \(\omega=\omega_{1}\),

\begin{equation}
\omega\,(1-g_{\mathrm{full}})^{W}\leq q(W)\leq(1-g_{\mathrm{full}})^{W}.
\tag{S57}\label{eq:sS57}
\end{equation}

The Bayes error decays at the rate \(g_{\mathrm{full}}\) of \thmref{Theorem}{thm:gap}, and it is close to a single exponential when the slowest mode carries most of the weight. On the trees used for the machine learning models \(\omega\) lies between 0.963 and 0.991 under outward bias, between 0.848 and 0.893 under balanced bias and between 0.479 and 0.779 under inward bias (Supplementary Table~\ref{tab:l2trees}).

For a target error \(\delta<1-1/b_{0}\), let \(W_{\delta}\) be the smallest context with \(\varepsilon(W)\leq\delta\), and let \(t_{\ast}=-1/\log(1-g_{\mathrm{full}})\), which satisfies \(t_{\mathrm{rel}}-1<t_{\ast}<t_{\mathrm{rel}}\). Equation~\eqref{eq:sS57} gives

\begin{equation}
t_{\ast}\log\frac{\omega\,(1-1/b_{0})}{\delta}\leq W_{\delta}\leq\left\lceil t_{\ast}\log\frac{1-1/b_{0}}{\delta}\right\rceil.
\tag{S58}\label{eq:sS58}
\end{equation}

The context needed for a fixed error is thus the relaxation time multiplied by a factor that depends on \(\delta\) and, through \(\omega\), on how the stationary mass is distributed over depth. It inherits the three regimes of \thmref{Corollary}{cor:regimes}. For \(\delta=0.2\) and \(b_{0}=3\) the upper bound is \(1.20\,t_{\ast}\); it exceeds the exact \(W_{0.2}\) by 0.7\% to 3.0\% on the outward trees and by up to a factor of 1.95 on the inward trees, where \(\omega\) is smallest.

\subsection{Choices of deeper levels}\label{sec:S12.3}

In the task of Sec.~\ref{note:agents} the walk is the same and every choice is observed: the choice of level \(\ell\) (the root branch for \(\ell=1\), the child entered at depth \(\ell\) otherwise) is carried by the event of the last entry into depth \(\ell\). The argument of Sec.~\ref{sec:S12.1} applies with the root replaced by depth \(\ell-1\). The last \(W\) steps contain the choice unless the walk has stayed at depth \(\ell\) or deeper throughout them, and the subtrees below a vertex of depth \(\ell-1\) are exchanged by automorphisms of the chain. Let \(Q_{\ell}\) be the transition matrix restricted to depths \(\ell,\ldots,M\), \(\tilde{\pi}_{\ell}\) the stationary law conditioned on them and \(\kappa_{\ell}\) the number of alternatives (\(\kappa_{1}=b_{0}\), \(\kappa_{\ell}=b_{\ell-1}\) for \(\ell\geq 2\)). On functions of depth, \(Q_{\ell}\) acts as the contrast block \(Q_{M}^{(\ell-1)}\), so

\begin{equation}
\varepsilon_{\ell}(W)=\left(1-\frac{1}{\kappa_{\ell}}\right)\tilde{\pi}_{\ell}^{\top}Q_{\ell}^{W}\mathbf{1},\qquad
t_{\ell}=\frac{1}{1-\lambda_{\max}\!\left(Q_{M}^{(\ell-1)}\right)},
\tag{S59}\label{eq:sS59}
\end{equation}

and equations~\eqref{eq:sS56}--\eqref{eq:sS58} hold for every level with \(Q_{M}^{(\ell-1)}\) in place of \(Q_{M}^{(0)}\) and \(1/t_{\ell}\) in place of \(g_{\mathrm{full}}\). Because \(Q_{M}^{(\ell)}\) is a trailing principal submatrix of \(Q_{M}^{(\ell-1)}\), the interlacing inequality~\eqref{eq:sS13} orders these relaxation times, \(t_{\mathrm{rel}}=t_{1}\geq t_{2}\geq\cdots\geq t_{M}\). A finite context therefore loses the choices of deep levels first and the earliest choice last. Supplementary Table~\ref{tab:l3trees} lists \(t_{\ell}\) for the four trees used for the LLMs.

\subsection{What a progress objective can carry}\label{sec:S12.4}

Two properties of the coarse coordinate account for the results on training objectives. On the tree the walk is lumpable onto depth: with the pullback \(C\) of equation~\eqref{eq:m13}, \(PC=CP_{\phi}\). For every function \(f\) of depth and every horizon \(k\geq 0\),

\begin{equation}
\mathbb{E}\left[f(\ell_{t+k})\mid X_{t},X_{t-1},\ldots\right]=\left(P_{\phi}^{k}f\right)(\ell_{t}).
\tag{S60}\label{eq:sS60}
\end{equation}

The best prediction of any function of future depth uses the current depth alone. In particular the smallest expected log loss on the next depth is the entropy rate \(H_{\phi}\) of equation~\eqref{eq:m23}, and a predictor that ignores the branch attains it.

In a braid ball the length is not lumpable, but the slowest eigenvector \(v_{2}\) is orthogonal to the functions of length (Sec.~\ref{sec:S11.3}). Whenever an eigenvector \(v\) of a reversible chain, with eigenvalue \(\lambda\), satisfies \(\langle v,Cf\rangle_{\pi}=0\) for every \(f\), self-adjointness gives

\begin{equation}
\langle v,P^{k}Cf\rangle_{\pi}=\lambda^{k}\langle v,Cf\rangle_{\pi}=0\qquad\text{for every }k\geq 0.
\tag{S61}\label{eq:sS61}
\end{equation}

The conditional expectation of any function of the length \(k\) steps ahead is \(P^{k}Cf\). The targets of an objective that predicts future length therefore have no component along \(v\) at any horizon.

\subsection{Implied timescale of a learned state}\label{sec:S12.5}

Let \(h_{t}\) be a state computed from the history of the walk, and let \(\rho_{k}\) be the largest canonical correlation between \(h_{t}\) and the indicator functions of \(X_{t+k}\). If the linear functions of \(h_{t}\) are the functions of \(X_{t}\), then \(\rho_{k}\) is the largest value of \(\langle f,P^{k}g\rangle_{\pi}\) over centred functions of unit norm, which is \(\lambda_{2}(P)^{k}=(1-g_{\mathrm{full}})^{k}\). If they are the functions of \(\ell_{t}\), lumpability restricts \(f\) to \(Cf\) and gives \(\rho_{k}=\lambda_{2}(R_{M})^{k}=(1-g_{\mathrm{radial}})^{k}\). In both cases, for every lag \(\tau\),

\begin{equation}
\hat{t}=\frac{\tau}{\log(\rho_{\tau}/\rho_{2\tau})}=-\frac{1}{\log\lambda},\qquad \frac{1}{1-\lambda}-1<\hat{t}<\frac{1}{1-\lambda},
\tag{S62}\label{eq:sS62}
\end{equation}

with \(\lambda=1-g_{\mathrm{full}}\) or \(1-g_{\mathrm{radial}}\). The estimator of equation~\eqref{eq:m24} uses the ratio of two lags so that a constant factor in \(\rho_{k}\), which arises when \(h_{t}\) carries the slow function only in part, cancels.

\section{Machine learning models: additional results}\label{note:mlmodels}

This section gives the complete results for the machine learning models: the twelve trees with the exact quantities against which the models are measured, the dependence on the length of the training trajectories, the two objectives tree by tree, the dimension of the recurrent state, and the encoders of braid-ball elements. Supplementary Table~\ref{tab:l2setup} lists the architectures and the training settings.

\begin{table}[htbp]
\caption{\textbf{Architectures and training of the machine learning models.} Observations are counted over all training trajectories; the runs named in Methods used four times the standard number.}\label{tab:l2setup}
\centering\small
\setlength{\tabcolsep}{4pt}
\renewcommand{\arraystretch}{1.15}
\begin{tabular}{@{}lrrr@{}}
\toprule
 & \textbf{Transformer} & \textbf{GRU} & \textbf{LSTM} \\
\midrule
Layers & 2 & 1 & 1 \\
Width (units) & 64 & 64 & 64 \\
Attention heads & 4 & -- & -- \\
Token embedding (dimensions) & 64 & 32 & 32 \\
Optimizer & Adam & Adam & Adam \\
Largest learning rate & \(2\times10^{-3}\) & \(3\times10^{-3}\) & \(3\times10^{-3}\) \\
Gradient-norm clipping & 1 & 1 & 1 \\
Observations per step & 16,384 & 32,768 & 32,768 \\
Observations in total & \(6.4\times10^{7}\) & \(3.2\times10^{7}\) & \(3.2\times10^{7}\) \\
Longest training trajectory & 4,096 & 8,192 & 8,192 \\
Random seeds & 5 & 5 & 5 \\
\bottomrule
\end{tabular}
\end{table}

\subsection{Trees and required context}\label{sec:S13.1}

Supplementary Table~\ref{tab:l2trees} gives, for each tree, the relaxation times of the full chain and of the depth chain, the weight \(\omega\) of the slowest mode, the entropy rate of the depth chain and the context \(W_{0.2}\) needed for an error of 0.2, with the bound of equation~\eqref{eq:sS58} and the contexts measured for the three models. Over the 179 converged runs the measured context is between 0.946 and 1.058 times the exact value, and the error deviates from \(\varepsilon(W)\) by at most 0.019 at any context length. No parameter is fitted.

\begin{table}[htbp]
\caption{\textbf{Trees used for the machine learning models.} Root degree \(b_{0}=3\) and \(b_{\ell}=2\) below it, with \(\alpha=\log 2-0.4\), \(\log 2\) and \(\log 2+0.4\) for outward, balanced and inward bias. \(\Pi_{0}\) is the stationary mass of the root, \(\omega\) the weight of the slowest mode in equation~\eqref{eq:sS57} and \(H_{\phi}\) the entropy rate of the depth chain in nats. The context for an error of 0.2 is given as its exact value \(W_{0.2}\), the upper bound of equation~\eqref{eq:sS58} and the mean over seeds of the value measured for each model.}\label{tab:l2trees}
\centering\footnotesize
\setlength{\tabcolsep}{4pt}
\renewcommand{\arraystretch}{1.15}
\begin{tabular}{@{}llrrrrrrrrrrr@{}}
\toprule
\textbf{Bias} & \textbf{\(M\)} & \textbf{Vertices} & \textbf{\(\Pi_{0}\)} & \textbf{\(t_{\mathrm{rel}}\)} & \textbf{\(t_{\mathrm{radial}}\)} & \textbf{\(\omega\)} & \textbf{\(H_{\phi}\)} & \multicolumn{5}{c}{\textbf{Context for an error of 0.2}} \\
\cmidrule(l){9-13}
 & & & & & & & & exact & bound & Transformer & GRU & LSTM \\
\midrule
\multirow{4}{*}{outward} & 4 & 46 & 0.0527 & 118.6 & 13.5 & 0.963 & 0.6402 & 138 & 142 & 138 & 137 & 137 \\
 & 6 & 190 & 0.0215 & 371.8 & 25.1 & 0.974 & 0.6642 & 438 & 447 & 442 & 433 & 432 \\
 & 8 & 766 & 0.0093 & 987.4 & 38.2 & 0.984 & 0.6735 & 1,173 & 1,188 & 1,197 & 1,165 & 1,173 \\
 & 10 & 3,070 & 0.0041 & 2,415.9 & 51.6 & 0.991 & 0.6775 & 2,888 & 2,908 & 2,903 & 2,906 & 2,910 \\
\midrule
\multirow{4}{*}{balanced} & 4 & 46 & 0.1429 & 66.3 & 18.4 & 0.893 & 0.6226 & 72 & 79 & 72 & 73 & 73 \\
 & 6 & 190 & 0.1000 & 137.7 & 36.7 & 0.870 & 0.6565 & 146 & 165 & 147 & 146 & 146 \\
 & 8 & 766 & 0.0769 & 234.9 & 61.6 & 0.856 & 0.6748 & 246 & 282 & 243 & 239 & 240 \\
 & 10 & 3,070 & 0.0625 & 358.1 & 92.9 & 0.848 & 0.6862 & 372 & 431 & 370 & 365 & 366 \\
\midrule
\multirow{4}{*}{inward} & 4 & 46 & 0.2912 & 42.1 & 20.9 & 0.779 & 0.5486 & 40 & 50 & 41 & 40 & 40 \\
 & 6 & 190 & 0.2650 & 67.3 & 38.3 & 0.666 & 0.5702 & 55 & 80 & 56 & 55 & 55 \\
 & 8 & 766 & 0.2547 & 90.5 & 57.9 & 0.566 & 0.5787 & 64 & 108 & 65 & 64 & 64 \\
 & 10 & 3,070 & 0.2504 & 110.8 & 77.8 & 0.479 & 0.5823 & 68 & 133 & 68 & 68 & 68 \\
\bottomrule
\end{tabular}
\end{table}

\subsection{Length of the training trajectories}\label{sec:S13.2}

A GRU or an LSTM run with its hidden state carried is not limited by \(\varepsilon(W)\), and it acquires such a state from short training trajectories. Supplementary Table~\ref{tab:l2training} gives the largest error over seeds at every trajectory length. All five seeds of the LSTM err on fewer than 1\% of positions from \(L=32\), 64 and 128 on the outward trees of depth 4, 6 and 8, where a context of \(L\) observations has a Bayes error of 0.49, 0.55 and 0.58; all five seeds of the GRU do so from \(L=128\), 256 and 512, where it is 0.22, 0.33 and 0.39. One seed of the LSTM at \(L=2{,}048\) and \(M=8\) did not converge. At the shortest lengths the error is limited by the number of training observations: with \(1.28\times10^{8}\) in place of \(3.2\times10^{7}\), the error of the GRU on the outward tree of depth 4 falls from 0.36--0.45 to 0.01--0.04 at \(L=4\), from 0.14--0.36 to at most 0.014 at \(L=8\) and from 0.02--0.24 to at most 0.011 at \(L=16\) (ranges over five seeds).

\begin{table}[htbp]
\caption{\textbf{Length of the training trajectories.} Outward trees of depth \(M=4\), 6 and 8 (\(t_{\mathrm{rel}}=119\), 372 and 987 steps). \(\varepsilon(L)\) is the Bayes error of a context of \(L\) observations. For the GRU and the LSTM, the largest error over five seeds along streams with the hidden state carried, after training on trajectories of \(L\) observations; a value below 0.010 means that every seed errs on fewer than 1\% of positions.}\label{tab:l2training}
\centering\small
\setlength{\tabcolsep}{4pt}
\renewcommand{\arraystretch}{1.15}
\begin{tabular}{@{}rrrrrrrrrr@{}}
\toprule
\textbf{\(L\)} & \multicolumn{3}{c}{\textbf{\(\varepsilon(L)\)}} & \multicolumn{3}{c}{\textbf{GRU}} & \multicolumn{3}{c}{\textbf{LSTM}} \\
\cmidrule(lr){2-4}\cmidrule(lr){5-7}\cmidrule(l){8-10}
 & \(M=4\) & 6 & 8 & \(M=4\) & 6 & 8 & \(M=4\) & 6 & 8 \\
\midrule
4 & 0.632 & 0.653 & 0.661 & 0.451 & 0.597 & 0.630 & 0.553 & 0.613 & 0.648 \\
8 & 0.605 & 0.642 & 0.656 & 0.365 & 0.574 & 0.625 & 0.479 & 0.582 & 0.628 \\
16 & 0.562 & 0.625 & 0.649 & 0.239 & 0.535 & 0.606 & 0.114 & 0.537 & 0.612 \\
32 & 0.490 & 0.597 & 0.637 & 0.129 & 0.413 & 0.566 & 0.000 & 0.035 & 0.492 \\
64 & 0.373 & 0.546 & 0.615 & 0.023 & 0.220 & 0.469 & 0.000 & 0.000 & 0.012 \\
128 & 0.217 & 0.460 & 0.576 & 0.002 & 0.028 & 0.172 & 0.000 & 0.000 & 0.001 \\
256 & 0.073 & 0.326 & 0.506 & 0.000 & 0.007 & 0.024 & 0.000 & 0.000 & 0.001 \\
512 & 0.008 & 0.163 & 0.391 & 0.000 & 0.000 & 0.001 & 0.000 & 0.000 & 0.000 \\
1,024 & 0.000 & 0.041 & 0.232 & 0.000 & 0.000 & 0.000 & 0.000 & 0.000 & 0.000 \\
2,048 & 0.000 & 0.003 & 0.082 & 0.000 & 0.000 & 0.000 & 0.000 & 0.000 & 0.336 \\
\bottomrule
\end{tabular}
\end{table}

\subsection{Training objective and dimension of the state}\label{sec:S13.3}

Supplementary Table~\ref{tab:l2objectives} lists the comparison of the two objectives tree by tree. In all 120 runs the loss on the next depth is within \(-1.3\times10^{-3}\) and \(2.3\times10^{-3}\) nats of the entropy rate. After progress-only training the linear probe of the branch has an accuracy of at least 0.998 at the step that leaves the root and between 0.321 and 0.355 in every run and bin at lags of 32 to 255 steps. At longer lags a bin holds few excursions from the root, and the accuracy of single runs scatters; pooled over all runs and all lags of 256 steps or more it is 0.332 (\(5.6\times10^{7}\) positions). After joint training the probe is exact in every run and bin. The implied timescale of the hidden state is between 0.93 and 1.02 times \(t_{\mathrm{radial}}\) after progress-only training and between 0.95 and 1.03 times \(t_{\mathrm{rel}}\) after joint training, in every run.

\begin{table}[htbp]
\caption{\textbf{A GRU under two training objectives.} Excess loss is the mean log loss on the next depth minus \(H_{\phi}\), in units of \(10^{-3}\) nats (means over five seeds). Probe is the range over seeds and lag bins of the accuracy of the linear probe of the branch at lags of 32 to 255 steps after progress-only training; after joint training it is 1.000 throughout. \(\hat{t}\) is the implied timescale of the hidden state (mean over seeds), with the range over seeds of its ratio to the exact time.}\label{tab:l2objectives}
\centering\footnotesize
\setlength{\tabcolsep}{4pt}
\renewcommand{\arraystretch}{1.15}
\begin{tabular}{@{}llrrcrrcrrc@{}}
\toprule
\textbf{Bias} & \textbf{\(M\)} & \multicolumn{2}{c}{\textbf{Excess loss}} & \textbf{Probe} & \multicolumn{3}{c}{\textbf{Progress only}} & \multicolumn{3}{c}{\textbf{Joint}} \\
\cmidrule(lr){3-4}\cmidrule(lr){6-8}\cmidrule(l){9-11}
 & & progress & joint & & \(t_{\mathrm{radial}}\) & \(\hat{t}\) & \(\hat{t}/t_{\mathrm{radial}}\) & \(t_{\mathrm{rel}}\) & \(\hat{t}\) & \(\hat{t}/t_{\mathrm{rel}}\) \\
\midrule
\multirow{4}{*}{outward} & 4 & -0.17 & 0.03 & 0.329--0.335 & 13.5 & 13.0 & 0.93--0.98 & 118.6 & 118.0 & 0.99--1.00 \\
 & 6 & 0.24 & 0.78 & 0.327--0.337 & 25.1 & 24.6 & 0.96--1.00 & 371.8 & 366.3 & 0.98--1.00 \\
 & 8 & 0.61 & -0.24 & 0.321--0.334 & 38.2 & 37.5 & 0.95--1.01 & 987.4 & 985.0 & 0.95--1.03 \\
 & 10 & 1.16 & 0.29 & 0.327--0.355 & 51.6 & 50.5 & 0.94--1.02 & 2,415.9 & 2,398.7 & 0.97--1.03 \\
\midrule
\multirow{4}{*}{balanced} & 4 & -0.01 & 0.22 & 0.325--0.339 & 18.4 & 17.8 & 0.96--0.98 & 66.3 & 65.9 & 0.98--1.01 \\
 & 6 & 0.26 & 0.66 & 0.327--0.337 & 36.7 & 36.5 & 0.96--1.02 & 137.7 & 137.9 & 0.98--1.02 \\
 & 8 & 0.48 & 0.96 & 0.329--0.353 & 61.6 & 61.1 & 0.97--1.02 & 234.9 & 234.0 & 0.98--1.01 \\
 & 10 & 0.74 & 1.37 & 0.327--0.340 & 92.9 & 89.9 & 0.94--0.99 & 358.1 & 359.9 & 0.99--1.03 \\
\midrule
\multirow{4}{*}{inward} & 4 & 0.21 & 0.44 & 0.321--0.339 & 20.9 & 20.6 & 0.96--1.01 & 42.1 & 41.4 & 0.96--1.00 \\
 & 6 & 0.59 & 0.99 & 0.327--0.339 & 38.3 & 37.9 & 0.98--1.00 & 67.3 & 66.5 & 0.95--1.01 \\
 & 8 & 0.90 & 1.41 & 0.328--0.338 & 57.9 & 56.5 & 0.96--1.00 & 90.5 & 90.1 & 0.96--1.03 \\
 & 10 & 1.19 & 1.64 & 0.329--0.339 & 77.8 & 75.3 & 0.96--0.98 & 110.8 & 110.0 & 0.96--1.03 \\
\bottomrule
\end{tabular}
\end{table}

The dimension of the recurrent state does not change the outcome under the progress objective: the probe stays between 0.327 and 0.352 in all 60 runs (Supplementary Table~\ref{tab:l2dimension}). Under the joint objective the result depends on the depth. At \(M=4\) the model outputs the branch for every \(d\), a single number included, with an error below \(10^{-5}\) in every run. At \(M=6\) a single number does not suffice at this training budget: the five seeds with \(d=1\) err on 32\% to 63\% of positions. For \(d\geq 2\), 22 of the 25 runs err on fewer than 1\% of positions, and the three others err on 32\% to 33\%, close to one third, the error of a model that confuses two of the three branches.

\begin{table}[htbp]
\caption{\textbf{Recurrent state of \(d\) dimensions.} Outward bias. Probe is the accuracy of the linear probe of the branch on the \(d\) carried numbers after progress-only and after joint training (means over five seeds; chance is 0.333). For the joint objective, Seeds is the number of seeds in which the model's own output errs on fewer than 1\% of positions and Error the largest error over seeds.}\label{tab:l2dimension}
\centering\small
\setlength{\tabcolsep}{4pt}
\renewcommand{\arraystretch}{1.15}
\begin{tabular}{@{}rrrrrrrrr@{}}
\toprule
\textbf{\(d\)} & \multicolumn{4}{c}{\textbf{\(M=4\)}} & \multicolumn{4}{c}{\textbf{\(M=6\)}} \\
\cmidrule(lr){2-5}\cmidrule(l){6-9}
 & \multicolumn{2}{c}{Probe} & Seeds & Error & \multicolumn{2}{c}{Probe} & Seeds & Error \\
\cmidrule(lr){2-3}\cmidrule(lr){6-7}
 & progress & joint & & & progress & joint & & \\
\midrule
1 & 0.332 & 0.696 & 5 of 5 & \(<0.001\) & 0.332 & 0.599 & 0 of 5 & 0.626 \\
2 & 0.332 & 1.000 & 5 of 5 & \(<0.001\) & 0.332 & 0.932 & 4 of 5 & 0.329 \\
4 & 0.334 & 1.000 & 5 of 5 & \(<0.001\) & 0.332 & 0.936 & 4 of 5 & 0.323 \\
8 & 0.338 & 1.000 & 5 of 5 & \(<0.001\) & 0.334 & 0.999 & 5 of 5 & 0.001 \\
16 & 0.342 & 1.000 & 5 of 5 & \(<0.001\) & 0.336 & 0.934 & 4 of 5 & 0.330 \\
64 & 0.350 & 1.000 & 5 of 5 & \(<0.001\) & 0.338 & 1.000 & 5 of 5 & 0.002 \\
\bottomrule
\end{tabular}
\end{table}

\subsection{Encoders of braid-ball elements}\label{sec:S13.4}

Supplementary Table~\ref{tab:l2braid} gives the results for the eight braid balls. Over all seeds, a linear read-out recovers between 0.932 and 0.994 of the variance of \(v_{2}\) from the jointly trained representations, at most 0.223 from the progress-trained ones and between 0.246 and 0.638 from untrained encoders. The slowest implied timescale of a progress-trained representation is 1.1 to 5.7 times that of the functions of length and 1.8 to 97 times shorter than \(t_{\mathrm{rel}}\). The jointly trained representations reach 0.37 to 0.98 of \(t_{\mathrm{rel}}\) in single runs and 0.47 to 0.96 on average over seeds; the share falls as the balls grow, from 0.93 and 0.96 for the smallest balls of \(B_{3}\) and \(B_{4}\) to 0.47 and 0.67 for the largest.

\begin{table}[htbp]
\caption{\textbf{Encoders of braid-ball elements.} Artin balls under outward bias. \(\hat{t}_{\mathrm{length}}\) is the implied timescale of the functions of length. \(R^{2}\) is the share of the variance of \(v_{2}\) recovered by a linear read-out on held-out elements, and \(\hat{t}_{z}\) the slowest implied timescale of the representation, for untrained encoders, progress-only training and joint training (means over five seeds).}\label{tab:l2braid}
\centering\small
\setlength{\tabcolsep}{4pt}
\renewcommand{\arraystretch}{1.15}
\begin{tabular}{@{}llrrrrrrrrr@{}}
\toprule
\textbf{Group} & \textbf{\(M\)} & \textbf{Elements} & \textbf{\(t_{\mathrm{rel}}\)} & \textbf{\(\hat{t}_{\mathrm{length}}\)} & \multicolumn{3}{c}{\textbf{\(R^{2}\) of \(v_{2}\)}} & \multicolumn{3}{c}{\textbf{\(\hat{t}_{z}\)}} \\
\cmidrule(lr){6-8}\cmidrule(l){9-11}
 & & & & & untrained & progress & joint & untrained & progress & joint \\
\midrule
\multirow{4}{*}{\(B_{3}\)} & 6 & 577 & 318 & 15.9 & 0.52 & -0.05 & 0.99 & 49 & 34 & 295 \\
 & 8 & 2,589 & 851 & 25.1 & 0.52 & 0.07 & 0.99 & 63 & 39 & 705 \\
 & 10 & 11,047 & 2,084 & 35.4 & 0.42 & 0.07 & 0.98 & 71 & 46 & 1,190 \\
 & 12 & 45,933 & 4,958 & 45.8 & 0.43 & 0.10 & 0.99 & 81 & 53 & 2,345 \\
\midrule
\multirow{4}{*}{\(B_{4}\)} & 4 & 469 & 133 & 12.7 & 0.42 & -0.16 & 0.98 & 35 & 64 & 127 \\
 & 5 & 1,579 & 214 & 17.5 & 0.40 & -0.04 & 0.98 & 43 & 66 & 192 \\
 & 6 & 5,121 & 333 & 23.0 & 0.43 & -0.00 & 0.96 & 50 & 71 & 248 \\
 & 7 & 16,219 & 513 & 29.2 & 0.30 & -0.00 & 0.95 & 52 & 63 & 343 \\
\bottomrule
\end{tabular}
\end{table}

\section{LLM agents: additional results}\label{note:agents}

This section gives the complete results of the experiments with the LLMs: the relaxation times of the choices and the error at every context length, the two sources of error, and the experiments on context selection and on states maintained by the model. The task is defined in Methods, and the Bayes errors are those of Sec.~\ref{note:bayes}.

\subsection{Error at every context length}\label{sec:S14.2}

Supplementary Table~\ref{tab:l3trees} lists the relaxation times \(t_{\ell}\) of the four trees and the context at which the error on the earliest choice falls to 0.2, and Supplementary Table~\ref{tab:l3windows} gives this error at each of the 22 context lengths. The Bayes error \(\varepsilon(W)\) lies inside the 95\% interval of GPT-6.3 Astra and of DeepSeek-V4.1-Flash at every context length and inside that of Qwen4-35B-A3B at 20. The two exceptions are long contexts (outward bias; \(M=6\), \(W=1{,}487\) and \(M=8\), \(W=494\)), in which this model also errs on choices whose events are in context (Sec.~\ref{sec:S14.3}). The interpolated contexts are 0.73 to 1.11 times the exact \(W_{0.2}\).

\begin{table}[htbp]
\caption{\textbf{Trees used for the LLMs.} \(t_{\ell}\) is the relaxation time of the contrast block \(Q_{M}^{(\ell-1)}\) in steps, with \(t_{1}=t_{\mathrm{rel}}\). The context for an error of 0.2 on the earliest choice is given as its exact value \(W_{0.2}\) and as the value interpolated from the errors of each model (95\% interval from 2,000 binomial resamples).}\label{tab:l3trees}
\centering\footnotesize
\setlength{\tabcolsep}{4pt}
\renewcommand{\arraystretch}{1.15}
\begin{tabular}{@{}llrrrrrrrrrccc@{}}
\toprule
\textbf{Bias} & \textbf{\(M\)} & \multicolumn{8}{c}{\textbf{Relaxation time \(t_{\ell}\)}} & \multicolumn{4}{c}{\textbf{Context for an error of 0.2}} \\
\cmidrule(lr){3-10}\cmidrule(l){11-14}
 & & \(\ell=1\) & 2 & 3 & 4 & 5 & 6 & 7 & 8 & exact & GPT-6.3 Astra & DeepSeek-V4.1-Flash & Qwen4-35B-A3B \\
\midrule
\multirow{3}{*}{outward} & 4 & 119 & 59.4 & 25.4 & 8.0 &  &  &  &  & 138 & 101 (77--145) & 115 (90--162) & 115 (91--163) \\
 & 6 & 372 & 216 & 119 & 59.4 & 25.4 & 8.0 &  &  & 438 & 353 (303--479) & 341 (301--434) & 348 (306--462) \\
 & 8 & 987 & 614 & 372 & 216 & 119 & 59.4 & 25.4 & 8.0 & 1,173 & 1,215 (927--1,447) & 1,197 (921--1,444) & 1,303 (968--1,542) \\
inward & 4 & 42.1 & 29.5 & 17.8 & 8.0 &  &  &  &  & 40 & 37 (28--44) & 40 (28--49) & 40 (28--49) \\
\bottomrule
\end{tabular}
\end{table}

\begin{table}[htbp]
\caption{\textbf{Error on the earliest choice at every context length.} One hundred histories per context length. Events is the mean number of events in the context and Before the share of queries in which the event that carries the earliest choice precedes the context. Model entries are the error with its 95\% Wilson interval; an asterisk marks the two intervals that do not contain the Bayes error \(\varepsilon(W)\).}\label{tab:l3windows}
\centering\footnotesize
\setlength{\tabcolsep}{4pt}
\renewcommand{\arraystretch}{1.15}
\begin{tabular}{@{}llrrrrrccc@{}}
\toprule
\textbf{Bias} & \textbf{\(M\)} & \textbf{\(W\)} & \textbf{\(W/t_{\mathrm{rel}}\)} & \textbf{Events} & \textbf{Before} & \textbf{\(\varepsilon(W)\)} & \textbf{GPT-6.3 Astra} & \textbf{DeepSeek-V4.1-Flash} & \textbf{Qwen4-35B-A3B} \\
\midrule
\multirow{6}{*}{outward} & \multirow{6}{*}{4} & 15 & 0.13 & 3.1 & 0.90 & 0.567 & 0.55 (0.45--0.64) & 0.66 (0.56--0.75) & 0.66 (0.56--0.75) \\
 &  & 30 & 0.25 & 7.3 & 0.76 & 0.498 & 0.52 (0.42--0.62) & 0.53 (0.43--0.62) & 0.53 (0.43--0.62) \\
 &  & 60 & 0.51 & 14.4 & 0.51 & 0.386 & 0.32 (0.24--0.42) & 0.36 (0.27--0.46) & 0.36 (0.27--0.46) \\
 &  & 120 & 1.01 & 27.8 & 0.31 & 0.232 & 0.16 (0.10--0.24) & 0.19 (0.13--0.28) & 0.19 (0.13--0.28) \\
 &  & 240 & 2.02 & 56.6 & 0.12 & 0.084 & 0.10 (0.06--0.17) & 0.09 (0.05--0.16) & 0.10 (0.06--0.17) \\
 &  & 480 & 4.05 & 111.5 & 0.00 & 0.011 & 0.00 (0.00--0.04) & 0.00 (0.00--0.04) & 0.01 (0.00--0.05) \\
\midrule
\multirow{6}{*}{outward} & \multirow{6}{*}{6} & 46 & 0.12 & 11.1 & 0.82 & 0.574 & 0.58 (0.48--0.67) & 0.50 (0.40--0.60) & 0.50 (0.40--0.60) \\
 &  & 93 & 0.25 & 23.0 & 0.81 & 0.505 & 0.51 (0.41--0.61) & 0.50 (0.40--0.60) & 0.50 (0.40--0.60) \\
 &  & 186 & 0.50 & 45.3 & 0.69 & 0.393 & 0.45 (0.36--0.55) & 0.48 (0.38--0.58) & 0.48 (0.38--0.58) \\
 &  & 372 & 1.00 & 90.6 & 0.34 & 0.238 & 0.18 (0.12--0.27) & 0.16 (0.10--0.24) & 0.17 (0.11--0.26) \\
 &  & 744 & 2.00 & 180.6 & 0.13 & 0.088 & 0.09 (0.05--0.16) & 0.07 (0.03--0.14) & 0.08 (0.04--0.15) \\
 &  & 1,487 & 4.00 & 364.6 & 0.02 & 0.012 & 0.01 (0.00--0.05) & 0.01 (0.00--0.05) & 0.05 (0.02--0.11)\(^{\ast}\) \\
\midrule
\multirow{5}{*}{outward} & \multirow{5}{*}{8} & 123 & 0.12 & 30.5 & 0.84 & 0.579 & 0.52 (0.42--0.62) & 0.58 (0.48--0.67) & 0.58 (0.48--0.67) \\
 &  & 247 & 0.25 & 61.0 & 0.78 & 0.511 & 0.57 (0.47--0.66) & 0.53 (0.43--0.62) & 0.53 (0.43--0.62) \\
 &  & 494 & 0.50 & 119.7 & 0.62 & 0.398 & 0.43 (0.34--0.53) & 0.49 (0.39--0.59) & 0.50 (0.40--0.60)\(^{\ast}\) \\
 &  & 987 & 1.00 & 243.9 & 0.33 & 0.241 & 0.26 (0.18--0.35) & 0.25 (0.18--0.34) & 0.28 (0.20--0.37) \\
 &  & 1,975 & 2.00 & 487.6 & 0.13 & 0.089 & 0.06 (0.03--0.12) & 0.07 (0.03--0.14) & 0.08 (0.04--0.15) \\
\midrule
\multirow{5}{*}{inward} & \multirow{5}{*}{4} & 8 & 0.19 & 1.5 & 0.70 & 0.474 & 0.43 (0.34--0.53) & 0.48 (0.38--0.58) & 0.48 (0.38--0.58) \\
 &  & 15 & 0.36 & 2.6 & 0.53 & 0.381 & 0.37 (0.28--0.47) & 0.41 (0.32--0.51) & 0.41 (0.32--0.51) \\
 &  & 30 & 0.71 & 5.0 & 0.38 & 0.255 & 0.26 (0.18--0.35) & 0.27 (0.19--0.36) & 0.27 (0.19--0.36) \\
 &  & 60 & 1.43 & 10.6 & 0.17 & 0.123 & 0.07 (0.03--0.14) & 0.10 (0.06--0.17) & 0.10 (0.06--0.17) \\
 &  & 120 & 2.85 & 21.2 & 0.03 & 0.029 & 0.03 (0.01--0.08) & 0.03 (0.01--0.08) & 0.04 (0.02--0.10) \\
\bottomrule
\end{tabular}
\end{table}

\begin{figure}[!htbp]
\centering
\includegraphics[scale=0.979]{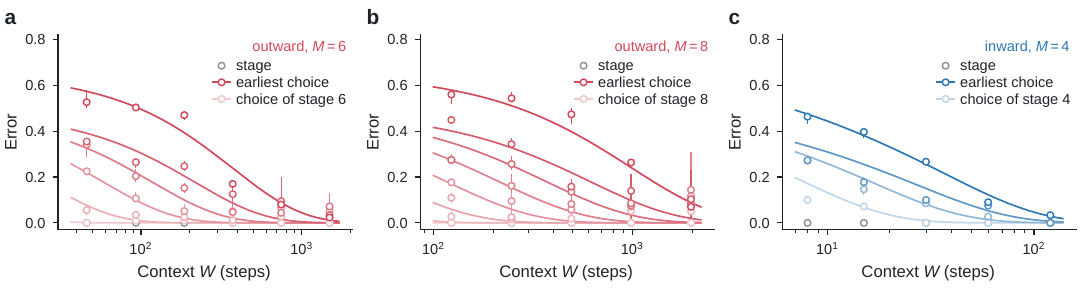}
\caption{\textbf{Error on every choice on the other three trees.} As Fig.~\ref{fig:r5}d, for \textbf{a,}~the outward tree of depth 6, \textbf{b,}~the outward tree of depth 8 and \textbf{c,}~the inward tree of depth 4. Symbols are the mean error of the three LLMs on the stage (grey) and on the choice of each stage (the earliest darkest, that of the deepest stage lightest), with bars from the smallest to the largest of the three; lines are the Bayes errors \(\varepsilon_{\ell}(W)\). A choice is scored in the queries made at or above its stage.}\label{fig:s13}
\end{figure}

The choices of deeper stages follow the order of Sec.~\ref{sec:S12.3}. On the outward tree of depth 4 the error on the choice of each stage follows \(\varepsilon_{\ell}(W)\) for every model (Supplementary Table~\ref{tab:l3levels}), and the same holds on the other three trees (Supplementary Fig.~\ref{fig:s13}). At the longest contexts of the outward trees of depth 6 and 8 the largest of the three errors on the deepest choices rises above the Bayes error; these are errors on events that are in context.

\begin{table}[htbp]
\caption{\textbf{Error on every choice of the outward tree of depth 4.} For the choice of stage \(\ell\) (\(t_{\ell}=119\), 59, 25 and 8 steps for stages 1 to 4): the Bayes error \(\varepsilon_{\ell}(W)\) and the errors of GPT-6.3 Astra (G), DeepSeek-V4.1-Flash (D) and Qwen4-35B-A3B (Q). A choice is scored in the queries made at or above its stage.}\label{tab:l3levels}
\centering\footnotesize
\setlength{\tabcolsep}{4pt}
\renewcommand{\arraystretch}{1.15}
\begin{tabular}{@{}rrcccrcccrcccrccc@{}}
\toprule
\textbf{\(W\)} & \multicolumn{4}{c}{\textbf{Choice of stage 1}} & \multicolumn{4}{c}{\textbf{Choice of stage 2}} & \multicolumn{4}{c}{\textbf{Choice of stage 3}} & \multicolumn{4}{c}{\textbf{Choice of stage 4}} \\
\cmidrule(lr){2-5}\cmidrule(lr){6-9}\cmidrule(lr){10-13}\cmidrule(l){14-17}
 & \(\varepsilon_{1}\) & G & D & Q & \(\varepsilon_{2}\) & G & D & Q & \(\varepsilon_{3}\) & G & D & Q & \(\varepsilon_{4}\) & G & D & Q \\
\midrule
15 & 0.57 & 0.55 & 0.66 & 0.66 & 0.37 & 0.41 & 0.41 & 0.41 & 0.27 & 0.36 & 0.27 & 0.27 & 0.07 & 0.08 & 0.08 & 0.08 \\
30 & 0.50 & 0.52 & 0.53 & 0.53 & 0.29 & 0.35 & 0.30 & 0.32 & 0.15 & 0.13 & 0.15 & 0.15 & 0.01 & 0.00 & 0.00 & 0.00 \\
60 & 0.39 & 0.32 & 0.36 & 0.36 & 0.17 & 0.12 & 0.13 & 0.12 & 0.04 & 0.04 & 0.04 & 0.07 & 0.00 & 0.00 & 0.00 & 0.00 \\
120 & 0.23 & 0.16 & 0.19 & 0.19 & 0.06 & 0.07 & 0.09 & 0.11 & 0.00 & 0.00 & 0.00 & 0.02 & 0.00 & 0.00 & 0.00 & 0.00 \\
240 & 0.08 & 0.10 & 0.09 & 0.10 & 0.01 & 0.01 & 0.01 & 0.05 & 0.00 & 0.00 & 0.00 & 0.08 & 0.00 & 0.00 & 0.00 & 0.00 \\
480 & 0.01 & 0.00 & 0.00 & 0.01 & 0.00 & 0.00 & 0.01 & 0.06 & 0.00 & 0.00 & 0.01 & 0.03 & 0.00 & 0.00 & 0.00 & 0.00 \\
\bottomrule
\end{tabular}
\end{table}

\subsection{Events within and before the context}\label{sec:S14.3}

The error has two sources. The first is the position of the event that carries the earliest choice. When this event lies within the context, GPT-6.3 Astra and DeepSeek-V4.1-Flash return the earliest choice correctly in all 1,208 queries and Qwen4-35B-A3B in all but 14. When it precedes the context, the models are right in 34.8\%, 31.9\% and 31.9\% of 992 queries, as expected for a guess among three alternatives. The second source is the use of long contexts. Of the 5,286 choices of deeper stages whose event lies within the context, GPT-6.3 Astra returns none wrongly, DeepSeek-V4.1-Flash 1.7\% and Qwen4-35B-A3B 8.6\%; in the longest contexts, of 488 events on average, the shares are 0, 6.3\% and 21.5\%. The stage, which every query states, is returned correctly in all 2,200 queries of each model.

\subsection{Context selection and model-maintained state}\label{sec:S14.4}

Supplementary Table~\ref{tab:l3retention} gives the selection experiment for the earliest choice, for the choice of the deepest stage and for all choices together. Selecting the events that carry the choices with \(t_{\ell}>W\) removes most of the error on the earliest choice at an equal number of events. With the three events of a 15-step context this has a cost: the selected events displace recent ones, and the Bayes error on the choice of stage 4, which is 0.066 for the most recent events, rises to 0.313. The error on all choices together nevertheless falls, from a Bayes error of 0.705 to 0.244 at \(W=15\) and from 0.443 to 0.179 at \(W=60\); the errors of the models fall from 0.79--0.81 to 0.32--0.35 and from 0.39--0.42 to 0.12--0.14.

\begin{table}[htbp]
\caption{\textbf{Context selection at an equal number of events.} Outward tree of depth 4, 100 histories. Each selection contains as many events as lie in the last \(W\) steps (Events, on average): the most recent events (recent), the control, or the events that carry the choices with \(t_{\ell}>W\) followed by recent events. For the earliest choice, the choice of stage 4 and all choices together, the Bayes error of the selection and the errors of GPT-6.3 Astra (G), DeepSeek-V4.1-Flash (D) and Qwen4-35B-A3B (Q).}\label{tab:l3retention}
\centering\footnotesize
\setlength{\tabcolsep}{4pt}
\renewcommand{\arraystretch}{1.15}
\begin{tabular}{@{}rrlrcccrcccrccc@{}}
\toprule
\textbf{\(W\)} & \textbf{Events} & \textbf{Selection} & \multicolumn{4}{c}{\textbf{Earliest choice}} & \multicolumn{4}{c}{\textbf{Choice of stage 4}} & \multicolumn{4}{c}{\textbf{All choices}} \\
\cmidrule(lr){4-7}\cmidrule(lr){8-11}\cmidrule(l){12-15}
 & &  & Bayes & G & D & Q & Bayes & G & D & Q & Bayes & G & D & Q \\
\midrule
\multirow{3}{*}{15} & 3.1 & recent & 0.565 & 0.55 & 0.66 & 0.66 & 0.066 & 0.08 & 0.08 & 0.08 & 0.705 & 0.79 & 0.81 & 0.81 \\
 & 3.1 & control & 0.312 & 0.38 & 0.41 & 0.41 & 0.071 & 0.08 & 0.08 & 0.08 & 0.361 & 0.50 & 0.47 & 0.47 \\
 & 3.1 & \(t_{\ell}>W\) & 0.039 & 0.07 & 0.07 & 0.07 & 0.313 & 0.35 & 0.37 & 0.37 & 0.244 & 0.32 & 0.35 & 0.35 \\
\midrule
\multirow{3}{*}{60} & 14.4 & recent & 0.387 & 0.32 & 0.36 & 0.36 & 0.000 & 0.00 & 0.00 & 0.00 & 0.443 & 0.39 & 0.42 & 0.42 \\
 & 14.4 & control & 0.360 & 0.27 & 0.35 & 0.35 & 0.000 & 0.00 & 0.00 & 0.00 & 0.408 & 0.33 & 0.41 & 0.41 \\
 & 14.4 & \(t_{\ell}>W\) & 0.000 & 0.00 & 0.00 & 0.00 & 0.000 & 0.00 & 0.00 & 0.00 & 0.179 & 0.12 & 0.13 & 0.14 \\
\bottomrule
\end{tabular}
\end{table}

Supplementary Tables~\ref{tab:l3summaries} and \ref{tab:l3sessions} give the experiments in which the model maintains a state. When the earliest choice was made during the episode, the final answer is right in every episode except three of Qwen4-35B-A3B, whichever way the state was requested, and the remaining errors concern choices made before the episode began. When the model acts at every event with the last 60 steps of its calls as context, it returns the right earliest choice at 5 or 6 of the 16 queries at which this choice was made earlier in the episode; with a carried state it does so at all 16.

\begin{table}[htbp]
\caption{\textbf{State compressed by the model.} Outward tree of depth 4, 60 episodes of 240 steps, with the state rewritten after steps 60, 120 and 180 and requested as the progress of the task or as the choices in force. Wrong and Error refer to the earliest choice in the final answer (95\% Wilson interval); the Bayes error is \(\varepsilon(60)=0.386\) for the last 60 steps and \(\varepsilon(240)=0.084\) for the whole episode. Right gives the answers with the right earliest choice by when that choice was made: before the episode, during the episode but before its last 60 steps, or within them.}\label{tab:l3summaries}
\centering\footnotesize
\setlength{\tabcolsep}{4pt}
\renewcommand{\arraystretch}{1.15}
\begin{tabular}{@{}llrcrrr@{}}
\toprule
\textbf{State requested as} & \textbf{Model} & \textbf{Wrong} & \textbf{Error} & \multicolumn{3}{c}{\textbf{Right, by time of the choice}} \\
\cmidrule(l){5-7}
 & & & & before & earlier & last 60 steps \\
\midrule
\multirow{3}{*}{progress} & GPT-6.3 Astra & 6 of 60 & 0.10 (0.05--0.20) & 3 of 9 & 27 of 27 & 24 of 24 \\
 & DeepSeek-V4.1-Flash & 5 of 60 & 0.08 (0.04--0.18) & 4 of 9 & 27 of 27 & 24 of 24 \\
 & Qwen4-35B-A3B & 6 of 60 & 0.10 (0.05--0.20) & 4 of 9 & 27 of 27 & 23 of 24 \\
\midrule
\multirow{3}{*}{choices in force} & GPT-6.3 Astra & 5 of 60 & 0.08 (0.04--0.18) & 4 of 9 & 27 of 27 & 24 of 24 \\
 & DeepSeek-V4.1-Flash & 5 of 60 & 0.08 (0.04--0.18) & 4 of 9 & 27 of 27 & 24 of 24 \\
 & Qwen4-35B-A3B & 7 of 60 & 0.12 (0.06--0.22) & 4 of 9 & 25 of 27 & 24 of 24 \\
\bottomrule
\end{tabular}
\end{table}

\begin{table}[htbp]
\caption{\textbf{Episodes in which the model acts at every event.} Outward tree of depth 4, 20 episodes of 240 steps, with queries at steps 80, 160 and 240 (57 above stage 0). The context holds the last 60 steps of the model's calls (recent), in addition the event that carries the earliest choice (earliest choice retained), or in addition a state of bounded length carried by the model (carried state). Wrong and Error refer to the earliest choice at the queries (95\% interval from 4,000 bootstrap resamples of the episodes); the Bayes error is \(\varepsilon(60)=0.386\) for the last 60 steps, zero with the event retained and 0.192 for the whole episode. Right is defined as in Supplementary Table~\ref{tab:l3summaries}.}\label{tab:l3sessions}
\centering\footnotesize
\setlength{\tabcolsep}{4pt}
\renewcommand{\arraystretch}{1.15}
\begin{tabular}{@{}llrcrrr@{}}
\toprule
\textbf{Context} & \textbf{Model} & \textbf{Wrong} & \textbf{Error} & \multicolumn{3}{c}{\textbf{Right, by time of the choice}} \\
\cmidrule(l){5-7}
 & & & & before & earlier & last 60 steps \\
\midrule
\multirow{3}{*}{recent} & GPT-6.3 Astra & 20 of 57 & 0.35 (0.22--0.48) & 3 of 13 & 6 of 16 & 28 of 28 \\
 & DeepSeek-V4.1-Flash & 22 of 57 & 0.39 (0.23--0.54) & 2 of 13 & 5 of 16 & 28 of 28 \\
 & Qwen4-35B-A3B & 22 of 57 & 0.39 (0.23--0.54) & 2 of 13 & 5 of 16 & 28 of 28 \\
\midrule
\multirow{3}{*}{earliest choice retained} & GPT-6.3 Astra & 0 of 57 & 0.00 (0.00--0.00) & 13 of 13 & 16 of 16 & 28 of 28 \\
 & DeepSeek-V4.1-Flash & 0 of 57 & 0.00 (0.00--0.00) & 13 of 13 & 16 of 16 & 28 of 28 \\
 & Qwen4-35B-A3B & 0 of 57 & 0.00 (0.00--0.00) & 13 of 13 & 16 of 16 & 28 of 28 \\
\midrule
\multirow{3}{*}{carried state} & GPT-6.3 Astra & 12 of 57 & 0.21 (0.08--0.36) & 1 of 13 & 16 of 16 & 28 of 28 \\
 & DeepSeek-V4.1-Flash & 11 of 57 & 0.19 (0.07--0.35) & 2 of 13 & 16 of 16 & 28 of 28 \\
 & Qwen4-35B-A3B & 11 of 57 & 0.19 (0.07--0.35) & 2 of 13 & 16 of 16 & 28 of 28 \\
\bottomrule
\end{tabular}
\end{table}

% END SUPPLEMENTARY

% BEGIN SUPPLEMENTARY_REFERENCES
\renewcommand{\ReferenceListID}{s}
\putbib
\end{bibunit}
% END SUPPLEMENTARY_REFERENCES

\end{document}